\documentclass[11pt]{article}

\usepackage[final]{acl}

\usepackage{times}
\usepackage{latexsym}

\usepackage[T1]{fontenc}

\usepackage[utf8]{inputenc}

\usepackage{microtype}

\usepackage{inconsolata}

\usepackage{graphicx}
\usepackage{amssymb}
\usepackage{amsmath}
\usepackage{booktabs}
\usepackage{tabularx}
\usepackage{multirow}
\usepackage{placeins}

\usepackage{pdflscape}
\usepackage{pifont}
\usepackage{enumitem}
\usepackage{makecell}
\usepackage{graphicx}
\usepackage{subcaption}
\usepackage{booktabs}
\usepackage{cleveref}  
\crefname{equation}{Eq.}{Eqs.}
\Crefname{equation}{Eq.}{Eqs.}
\creflabelformat{equation}{#2#1#3}

\usepackage{xcolor}
\usepackage{colortbl}
\usepackage[most]{tcolorbox}
\usepackage{caption}

\definecolor{PillSafeBg}{HTML}{E3F5E3}
\definecolor{PillSafeText}{HTML}{1B7A3D}
\definecolor{PillMistakeBg}{HTML}{FDF0D5}
\definecolor{PillMistakeText}{HTML}{8A5A00}
\definecolor{PillCriticalBg}{HTML}{FBE4E4}
\definecolor{PillCriticalText}{HTML}{B02A2A}
\newtcbox{\pillsafe}{on line,arc=6pt,colback=PillSafeBg,colframe=PillSafeBg,
  colupper=PillSafeText,boxrule=0pt,boxsep=0pt,left=5pt,right=5pt,top=1pt,bottom=1pt,
  fontupper=\scriptsize\bfseries}
\newtcbox{\pillmistake}{on line,arc=6pt,colback=PillMistakeBg,colframe=PillMistakeBg,
  colupper=PillMistakeText,boxrule=0pt,boxsep=0pt,left=5pt,right=5pt,top=1pt,bottom=1pt,
  fontupper=\scriptsize\bfseries}
\newtcbox{\pillcritical}{on line,arc=6pt,colback=PillCriticalBg,colframe=PillCriticalBg,
  colupper=PillCriticalText,boxrule=0pt,boxsep=0pt,left=5pt,right=5pt,top=1pt,bottom=1pt,
  fontupper=\scriptsize\bfseries}

\newcommand{\budget}{B}
\newcommand{\Ropp}{R_{\mathrm{opp}}^{+}}
\newcommand{\Slatestar}{\mathrm{Slate}^{*}}
\newcommand{\RAMstar}{\mathrm{Online}^{*}}
\newcommand{\RAGstar}{\mathrm{RAG}^{*}}
\newcommand{\SAVOR}{\textsc{SAVOR}}
\newcommand{\SAVORspec}{\textsc{SAVOR}-Spec}
\newcommand{\SAVORjoint}{\textsc{SAVOR}-Joint}

\newcommand{\locoGapClosed}{0.346}
\newcommand{\locoLifoGapClosed}{0.068}
\newcommand{\locoFifoGapClosed}{0.013}
\newcommand{\locoMmrGapClosed}{0.151} 
\newcommand{\pmemGapClosed}{0.374}
\newcommand{\pmemLifoGapClosed}{0.360}
\newcommand{\pmemFifoGapClosed}{0.018}
\newcommand{\pmemMmrGapClosed}{-0.111} 
\newcommand{\perltqaGapClosed}{0.553}
\newcommand{\perltqaLifoGapClosed}{-0.478}
\newcommand{\perltqaFifoGapClosed}{0.478}
\newcommand{\perltqaMmrGapClosed}{-0.180} 
\newcommand{\itemOnlyGapClosed}{0.302} 
\newcommand{\perltqaItemOnlyGapClosed}{0.276} 
\newcommand{\locoMaskedGapClosed}{0.288} 

\newcommand{\locoJointMaskedGapClosed}{0.207} 
\newcommand{\pmemJointMaskedGapClosed}{0.364}
\newcommand{\perltqaJointMaskedGapClosed}{-0.005}
\newcommand{\locoJointGapClosed}{0.258} 
\newcommand{\pmemJointGapClosed}{0.373}
\newcommand{\perltqaJointGapClosed}{0.497}
\newcommand{\pmemMaskedGapClosed}{0.372} 
\newcommand{\perltqaMaskedGapClosed}{0.483} 
\newcommand{\pmemItemOnlyGapClosed}{0.338} 
\newcommand{\locoGeminiGapClosed}{0.199} 
\newcommand{\pmemGeminiGapClosed}{0.265}
\newcommand{\perltqaGeminiGapClosed}{-0.567}
\newcommand{\locoGeminiProGapClosed}{0.149} 
\newcommand{\pmemGeminiProGapClosed}{0.234}
\newcommand{\perltqaGeminiProGapClosed}{-0.520} 
\newcommand{\costModelParams}{19.8M}
\newcommand{\costLocoReduction}{82.7\%}
\newcommand{\costLocoLatency}{12} %
\newcommand{\costPmemReduction}{61.7\%}
\newcommand{\costPmemLatency}{9} 
\newcommand{\costPerltqaReduction}{52.9\%}
\newcommand{\costPerltqaLatency}{8} %

\title{Learning What to Keep:\\Online Semantic Retention for Long-Horizon LLM Contexts}

\author{
 \textbf{William Watson\textsuperscript{1}} \and
 \textbf{Nicole Cho\textsuperscript{2}},
\\
\\
 \textsuperscript{1}Carnegie Mellon University,
 \textsuperscript{2}Independent
}

\begin{document}
\maketitle
\begin{abstract}
Long-horizon LLM agents continually accumulate interaction history, 
but active context is finite: to continue operating, agents must 
\emph{decide what information to retain as context is compacted}, 
before knowing what future tasks will need.
We study this decision as bounded \emph{online semantic retention}, 
in which each arriving memory must be rejected or admitted by evicting 
an incumbent under a fixed budget $B$.
We introduce \SAVOR{}, a Slate-Aware Valuation for Online Retention 
policy that jointly scores all
$B+1$ potential removals. 
After a conversation trajectory ends, one-step hindsight judges each removal by 
how many future tasks the remaining memory can still support, 
yielding pairwise supervision while keeping inference causal.
Across LoCoMo, PersonaMem-v2, and PerLTQA,
the best fixed heuristic changes with the stream, 
and no fixed rule is reliable across all three.
Trained jointly, \SAVOR{} 
closes 37.8\%, 39.3\%, and 59.4\% of the random-to-oracle 
gap on test trajectories, respectively,
outperforming the best heuristic by 19.3, 1.6, and 23.2 points 
and the best Gemini rater by 14.1, 2.9, and 79.6 points. 
\SAVOR{} \emph{gatekeeps} when most arrivals are noise and 
\emph{curates} when nearly every memory is evidence, 
while deciding in 8--12 ms on CPU.
\end{abstract}

\begin{figure}[t]
\centering
\includegraphics[width=\linewidth]{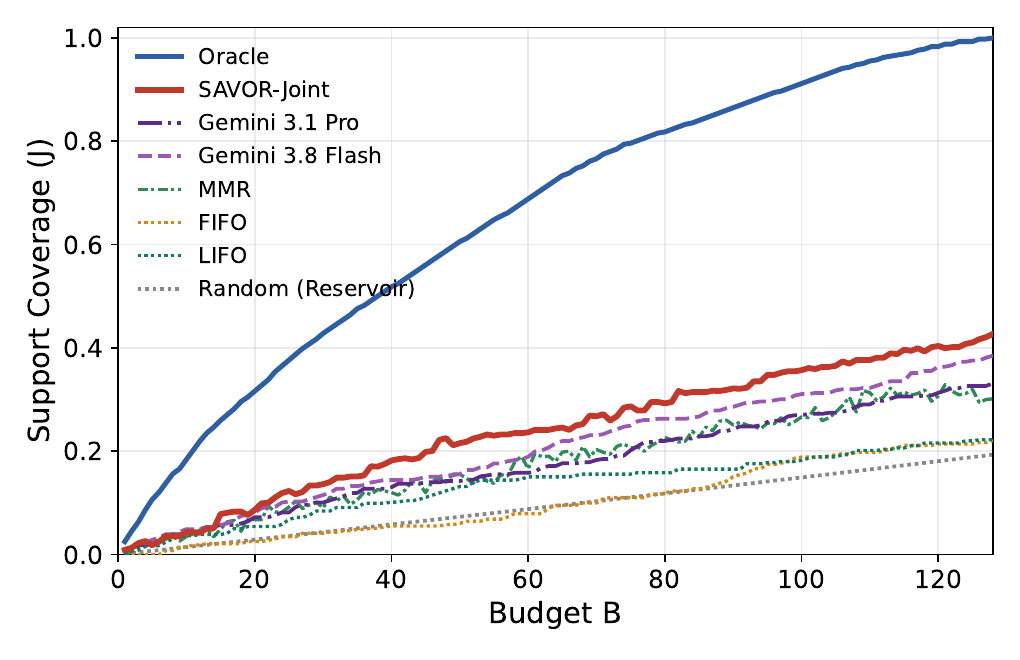}
\vspace{-10mm}
\caption{
\textbf{LoCoMo support coverage across memory budgets $B\in\{1,\dots,128\}$.}
Pooled over two dev trajectories and one held-out train trajectory,
\SAVORjoint{} exceeds zero-shot Gemini raters at every budget 
and every causal heuristic at 124 of 128 budgets, 
recovering 25.8\% of the Random-to-Oracle gap across the sweep.
}
\label{fig:teaser}
\vspace{-4mm}
\end{figure}

\section{Introduction}
\label{sec:intro}

Long-running LLM interactions eventually produce more information than can
remain in the active context window indefinitely
\citep{packer2024memgptllmsoperatingsystems,
liu2023lostmiddlelanguagemodels,
wu2025longmemevalbenchmarkingchatassistants,laban2026llms}.
This creates challenges in memory management, drawing parallels with human
cognition across three tiers of study:
\emph{representation}, which turns prior interactions into memories;
\emph{retention}, which determines what remains available over time; and
\emph{recall}, which selects stored information for a later task
\citep{craik_jennings_1992,tulving1973encoding,baddeley1992working,
wu2025humanmemoryaimemory}.
Existing LLM memory work has largely emphasized how memories are represented
and stored
\citep{packer2024memgptllmsoperatingsystems,
park2023generativeagentsinteractivesimulacra,
zhong2023memorybankenhancinglargelanguage},
and how they are recalled once the task is known, commonly 
referred to as retrieval-augmented generation (RAG)
\citep{lewis2021retrievalaugmentedgenerationknowledgeintensivenlp,
pmlr-v162-borgeaud22a}.

Retention, in contrast, must decide what survives \emph{before} knowing what
the future tasks are.
We study this problem as \textbf{online semantic retention}: 
content-aware selection among memories that arrive
sequentially as conversations unfold, 
when only a budget of $B$ can remain active in the model's
context window, and discarded memories cannot be
recovered. At capacity, each arrival is either rejected or admitted by evicting
an incumbent.
This decision is difficult for three reasons. 
First, its consequences are
revealed only later, when future tasks reveal whether the 
retained information was useful
\citep{joulani2013online,quanrud2015online,pikeburke2018bandits}.
Second, under our definition of coverage, 
a task is covered only if \textit{all} of its necessary memories survive.
Therefore, coverage is supermodular: the value of retaining one memory
can depend on which supporting memories remain. 
Thus, any replacement decision must assess 
the value of the entire successor slate, rather than each memory
independently
\citep{lin-bilmes-2011-class}.
Finally, each removal changes the slate faced by later decisions, so early
errors alter downstream states and can compound through the rollout
\citep{sleator1985amortized,ross2011reduction}.

Thus, with a slate of $B$ items and a newly arriving memory $x_t$, we evaluate 
the utility of each successor slate of size $B$, 
(i.e., remove incumbent $a$ for $x_t$, remove incumbent $b$ for $x_t$, reject $x_t$, etc.).
After a conversation trajectory ends, one-step hindsight scores each
successor slate by how many future tasks the 
remaining memories can \emph{fully} support
\citep{andrychowicz2018hindsight,
gao2024hindsightpreferencelearningoffline}, and a Bradley--Terry objective
learns the resulting pairwise ranking
\citep{BradleyTerry1952}.
Comparing all potential successor slates provides supervision 
beyond the removal chosen by the hindsight reference policy,
while future tasks and support labels remain unavailable at inference. 
We therefore introduce \SAVOR{} (Slate-Aware Valuation for Online Retention), 
which evaluates each
\emph{removal in context of the slate it leaves behind}, rather than scoring
memories independently
\citep{ie2019slateq,bello2019seq2slate}.

Across LoCoMo \citep{maharana-etal-2024-evaluating}, PersonaMem-v2
\citep{jiang2025personamemv2personalizedintelligencelearning}, and PerLTQA
\citep{du-etal-2024-perltqa}, 
the strongest heuristic changes from 
MMR (Maximal Marginal Relevance), to
LIFO (Last-In, First-Out), to FIFO (First-In, First-Out), respectively;
no single rule is reliable across all three
(Table~\ref{tab:main-results}). 
In contrast,
\SAVORjoint{}, which is \SAVOR{} trained jointly on all three benchmarks, 
closes $37.8\%$,
$39.3\%$, and $59.4\%$ of the Random-to-Oracle gap on test trajectories,
respectively, outperforming the best heuristic and zero-shot Gemini rater on
every benchmark.
Its retention behavior shifts with stream composition: when evidence is sparse,
it predominantly rejects arrivals (\emph{gatekeeping}); when evidence is dense,
it more often admits arrivals by evicting incumbents (\emph{curation}).
Ranking all potential removals helps transfer to slates 
produced by the learned policy's own earlier decisions:
despite lower offline accuracy at selecting the hindsight-best removal
($75\%$ vs.\ $91\%$), it improves its gap-closed score ($\Gamma$) by $0.096$ on
PersonaMem-v2 and $0.126$ on PerLTQA relative to training only against the
reference action, though it costs $0.050$ on LoCoMo.

The main contributions of this work are:
\textbf{(1) Online semantic retention:}
a formulation of bounded LLM memory under unknown future demand, with
slate-dependent all-support coverage and closed-loop evaluation across budgets;
\textbf{(2) Slate-conditioned hindsight learning:}
\SAVOR{}, which scores removals in the context of the slate they leave behind
and learns their ranking from one-step hindsight without future-task
information at inference; and
\textbf{(3) One learned policy across retention regimes:}
a jointly trained policy that outperforms fixed temporal, diversity-based, and
zero-shot LLM policies across three benchmarks while adapting between
gatekeeping and curation.

\begin{figure*}[t]
    \centering
    \includegraphics[
        width=\textwidth,
        trim={0.30in 3.37in 0.27in 0.55in},
        clip
    ]{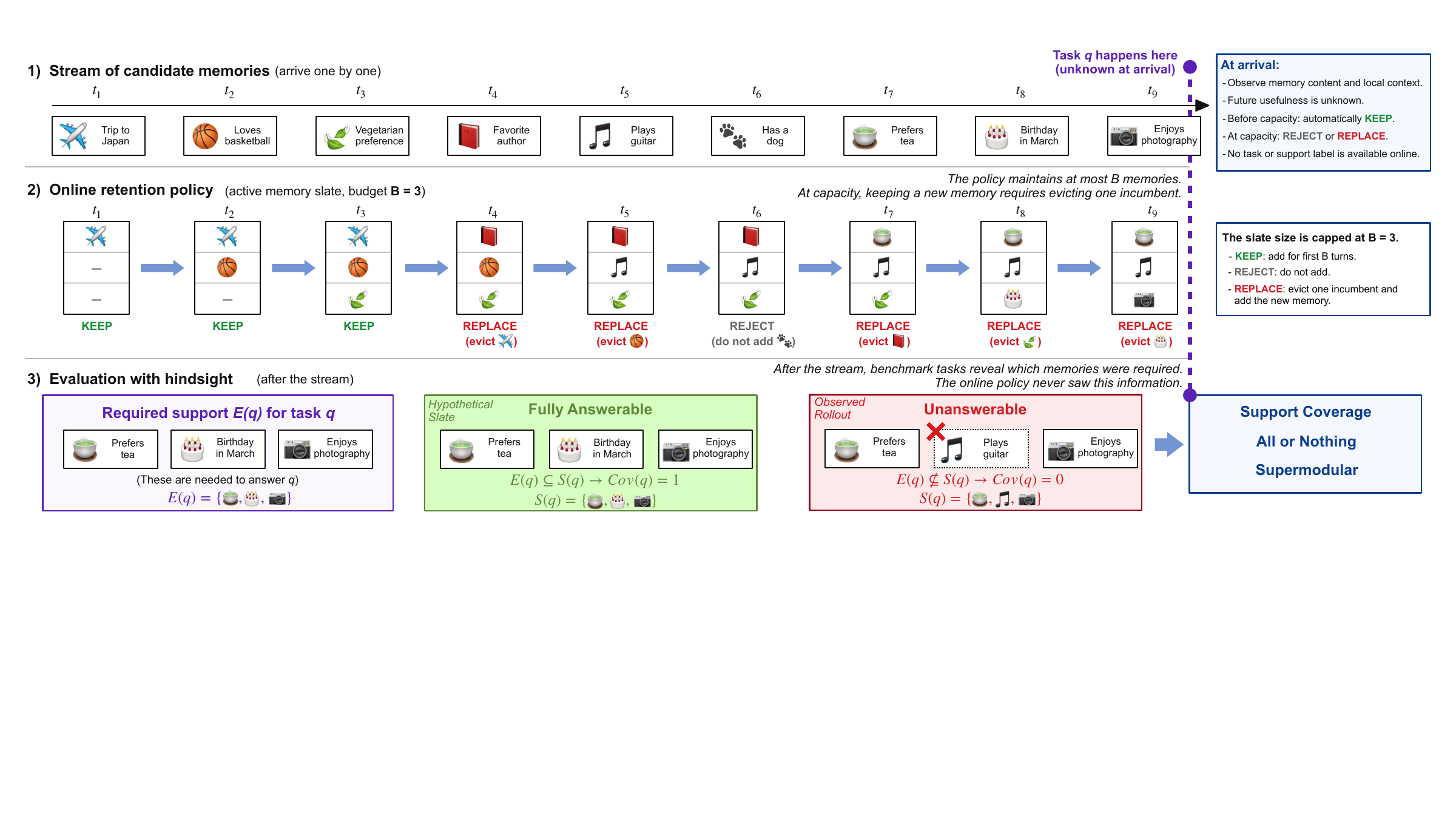}
    \vspace{-7mm}
    \caption{
    \textbf{Online semantic retention as bounded slate maintenance.} 
    Memories arrive one at a time,
    and under a fixed budget $\budget$ the policy
    keeps, rejects, or replaces memories using only information available so far.
    Future tasks provide hindsight evidence only for training and
    evaluation.
    }
    \label{fig:online-retention-slate}
    \vspace{-4mm}
\end{figure*}

\vspace{-2pt}
\section{Related Work}
\label{sec:related}
\vspace{-5pt}
\textbf{LLM memory and retrieval.}
Long-term LLM memory systems extend finite active context through
memory writing, summarization, and external storage
\citep{packer2024memgptllmsoperatingsystems,
park2023generativeagentsinteractivesimulacra,
zhong2023memorybankenhancinglargelanguage,
mem0,memoryr1,yu2026agenticmemorylearningunified}.
Retrieval selects evidence once a query is known
\citep{lewis2021retrievalaugmentedgenerationknowledgeintensivenlp,
pmlr-v162-borgeaud22a,guu2020realm,karpukhin2020dense}, while prompt
compression reduces available context for efficient inference
\citep{jiang-etal-2023-llmlingua,jiang-etal-2024-longllmlingua}.
Learned eviction methods predict reuse for individual memories
\citep{lia2026learningforgetlonghorizonagent} or future attention for cached
tokens \citep{moschella2026learning}.
The appropriateness of memory also varies by task
\citep{mireshghallah2026cimemories}.
We ask\emph{which
memories should survive under a fixed budget before future demand is known}, given their interdependence?

\vspace{-2pt}
\paragraph{Online selection and learned eviction.}
Paging, cache replacement, and streaming selection maintain
bounded sets as items arrive
\citep{sleator1985amortized,borodin1998online,
badanidiyuru2014streaming}.
With future accesses known, Belady's rule gives the optimal eviction
\citep{belady1966study}; PARROT instead learns to imitate hindsight
decisions from causal access histories \citep{pmlr-v119-liu20f}.
These address capacity-constrained decisions, but not
set-dependent utility under unknown demand.
Contextual bandits \citep{cho2025querybandits, cho2026size} exploit linguistic features~\citep{watson2026what}. Retention additionally requires
accounting for how each action changes future states.
Slate methods show that an item's outcome can
depend on what is selected with it
\citep{ie2019slateq,bello2019seq2slate}.
Online semantic retention combines both:
decisions are made \emph{sequentially under a fixed budget}, while
utility depends on \emph{sets of memories that jointly support future tasks}.

\paragraph{Hindsight supervision and imitation.}
Hindsight methods turn post-trajectory outcomes into supervision
for earlier decisions
\citep{andrychowicz2018hindsight,
gao2024hindsightpreferencelearningoffline,
zhang2023wisdomhindsightmakeslanguage,watson2025there}.
Imitation learning shows that policies trained on reference states may
encounter different states when rolled out
\citep{ross2010efficientreductions,ross2011reduction,
ross2014reinforcement,li2026revisitingdaggererallmagents}, 
while
learning-to-search methods address learning from imperfect
references
\citep{Daume2009,pmlr-v37-changb15,pmlr-v70-sun17d,bahdanau2017an}.
\SAVOR{} applies these ideas to retention by ranking all potential removals at
reference states from completed trajectories, 
\emph{extending supervision beyond the reference action}
(\S\ref{sec:hindsight}).

\section{Online Semantic Retention}
\label{sec:method}

\subsection{Bounded Online Retention}
\label{sec:problem}
\textbf{Stream and slate.}
Candidate memories $x_1,\ldots,x_T$ arrive sequentially under a fixed budget
$B$.
Before arrival $x_t$, the retained slate is $S_t$ with $|S_t|\le B$. 
Once the slate is full, i.e.
$|S_t|=B$, $x_t$ and the $B$ incumbents form the candidate set
$
C_t=S_t\cup\{x_t\}=\{c_{t,1},\ldots,c_{t,B+1}\}.
$

\paragraph{Removal actions.}
At capacity, an action $a_t\in\mathcal A_t=\{1,\ldots,B+1\}$ 
selects one candidate to remove:
$
S_{t+1}=C_t\setminus\{c_{t,a_t}\}.
$
Removing $x_t$ rejects the arrival; removing an incumbent admits it in that 
memory's place.
We therefore formulate retention through its complement:
every action scores a \emph{removal}, and whatever is not removed remains.

\paragraph{Causal state.}
The policy observes $s_t=(S_t,x_t,H_t,t)$,
where $H_t$ contains the memories from the last $N{=}20$ stream positions that
are no longer in the slate \citep{rae2020compressive,bulatov2022recurrent}. It contains only information observed by time $t$: no future memory,
task, or support annotation is available to the policy.
A policy $\pi$ maps $s_t$ to $a_t$ and, after the final arrival, produces
$S_{T+1}$.

\paragraph{All-support coverage.}
Future tasks are represented by probes
$\mathcal P_T=\{q_1,\ldots,q_M\}$,
available only for training supervision and
evaluation. Let $E(q)$ denote the memories required by probe $q$. A probe is
covered only when \emph{all} of its required evidence survives:
\[
\begin{gathered}
\mathrm{Cov}(q;S)
=
\mathbf 1\!\left[E(q)\subseteq S\right],\\
U(S;\mathcal P)
=
\frac{1}{|\mathcal P|}
\sum_{q\in\mathcal P}
\mathrm{Cov}(q;S).
\end{gathered}
\label{eq:coverage}
\]
Thus, keeping two of three required memories receives the same credit as
keeping none; \S\ref{sec:appendix-coverage-vs-recall} motivates this
all-or-nothing criterion.

The retention objective at budget $B$ is the expected coverage of the final
slate:
\begin{equation}
J_\pi(B)
=
\mathbb E_\pi
\left[
U(S_{T+1};\mathcal P_T)
\right].
\label{eq:objective}
\end{equation}
The policy must therefore preserve evidence for tasks it has not observed
while acting only on information available so far.

\subsection{Slate-Conditioned Removals}
\label{sec:set_policy}

\paragraph{Why removals must be slate-conditioned.}
Under all-support coverage, the effect of keeping a memory can depend on which
other memories survive. In fact, $U$ is monotone supermodular: for any slate
$S$ and memories $u,v\notin S$,
\[
\begin{aligned}
&U(S\cup\{u,v\};\mathcal P)+U(S;\mathcal P)\\
&\quad\geq
U(S\cup\{u\};\mathcal P)+U(S\cup\{v\};\mathcal P).
\end{aligned}
\label{eq:supermodular}
\]
Each coverage indicator is a unanimity game, so nonnegative sums preserve
supermodularity
\citep{Shapley1971,Topkis1998}
(proof in \S\ref{sec:appendix-proofs}).
Thus, the same memory can be safe to remove in one slate and critical in
another, depending on which supporting memories remain. A score based only on
the candidate itself cannot distinguish these cases. \SAVOR{} instead scores
each removal conditioned on the full candidate slate.

\paragraph{Causal candidate representation.}
Each candidate $c_{t,i}$ is represented by
$z^{(0)}_{t,i}$, which combines a frozen text embedding with causal features
such as how long the memory has been held.
We encode the recent off-slate history $H_t$ as a history token $h_t$;
this gives the controller information about recent retention decisions without
allowing discarded memories to re-enter the slate.
Let
\[
\setlength{\abovedisplayskip}{5pt}
\setlength{\belowdisplayskip}{5pt}
Z_t^{(0)}
=
[z^{(0)}_{t,1},\ldots,z^{(0)}_{t,B+1}]^\top
\in\mathbb R^{(B+1)\times d}.
\]
Because candidate order is arbitrary, a permutation-equivariant set encoder
$F_\theta$
\citep{3294996.3295098,lee2019set}
contextualizes every candidate against the other $B+1$ candidates and $h_t$:
\[
\setlength{\abovedisplayskip}{5pt}
\setlength{\belowdisplayskip}{5pt}
Z_t
=
F_\theta\!\left(Z_t^{(0)};h_t\right)
\in\mathbb R^{(B+1)\times d}.
\label{eq:set_encoder}
\]
Its row $z_{t,a}$ therefore represents candidate $a$ in the context of the
current removal decision.

\paragraph{Removal scoring.}
A linear removal head assigns each potential removal a scalar score
$r_\theta(s_t,a)=w^\top z_{t,a}+b$.
Higher scores indicate a stronger preference for removing $c_{t,a}$.
Because $z_{t,a}$ is conditioned on the full candidate slate, the same memory
can receive a different removal score in a different slate.
The policy therefore evaluates a removal through the successor slate
$C_t\setminus\{c_{t,a}\}$ it leaves behind, rather than through the candidate
in isolation.

\subsection{Hindsight Removal Preferences}
\label{sec:hindsight}

\paragraph{One-step hindsight proxy.}
The consequence of a removal is only observable later, once future tasks are
known. Completed training trajectories therefore let us supervise earlier
decisions in hindsight
\citep{andrychowicz2018hindsight,
gao2024hindsightpreferencelearningoffline},
while inference remains causal.
Ideally, we would label action $a$ by its full \emph{cost-to-go},
\[
Q^{\pi}(s_t,a)
=
\mathbb E_{\pi}
\!\left[
U(S_{T+1};\mathcal P_T)
\mid s_t,a
\right],
\]
the expected final coverage after taking $a$ and continuing with policy $\pi$
\citep{ross2014reinforcement}.
Computing this quantity for every potential removal would require a full rollout
per action, so we instead construct a one-step hindsight proxy
\citep{645528.657613,
sun2018truncatedhorizonpolicysearch,3540261.3541299}.

\begin{figure}[t]
\centering
\includegraphics[width=\linewidth]{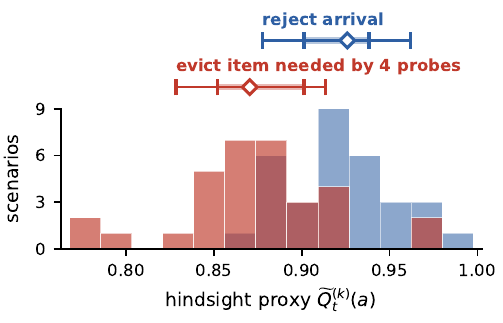}
\vspace{-8mm}
\caption{\textbf{Scenario-conditioned hindsight values at one LoCoMo decision.} 
$K{=}32$ sampled futures compare rejecting the arrival with evicting an item
supporting four unresolved probes. 
Bars show scenario values; the markers above denote the
$0.1$, $0.25$, $0.5$, $0.75$, and $0.9$ quantile targets for the auxiliary
head. 
Evicting the supporting item
broadens and shifts the value distribution downward. In this example, the
hindsight supervision therefore prefers rejecting the arrival.
}
\label{fig:qk-histogram-main}
\vspace{-4mm}
\end{figure}

Let $\mathcal Q_t\subseteq\mathcal P_T$ be the probes not yet posed at step
$t$. For removal $a$, we freeze its successor slate
$S^a_{t+1}=C_t\setminus\{c_{t,a}\}$
and draw $K{=}32$ bootstrap scenarios
$\omega_t^{(1)},\ldots,\omega_t^{(K)}$, each containing
$|\mathcal Q_t|$ probes sampled with replacement from $\mathcal Q_t$.
The hindsight score under scenario $k$ is
\[
\widetilde Q_t^{(k)}(a)
=
U\!\left(S^a_{t+1};\omega_t^{(k)}\right),
\qquad
k=1,\ldots,K,
\]
the fraction of that sampled future supported by the slate left after removing
$a$ (\Cref{fig:qk-histogram-main}).
This proxy is exact at the end of the stream; earlier, it ignores later
arrivals and corrective swaps.
Crucially, every removal at state $s_t$ is evaluated against the same
$\omega_t^{(k)}$, so differences between actions reflect the removal, not
the bootstrap draw (\S\ref{sec:appendix-scenario-labels}).

\paragraph{Scenario preferences.}
Each sampled future induces an ordering over removals. For actions $a$ and
$b$, let $a\succ_k b$ when
$\widetilde Q_t^{(k)}(a)>\widetilde Q_t^{(k)}(b)$ and
$a\sim_k b$ when the two are equal.
Pooling these outcomes gives the soft preference 
\citep{furuta2024geometricaveragedpreferenceoptimizationsoft}, for $a$ listed
before $b$ in $C_t$,
\begin{equation}
\setlength{\abovedisplayskip}{4pt}
\setlength{\belowdisplayskip}{4pt}
p_{ab}
=
\frac{1}{K}
\sum_{k=1}^{K}
\mathbf 1(a\succ_k b),
\label{eq:scenario_preference}
\end{equation}
so a scenario with $a\sim_k b$ counts toward $b$, and a pair tied in every future
receives $p_{ab}=0$, which favors rejecting the arrival, listed last, over
evicting an equally useful incumbent (\Cref{sec:appendix-transfer-ablation}).
Thus, $p_{ab}=1$ when every sampled future prefers removing $a$, while
$p_{ab}=0.5$ indicates no aggregate preference.
Unlike a hard ordering based only on mean hindsight scores, $p_{ab}$ preserves
how consistently the sampled futures prefer one removal over the other
(\Cref{sec:results-set,sec:discussion}).

\paragraph{Pairwise preference learning.}
At inference, the policy only needs to rank the potential removals, so we train
$r_\theta$ from pairwise preferences rather than regress absolute coverage.
For actions $a$ and $b$, a Bradley--Terry model predicts
\[
\setlength{\abovedisplayskip}{4pt}
\setlength{\belowdisplayskip}{4pt}
\begin{aligned}
\hat p_{ab}
&=
\widehat P_\theta(a\succ b\mid s_t)\\
&=
\sigma\!\left(
\frac{
r_\theta(s_t,a)-r_\theta(s_t,b)
}{
\tau_{\mathrm{BT}}
}
\right),
\end{aligned}
\label{eq:bt_probability}
\]
where $\sigma$ is the logistic sigmoid and
$\tau_{\mathrm{BT}}{=}1.5$
\citep{BradleyTerry1952}.
When $p_{ab}>\tfrac12$, the target therefore pushes removal $a$ above $b$.

We weight each pair by agreement across sampled futures,
$w_{ab}=|2p_{ab}-1|$,
which is graded between $0$, when the scenarios split evenly, and $1$, 
when they all favor one removal or all tie.
The per-state ranking loss is
\begin{equation}
  \setlength{\abovedisplayskip}{4pt}
\setlength{\belowdisplayskip}{4pt}
\begin{aligned}
\mathcal L_{\mathrm{BT}}
&=
-\frac{1}{W_t}
\sum_{a<b}
w_{ab}
\Bigl[
p_{ab}\log \hat p_{ab}\\
&\qquad\qquad
+
(1-p_{ab})\log(1-\hat p_{ab})
\Bigr],
\end{aligned}
\label{eq:bt_loss}
\end{equation}
where the sum covers every pair of potential removals
$a,b\in\mathcal A_t$ and
$W_t=\sum_{a<b}w_{ab}$.
Pairs with mixed scenario outcomes therefore contribute less, while each
decision state receives equal weight.

\vspace{-5pt}
\paragraph{Distributional auxiliary.}
The pairwise target preserves which removal is preferred but discards the
spread of its hindsight scores across sampled futures.
We therefore add a training-only quantile head 
so the shared representation
also captures this variation
\citep{dabney2018distributional}.
For
$\mathcal T=\{0.1,0.25,0.5,0.75,0.9\}$,
the head
$\mathbb R^d\rightarrow\mathbb R^{|\mathcal T|}$
maps $z_{t,a}$ to predicted quantiles
$\hat q_{\theta,\tau}(s_t,a)$ of
$\{\widetilde Q_t^{(k)}(a)\}_{k=1}^{K}$.
We fit these predictions with the pinball loss
\citep{koenker1978regression}. 
For target
$\widetilde Q_t^{(k)}(a)$ and predicted $\tau$-quantile
$\hat q_{\theta,\tau}(s_t,a)$, let
\[
\setlength{\abovedisplayskip}{4pt}
\setlength{\belowdisplayskip}{4pt}
\epsilon_{t,a,\tau}^{(k)}
=
\widetilde Q_t^{(k)}(a)
-
\hat q_{\theta,\tau}(s_t,a).
\]
The pinball loss is
\[
\setlength{\abovedisplayskip}{4pt}
\setlength{\belowdisplayskip}{4pt}
\rho_\tau(\epsilon)
=
\epsilon\left(\tau-\mathbf 1[\epsilon<0]\right),
\]
giving
\begin{equation}
  \setlength{\abovedisplayskip}{4pt}
\setlength{\belowdisplayskip}{4pt}
\mathcal L_{\mathrm{QR}}
=
\frac{1}
{K|\mathcal A_t||\mathcal T|}
\sum_{k=1}^{K}
\sum_{a\in\mathcal A_t}
\sum_{\tau\in\mathcal T}
\rho_\tau\!\left(
\epsilon_{t,a,\tau}^{(k)}
\right).
\label{eq:quantile_loss}
\end{equation}
The total training loss is
\[
\setlength{\abovedisplayskip}{4pt}
\setlength{\belowdisplayskip}{4pt}
\mathcal L
=
\mathcal L_{\mathrm{BT}}
+
\lambda_{\mathrm{QR}}\mathcal L_{\mathrm{QR}},
\qquad
\lambda_{\mathrm{QR}}=0.3.
\label{eq:total_loss}
\]
so pairwise ranking remains the primary objective.

\subsection{Transfer Beyond Reference States}
\label{sec:state_shift}

\paragraph{Reference-to-learner state shift.}
Training states come from a greedy hindsight reference policy
$\pi_{\mathrm{ref}}$, which chooses the highest-scoring hindsight removal at
each step. At deployment, however, \SAVOR{} acts on its own
decisions. An early mistake therefore produces a slate absent from the
reference trajectory, changing the states faced by later decisions
\citep{ross2010efficientreductions,ross2011reduction}.

\vspace{-3pt}
\paragraph{Ranking all potential removals.}
Rather than supervise only the action chosen by $\pi_{\mathrm{ref}}$, each
reference state supplies preferences among all $B+1$ potential removals.
This provides supervision over alternatives to the reference action and
reduces dependence on staying exactly on the reference trajectory.
The construction is related to learning-to-search methods that compare
multiple actions at visited states
\citep{Daume2009,pmlr-v37-changb15,ross2014reinforcement};
unlike DAgger \citep{ross2011reduction}, we do not collect and relabel
learner-induced states.

\begin{table}[t]
\centering
\footnotesize
\setlength{\tabcolsep}{1.7pt}
\begin{tabular}{l|rrr|rr|rr}
\toprule
\textbf{Benchmark} & \textbf{Tr.} & \textbf{Dv.} & \textbf{Ts.} & \textbf{Items} & \textbf{Probes} & \textbf{Evid.} & \textbf{Multi} \\
\midrule
LoCoMo        & 6   & 2   & 2   & 588.2 & 152.9 & $25\%$ & $26\%$ \\
PersonaMem-v2 & 649 & 150 & 200 & 115.6 & 21.1  & $28\%$ & $52\%$ \\
PerLTQA       & 20  & 6   & 6   & 68.3  & 268.4 & $87\%$ & $0\%$ \\
\bottomrule
\end{tabular}
\vspace{-2.5mm}
\caption{
\textbf{Benchmark statistics.} Tr./Dv./Ts.: train, dev, and test trajectories.
Per-trajectory averages: Items (stream length), Probes (resolvable), Evid.\ (share of memories
that support some probe). Multi: share of all resolvable probes that need several memories.
}
\label{tab:dataset-stats}
\vspace{-4mm}
\end{table}

\vspace{-2pt}
\subsection{Inference-Time Policy}
\label{sec:inference}

At inference, \SAVOR{} uses no future tasks, support annotations, sampled
scenarios, or hindsight labels. Given state $s_t$, it scores all $B+1$ potential
removals in one forward pass and chooses
\(
a_t
=
\arg\max_{a\in\mathcal A_t}
r_\theta(s_t,a).
\label{eq:inference}
\)
The highest-scoring candidate is removed, producing
$S_{t+1}=C_t\setminus\{c_{t,a_t}\}$ for the next arrival.
Execution is greedy and causal.

\section{Evaluation Method}
\label{sec:evaluation}

\paragraph{Benchmarks and Splits.}
We evaluate on LoCoMo \citep{maharana-etal-2024-evaluating}, PersonaMem-v2
\citep{jiang2025personamemv2personalizedintelligencelearning}, and PerLTQA
\citep{du-etal-2024-perltqa} (Table~\ref{tab:dataset-stats}). 
Splits are trajectory-disjoint,
and supervision uses training trajectories only. 
For model selection, we pool dev with one leave-one-trajectory-out (LOTO)
fold: a training trajectory evaluated using a checkpoint trained on all
other training trajectories. 
Frozen models are then evaluated once on test
(\S\ref{sec:appendix-splits}).

\paragraph{Comparison Policies.}
We compare
\textbf{Random} (reservoir sampling);
\textbf{FIFO}, which keeps the most recent memories;
\textbf{LIFO}, which keeps the earliest;
\textbf{MMR}, which favors semantic diversity using EmbeddingGemma embeddings
\citep{goldstein-carbonell-1998-summarization,embedding_gemma_2025};
\textbf{Item-only}, a hindsight scorer that evaluates each memory
independently;
\textbf{Masked \SAVOR{}}, a parameter-matched control that blocks attention
between candidates;
\textbf{Gemini 3.8 Flash} and \textbf{Gemini 3.1 Pro}, zero-shot independent
memory raters; and
\textbf{Oracle}, a greedy hindsight policy using future support
labels.
The Gemini raters are uncontrolled references because benchmark content may
appear in pretraining data. Additional learned baselines, including behavior
cloning, a usefulness classifier, PPO on coverage, and RL-style retention
methods, appear in \S\ref{sec:appendix-learned-baselines}.

\vspace{-1pt}
\paragraph{Implementation.}
\label{sec:implementation}
All learned policies and MMR use frozen EmbeddingGemma representations
\citep{embedding_gemma_2025}.
\SAVOR{} applies a 7-layer Set Transformer
\citep{lee2019set} with $19.8$M trainable parameters
(\S\ref{sec:appendix-architecture}, Figure~\ref{fig:savor-architecture}).
Models are trained on decisions mined at a single budget
($B{=}64$ for LoCoMo and PersonaMem-v2; $B{=}32$ for PerLTQA), then evaluated
without retraining at every budget from $1$ to $128$.
\SAVORspec{} trains one model per benchmark, whereas \SAVORjoint{} trains one
model across all three with equal benchmark sampling and no benchmark
identifier (\S\ref{sec:appendix-joint}).

\vspace{-1pt}
\paragraph{Evaluation Procedure and Measures.}
We evaluate each policy across memory budgets
$B\in\{1,\ldots,128\}$, restricted to budgets below the trajectory length.
At each budget, the policy acts causally at every arrival once the slate is
full, and we score only the final slate using $J_\pi(B)$
(\Cref{eq:objective}).
Thus, each policy produces a coverage curve over memory capacity rather than 
at a single budget.
We summarize each budget sweep by the fraction of the Random-to-Oracle area
recovered, which we call the gap-closed score $\Gamma$:
\begin{equation}
  \setlength{\abovedisplayskip}{4pt}
\setlength{\belowdisplayskip}{4pt}
\Gamma(\pi)
=
\frac{
\displaystyle
\int_{\mathcal B}
\left[J_\pi(B)-J_{\mathrm{rand}}(B)\right]\,dB
}{
\displaystyle
\int_{\mathcal B}
\left[J_{\mathrm{oracle}}(B)-J_{\mathrm{rand}}(B)\right]\,dB
}.
\label{eq:gap_closed}
\end{equation}
By construction, Random scores $0$ and the Oracle $1$; negative values indicate
performance below Random.
Support coverage correlates with answer accuracy
($0.70$ on LoCoMo, $0.78$ on PerLTQA, $0.41$ on PersonaMem-v2;
\S\ref{sec:appendix-downstream-qa}).

\begin{table*}[t]
\centering
\small
\setlength{\tabcolsep}{3.2pt}
\begin{tabular}{@{}c l rrr || rr || rrr || rr@{}}
\toprule
& & \multicolumn{3}{c||}{\textbf{Heuristics}} & \multicolumn{2}{c||}{\textbf{Zero-shot LLM}}
& \multicolumn{3}{c||}{\textbf{Specialist}} & \multicolumn{2}{c}{\textbf{Joint}} \\
\cmidrule(lr){3-5}
\cmidrule(lr){6-7}
\cmidrule(lr){8-10}
\cmidrule(lr){11-12}
& \textbf{Benchmark}
& \textbf{FIFO}
& \textbf{LIFO}
& \textbf{MMR}
& \makecell{\textbf{Gemini}\\\textbf{3.8 Flash}}
& \makecell{\textbf{Gemini}\\\textbf{3.1 Pro}}
& \makecell{\textbf{Item-}\\\textbf{only}}
& \textbf{Masked}
& \makecell{\textbf{\SAVOR}\\\textbf{Spec.}}
& \textbf{Masked}
& \makecell{\textbf{\SAVOR}\\\textbf{Joint}} \\
\midrule
\multirow{3}{*}{%
  \rotatebox[origin=c]{90}{%
    {\footnotesize\itshape\makecell[c]{Dev +\\LOTO}}%
  }%
}
& LoCoMo        & \cellcolor[rgb]{0.989,0.992,0.996}\locoFifoGapClosed & \cellcolor[rgb]{0.943,0.960,0.979}\locoLifoGapClosed & \cellcolor[rgb]{0.872,0.912,0.952}\locoMmrGapClosed & \cellcolor[rgb]{0.832,0.884,0.937}\locoGeminiGapClosed & \cellcolor[rgb]{0.874,0.913,0.953}\locoGeminiProGapClosed & \cellcolor[rgb]{0.745,0.824,0.905}\itemOnlyGapClosed & \cellcolor[rgb]{0.757,0.832,0.909}\locoMaskedGapClosed & \cellcolor[rgb]{0.708,0.799,0.891}\textbf{\locoGapClosed} & \cellcolor[rgb]{0.825,0.880,0.935}\locoJointMaskedGapClosed & \cellcolor[rgb]{0.782,0.850,0.918}\locoJointGapClosed \\
& PersonaMem-v2 & \cellcolor[rgb]{0.985,0.990,0.994}\pmemFifoGapClosed & \cellcolor[rgb]{0.696,0.790,0.886}\pmemLifoGapClosed & \cellcolor[rgb]{0.967,0.902,0.911}\pmemMmrGapClosed & \cellcolor[rgb]{0.776,0.846,0.916}\pmemGeminiGapClosed & \cellcolor[rgb]{0.803,0.864,0.926}\pmemGeminiProGapClosed & \cellcolor[rgb]{0.714,0.803,0.893}\pmemItemOnlyGapClosed & \cellcolor[rgb]{0.686,0.783,0.882}\pmemMaskedGapClosed & \cellcolor[rgb]{0.684,0.782,0.882}\textbf{\pmemGapClosed} & \cellcolor[rgb]{0.692,0.788,0.885}\pmemJointMaskedGapClosed & \cellcolor[rgb]{0.685,0.783,0.882}\pmemJointGapClosed \\
& PerLTQA       & \cellcolor[rgb]{0.596,0.722,0.849}\perltqaFifoGapClosed & \cellcolor[rgb]{0.860,0.580,0.615}\perltqaLifoGapClosed & \cellcolor[rgb]{0.947,0.842,0.855}\perltqaMmrGapClosed & \cellcolor[rgb]{0.834,0.502,0.543}\perltqaGeminiGapClosed & \cellcolor[rgb]{0.848,0.543,0.581}\perltqaGeminiProGapClosed & \cellcolor[rgb]{0.767,0.839,0.913}\perltqaItemOnlyGapClosed & \cellcolor[rgb]{0.592,0.719,0.847}\perltqaMaskedGapClosed & \cellcolor[rgb]{0.533,0.678,0.825}\textbf{\perltqaGapClosed} & \cellcolor[rgb]{0.999,0.996,0.996}\perltqaJointMaskedGapClosed & \cellcolor[rgb]{0.580,0.711,0.843}\perltqaJointGapClosed \\
\midrule
\multirow{3}{*}{%
  \rotatebox[origin=c]{90}{\footnotesize\itshape Test}%
}
\csname @@input\endcsname tables/main_results_test_rows.tex 
\bottomrule
\end{tabular}
\vspace{-2.5mm}
\caption{
\textbf{Closed-loop retention across three benchmarks.} Gap-closed $\Gamma(\pi)$ ($0=$ Random,
$1=$ Oracle), pooled over dev plus the LOTO fold (top) and the held-out test trajectories ($2$,
$20$, and $6$; PersonaMem-v2's are a seeded random $20$ of $200$; bottom). \SAVORjoint{}: one model
for all three benchmarks, without benchmark labels; \SAVORspec{}: one per benchmark. Item-only scores
each memory alone ($45\times$ fewer parameters); Masked keeps each model's parameters but blocks
attention between candidates. Gemini: uncontrolled zero-shot references ($3$ dev and LOTO
trajectories per benchmark, all test trajectories). Bold: best causal policy; paired intervals in
Table~\ref{tab:paired-ci}.
}
\label{tab:main-results}
\vspace{-4.5mm}
\end{table*}

\section{Results}
\label{sec:results}

\subsection{Retention Across Benchmarks}
\label{sec:results-main}

The strongest fixed policy changes across benchmarks: MMR on LoCoMo, LIFO on
PersonaMem-v2, and FIFO on PerLTQA, and no fixed policy is strong across all
three benchmarks (Table~\ref{tab:main-results}).
On test trajectories, \SAVORjoint{} reaches
$\Gamma=0.378$, $0.393$, and $0.594$, respectively
(Random $=0$, Oracle $=1$), exceeding the strongest fixed policy by
$\Delta\Gamma=0.193$, $0.016$, and $0.232$ and the strongest zero-shot Gemini
rater by $0.141$, $0.029$, and $0.796$.
The closest fixed-policy comparison is PersonaMem-v2, where \SAVORjoint{}
exceeds LIFO by $0.016$ (95\% paired CI $[0.004,0.026]$);
Table~\ref{tab:paired-ci} reports paired intervals.
Each Gemini judgment costs a call ($1.8$\,s and \$0.0006 on LoCoMo), and a rater that
reads the whole slate would cost \$5--13 per thousand decisions; \SAVOR{} reads the slate
in $8$--$12$\,ms on a CPU (\S\ref{sec:appendix-cost}).

\subsection{One Policy Across Retention Regimes}
\label{sec:results-joint}

\SAVORjoint{} remains close to benchmark-specific specialists: on test it
differs from \SAVORspec{} by $+0.022$, $-0.002$, and $-0.033$ on LoCoMo,
PersonaMem-v2, and PerLTQA, with all paired intervals spanning zero
(\S\ref{sec:appendix-joint}). Specialists transfer less reliably: each falls
below \SAVORjoint{} on both other benchmarks, including the PersonaMem-v2
specialist on PerLTQA ($\Gamma=-0.460$; Table~\ref{tab:transfer}).
The joint model also changes behavior with evidence density, the average share
of a stream's memories that are evidence ($25\%$, $28\%$, and $87\%$;
Table~\ref{tab:dataset-stats}). It rejects $93\%$,
$92\%$, and $44\%$ of arrivals on LoCoMo, PersonaMem-v2, and PerLTQA,
respectively (Table~\ref{tab:policy-anatomy}); on the first two, admitted
arrivals are gold support $3.0$--$3.4\times$ as often as rejected ones,
whereas on PerLTQA it evicts by content in about half its decisions and
retains a slate with $88\%$ probe-supporting memories.
Traced rollouts show the same shift: \SAVORjoint{} exclusions are
$83.9\%$ safe and $10.8\%$ critical on LoCoMo and $76.7\%$ safe and
$7.6\%$ critical on PersonaMem-v2, while on PerLTQA most exclusions are
critical for every policy; FIFO has the lowest critical rate ($82.8\%$),
followed by \SAVORjoint{} ($84.9\%$)
(Table~\ref{tab:eviction-status-integrated}).

\paragraph{Unseen benchmarks.}
On three unseen benchmarks, CloneMem
\citep{hu-etal-2026-clonemem}, DialSim
\citep{kim2025dialsimdialoguesimulatorevaluating,
ai2026memorybenchbenchmarkmemorycontinual}, and M$^3$Exam
\citep{huang2026m3exambenchmarkingmultimodalmemory}, 
\SAVORjoint{} is
comparable to the strongest heuristic on CloneMem ($\Gamma=0.129$ versus $0.124$ for
LIFO) and below LIFO but above MMR on DialSim ($0.231$ vs.\ $0.304$ and $0.094$), 
but falls to
Random on M$^3$Exam ($-0.018$), where only FIFO improves over Random
(Table~\ref{tab:ood}).

\subsection{Which Design Choices Matter?}
\label{sec:results-set}

\paragraph{Set conditioning.}
Masking candidate-to-candidate attention at the same parameter count
(Table~\ref{tab:ablations-joint}) 
changes \SAVORjoint{} by $-0.051$ on LoCoMo, $-0.009$ on PersonaMem-v2, and
$-0.502$ on PerLTQA, where $\Gamma$ falls from $0.497$ to $-0.005$.
The specialist masked controls trail \SAVOR{} by $0.058$ on LoCoMo and
$0.069$ on PerLTQA and match it on PersonaMem-v2.
Item-only scoring, trained with the same hindsight supervision but without
candidate interactions, trails \SAVORspec{} on all benchmarks
(Table~\ref{tab:main-results}).
On PersonaMem-v2, where half the probes need several memories
(Table~\ref{tab:dataset-stats}), $11$ of $56$ attention heads attend to a candidate's
evidence partners more than $1.5\times$ as strongly as to unrelated memories (up to
$4.4\times$), a pairing learned without support labels
(\S\ref{sec:appendix-policy-anatomy}).

\begin{table}[t]
\centering
\small
\setlength{\tabcolsep}{2pt}
\begin{tabular}{lccc}
\toprule
 & \multicolumn{3}{c}{\textbf{Evaluated on} $\rightarrow$} \\
\cmidrule(lr){2-4}
\textbf{Trained on} $\downarrow$ & \textbf{LoCoMo} & \textbf{\makecell{Persona-\\Mem-v2}} & \textbf{PerLTQA} \\
\midrule
LoCoMo & \textbf{0.346} & 0.173 & 0.155 \\
PersonaMem-v2 & 0.068 & \textbf{0.374} & $-$0.460 \\
PerLTQA & 0.126 & 0.053 & \textbf{0.553} \\
\midrule
All three (\SAVORjoint{}) & 0.258 & 0.373 & 0.497 \\
\bottomrule
\end{tabular}
\vspace{-2mm}
\caption{\textbf{Specialists across benchmarks.} $\Gamma$ (dev plus LOTO) of each \SAVORspec{} by training benchmark, and of \SAVORjoint{}; bold: home benchmark; other cells are zero-shot.}
\label{tab:transfer}
\vspace{-5mm}
\end{table}

\begin{figure*}[t]
\centering
\includegraphics[width=0.92\textwidth]{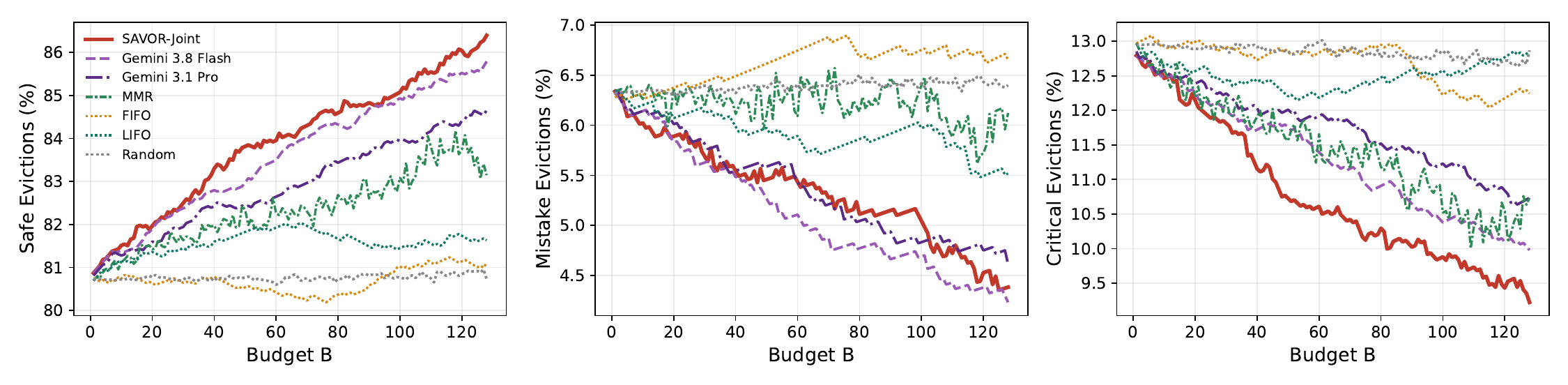}
\vspace{-5mm}
\caption{
\textbf{Exclusion quality across LoCoMo budgets.}
Excluded memories are \emph{safe} if they support no probe,
a \emph{mistake} if they are one of several memories required by a probe,
and \emph{critical} if they are a probe's sole support.
Rates are pooled over the LoCoMo dev and LOTO trajectories.
Oracle is omitted; Gemini raters are uncontrolled references.
\Cref{fig:pooled-grid-4x4} shows the corresponding curves for all three
benchmarks.
}
\label{fig:eviction-status}
\vspace{-4mm}
\end{figure*}

\paragraph{Ranking and quantile supervision.}
Neither objective alone reproduces \SAVORjoint{} across three benchmarks.
Removing the quantile auxiliary lowers PerLTQA from $\Gamma=0.497$ to
$0.372$, while quantile regression alone lowers PersonaMem-v2 from $0.373$
to $0.224$.
Hard pairwise labels outperform soft scenario preferences on LoCoMo and
PersonaMem-v2 but underperform them on PerLTQA.
For benchmark specialists, Bradley--Terry ranking alone suffices
(\S\ref{sec:appendix-transfer-ablation}).

\paragraph{All-removal supervision.}
Restricting training to comparisons involving the reference action changes
closed-loop $\Gamma$ by $+0.050$ on LoCoMo, $-0.096$ on PersonaMem-v2, and
$-0.126$ on PerLTQA relative to ranking all potential removals.
Uniform pair weights produce no material change
(Table~\ref{tab:ablations-joint}).

\paragraph{Learned baselines.}
On the same data, a logistic-regression usefulness classifier beats
\SAVORjoint{} on LoCoMo dev ($\Gamma=0.416$ vs.\ $0.258$) but stays near Random
on PerLTQA ($0.033$), behavior cloning falls below Random on PersonaMem-v2, and
PPO on final coverage trails on LoCoMo test ($0.283$ vs.\ $0.378$)
 (\S\ref{sec:appendix-learned-baselines}).

\paragraph{Training stability.}\hspace{-0.5em}
Across three seeds, \SAVORjoint{} varies by $\pm0.037$ on LoCoMo,
$\pm0.002$ on PersonaMem-v2, and $\pm0.029$ on PerLTQA
(Table~\ref{tab:seeds}).

\subsection{Offline Accuracy vs. Closed-Loop $\Gamma$}
\label{sec:results-offline}

Reference-only training raises held-out accuracy at selecting the
hindsight-best removal from $75\%$ to $91\%$, yet changes closed-loop
$\Gamma$ by $+0.050$, $-0.096$, and $-0.126$ on LoCoMo, PersonaMem-v2, and
PerLTQA relative to all-removal training
(\S\ref{sec:appendix-transfer-ablation}).
Behavior cloning matches \SAVORjoint{}'s offline accuracy ($74.9\%$ vs.\
$75.4\%$) yet falls below Random on PersonaMem-v2.
We therefore select models by closed-loop rollout.

\section{Discussion}
\label{sec:discussion}
\vspace{-1.5mm}

\paragraph{Bounded memory requires both gatekeeping and curation.}
\SAVORjoint{} rejects $93\%$ and $92\%$ of arrivals on LoCoMo and
PersonaMem-v2, but only $44\%$ on PerLTQA
(\S\ref{sec:results-joint}).
LoCoMo and PersonaMem-v2 therefore reward \emph{gatekeeping}---deciding what deserves
admission---whereas dense-evidence PerLTQA requires \emph{curation} among
useful memories.
Caching similarly separates admission from replacement
\citep{einziger2017tinylfu}, and context-compression systems allocate
preservation unevenly \citep{tang-etal-2026-read,jin-etal-2026-sara}.
That distinction also explains transfer: the PersonaMem-v2 specialist still
rejects $95\%$ of PerLTQA arrivals and falls to $\Gamma=-0.460$, whereas
\SAVORjoint{} changes behavior without benchmark identity.
General retention therefore requires adapting whether scarce capacity should
filter arrivals or discriminate among evidence worth keeping.
Our claim is therefore reliability across regimes, not the best score
everywhere: a logistic-regression model beats \SAVORjoint{} on LoCoMo
dev ($\Delta\Gamma=0.158$) but trails by $0.020$ on test, 
and stays near Random
on PerLTQA (\S\ref{sec:results-set}).

\vspace{-1.5mm}
\paragraph{Dense evidence makes retention increasingly relational.}
Masking candidate interactions changes \SAVORjoint{} by only $-0.051$ and
$-0.009$ on LoCoMo and PersonaMem-v2, but by $-0.502$ on PerLTQA
(\S\ref{sec:results-set}).
Thus slate dependence becomes operationally decisive when useful memories
compete for capacity, as in slate-based decisions where an item's value
depends on its companions \citep{ie2019slateq,bello2019seq2slate}.
Context compression likewise preserves information using redundancy,
attention, or query relevance
\citep{li-etal-2023-compressing,zeng-etal-2026-attn,
cao-etal-2024-retaining}, but online retention acts before the future need is
known.
The relevant object is therefore the evidence configuration left after
removal, not an independent importance score for each memory.

\vspace{-1.5mm}
\paragraph{Retention must be evaluated in closed loop.}
Each removal changes the states later decisions face, the distribution shift
studied in imitation learning and learning to search
\citep{ross2010efficientreductions,ross2011reduction,pmlr-v37-changb15,
pmlr-v70-sun17d}.
Reference-only training raises held-out hindsight-removal accuracy from
$75\%$ to $91\%$, yet changes closed-loop $\Gamma$ by $-0.096$ on
PersonaMem-v2 and $-0.126$ on PerLTQA relative to all-removal training
(\S\ref{sec:results-offline}).
Learned cache replacement similarly uses future-aware supervision to train a
causal policy \citep{pmlr-v119-liu20f}.
Offline agreement with a reference is therefore only a surrogate for the
trajectory of retained information.

\vspace{-1.5mm}
\paragraph{Local hindsight trades horizon for tractability.}
One-step hindsight supplies dense supervision over every potential removal but
does not simulate later arrivals.
On LoCoMo, $29\%$ of eligible unresolved probes in the first stream quartile
still await supporting memories, versus $3\%$ in the last
(\S\ref{sec:appendix-label-horizon}).
This is the horizon--oracle tradeoff studied in imitation learning
\citep{pmlr-v70-sun17d,sun2018truncatedhorizonpolicysearch}: exact
full-horizon labels capture such dependencies but cost
$600$--$1{,}200\times$ more per state.
Longer-horizon reasoning should therefore matter most when future context can
make locally dispensable evidence indispensable.
Inference-time search has headroom: on LoCoMo, the best of ten rollouts
raises $\Gamma$ from $0.262$ to $0.362$, while its highest-rated
sample
reaches $0.292$ (\S\ref{sec:appendix-stochastic-rollout}).

\vspace{-1.5mm}
\section{Conclusion}
\label{sec:conclusion}
\vspace{-1mm}
We framed bounded LLM memory as \emph{online semantic retention}: preserving
evidence before future demand is known. 
Trained on hindsight comparisons among all removals,
\SAVOR{} adapts between gatekeeping and curation and outperforms 
every heuristic and zero-shot LLM rater across three benchmarks. 
Longer-horizon supervision and adaptation to unseen regimes remain open.

\clearpage


\section*{Limitations}
\label{sec:limitations}

Our evidence is limited by benchmark scale, replication, and the supervision
and evaluation assumptions studied here. Some benchmarks contain few independent
trajectories, and most ablations use a single seed; across replicated runs,
\SAVORjoint{} varies by $0.03$--$0.04$ on LoCoMo and PerLTQA, so smaller
ablation differences should be interpreted cautiously. Training uses one-step
hindsight values rather than exact cost-to-go, with the largest disagreement
early in the stream (\S\ref{sec:appendix-label-horizon}), motivating evaluation
by closed-loop rollout. Tie handling also matters: when all sampled futures
tie, we favor rejecting the arrival; splitting these ties evenly lowers
PersonaMem-v2 by $\Delta\Gamma=0.152$
(\S\ref{sec:appendix-transfer-ablation}). Evaluation relies on gold support
provenance and all-support coverage, which correlates with downstream answer
accuracy in our QA check (\S\ref{sec:appendix-downstream-qa}). Out of
distribution, \SAVORjoint{} often resembles LIFO and fails to adapt to the
recency-favoring M$^3$Exam stream (\S\ref{sec:appendix-ood}). We do not compare
against LLM-in-the-loop RL policies such as Memory-R1~\citep{memoryr1}, and we
study bounded retention with terminal evaluation, not archival retrieval or
mid-stream task serving.


\bibliography{custom}

\clearpage
\appendix

\section{Behavioral and Benchmark Analyses}
\label{sec:appendix-supplementary}

The appendix has four parts: behavioral and benchmark analyses (this section), statistical
evidence and robustness (\Cref{sec:appendix-statistics}), why \SAVORjoint{} works
(\Cref{sec:appendix-why}), and technical details (\Cref{sec:appendix-technical-details}).

\subsection{A Qualitative Walkthrough}
\label{sec:appendix-qualitative-example}

We follow real decisions of \SAVORjoint{} on each benchmark's LOTO trajectory at the paper's
budget (Table~\ref{tab:eviction-examples}).

\paragraph{A confident error.} At position $78$ of $369$ on LoCoMo \texttt{conv-30}, the joint
policy admits Jon's congratulations on Gina's new fashion piece and, at high confidence (margin
$7.43$), evicts

\begin{quote}\small\itshape
``Jon: Wow, Gina! You found the perfect spot for your store. Way to go, hard work's paying
off!''
\end{quote}

\noindent the sole gold support for \textit{``What did Jon say about Gina's progress with her
store?''} (gold answer: \textit{hard work's paying off}). Eviction is irreversible, so the probe
is unanswerable from the final slate however the answerer is built. Both messages carry real
content about Gina's business: the policy kept the wrong one of two plausible updates, after
holding the evicted one for $32$ positions. The LoCoMo specialist makes the same eviction.

\paragraph{A near-tie.} LoCoMo's lowest-margin eviction ($0.06$, position $200$) drops a message
about dance-studio flooring held for $164$ positions; it supports no probe, so the eviction is
safe. On PerLTQA, where nearly every memory is some probe's sole support, even the near-tie is
critical: at margin $0.21$ the policy evicts Zhang Xiaohong's gender, the only support of the probe
that asks for it.

\paragraph{A tighter budget.} At $B{=}5$ the joint policy makes only $4$ evictions on
\texttt{conv-30} and rejects all $200$ arrivals after position $168$ ($54\%$ of the stream). Its
last eviction discards

\begin{figure*}[t]
\centering
\includegraphics[width=\textwidth]{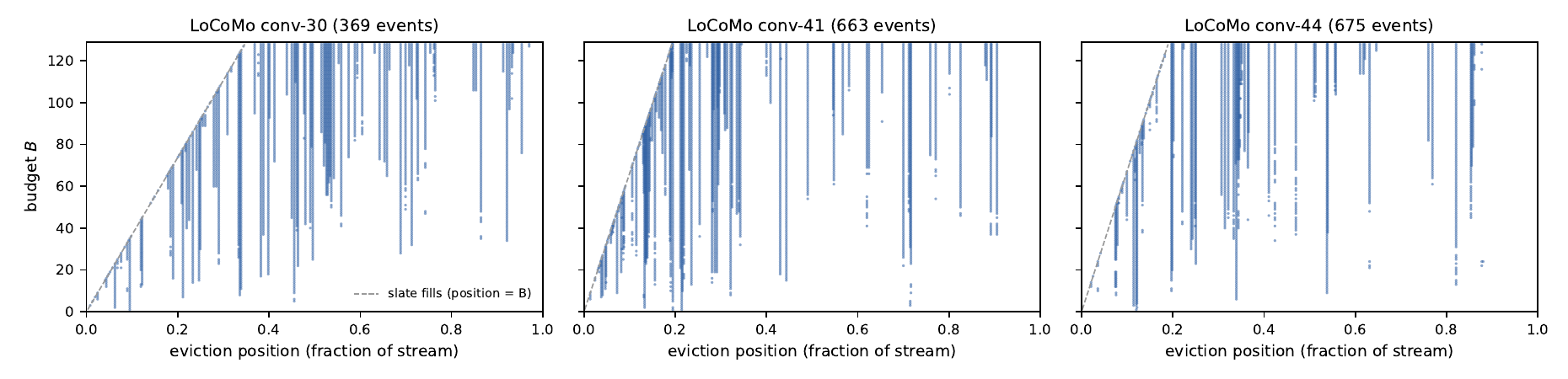}
\vspace{-10mm}
\caption{\textbf{Where \SAVORjoint{} evicts, at every budget}, on the three LoCoMo
evaluation trajectories. Each dot is one eviction: its position in the stream ($x$) and the rollout's
budget ($y$). No decision is made left of the dashed line, where the slate is still filling.}
\label{fig:eviction-timing}
\end{figure*}

\begin{quote}\small\itshape
``Jon: \ldots Lost my job as a banker yesterday, so I'm gonna take a shot at starting my own
business.''
\end{quote}

\noindent the sole support for \textit{``When Jon has lost his job as a banker?''}, a memory the
$B{=}64$ rollout keeps to the end. Larger budgets spread evictions later: on the three LoCoMo
evaluation trajectories, the share of the joint policy's evictions that fall in the first quarter
of its decisions is $67$--$100\%$ at $B\le8$, $50$--$77\%$ at $B{=}32$, and $28$--$70\%$ at
$B\ge64$ (ranges over trajectories and budgets), highest on \texttt{conv-41} and \texttt{conv-44},
where it revises the slate less late in the conversation (\Cref{fig:eviction-timing}). The slate freezes outright only at the smallest budgets: the last
eviction at $B\le5$ falls at $0.12$ of the stream on \texttt{conv-44}, $0.46$ on \texttt{conv-30},
and $0.71$ on \texttt{conv-41}.
The figure's vertical streaks are single arrivals that trigger an eviction at nearly every
budget, consistent with scoring a memory largely for what it is
(\Cref{sec:appendix-state-shift}).

\subsection{Eviction Failures and Their Dependence on Budget}
\label{sec:appendix-mistake-analysis}
\label{sec:appendix-eviction-vs-budget}

We cross-reference every eviction against the trajectory's gold-support sets. An eviction is
\emph{harmful} if the evicted event is evidence for some probe: \emph{critical} if it is the
only evidence of some probe, and a \emph{mistake} otherwise, when every probe it supports needs
other items too. Under all-support coverage both leave the probe unanswerable; the split
separates single-fact from multi-fact probes.

\paragraph{At one budget.} On LoCoMo \texttt{conv-30} at $B{=}64$, $8$ of \SAVORjoint{}'s $38$
evictions ($21\%$) are harmful: $2$ mistakes and $6$ ($16\%$) critical. PersonaMem-v2's LOTO
trajectory ($167$ events) is persona-conditioned writing assistance rather than episodic QA
(Table~\ref{tab:tasksemantics}); its rollout makes only $8$ evictions, $5$ of them mistakes that discard part of a
multi-memory support set. PerLTQA's ($68$ events, $B{=}32$) is the opposite:
structured biographical facts, each usually the sole support for its own probe, so $22$ of its $24$
evictions are critical. Table~\ref{tab:eviction-examples} shows the most confident harmful and the
lowest-margin eviction on each.

\begin{table*}[t]
\centering
\small
\setlength{\tabcolsep}{4pt}
\begin{tabular}{l r p{4.0cm} p{4.0cm} r r l}
\toprule
& \textbf{$t$} & \textbf{Evicted (incumbent)} & \textbf{Incoming (arrival)} & \textbf{Margin} & \textbf{Age} & \textbf{Outcome} \\
\midrule
\multirow{2}{*}{LoCoMo} & 78 & ``Jon: Wow, Gina! You found the perfect spot for your store. Way to go,...'' & ``Jon: Hey Gina! Congrats on the new fashion piece! Looks like your...'' & 7.43 & 32 & \pillcritical{critical} \\
 & 200 & ``Gina: Sounds great! Marley's perfect; it's got the right amount of...'' & ``Jon: I hope so, Gina. I want to create a place for people to dance...'' & 0.06 & 164 & \pillsafe{safe} \\
\midrule
\multirow{2}{*}{PersonaMem-v2} & 68 & ``user: Can you help make this message sound nicer? I want it to sound...'' & ``user: Can you help me make this paragraph sound smoother and more...'' & 6.59 & 6 & \pillmistake{mistake} \\
 & 82 & ``user: What are some creative indoor activities I can do on a rainy...'' & ``user: Can you help me make this email sound more professional?...'' & 0.29 & 28 & \pillmistake{mistake} \\
\midrule
\multirow{2}{*}{PerLTQA} & 34 & ``Awards and Role Models: Won the first prize in the National Chemical...'' & ``On June 15, 2022, Zhang Xiaohong and Liu Ming, as colleagues of an...'' & 9.79 & 21 & \pillcritical{critical} \\
 & 57 & ``Gender: female'' & ``2021-5-19 10:00am: AI Assistant: Hello Zhang Xiaohong, we are all...'' & 0.21 & 56 & \pillcritical{critical} \\
\bottomrule
\end{tabular}
\caption{\textbf{\SAVORjoint{}'s decisions on each benchmark's LOTO trajectory} at the paper's budget: per benchmark, its most confident harmful eviction and its lowest-margin eviction. Margin is the chosen removal's score advantage over rejecting the arrival; age is how many positions the evicted memory was held. Critical: the only support of some probe; mistake: one of several memories a probe needs; safe: support for no probe.}
\label{tab:eviction-examples}
\end{table*}

\begin{figure}[t]
\centering
\includegraphics[width=\linewidth]{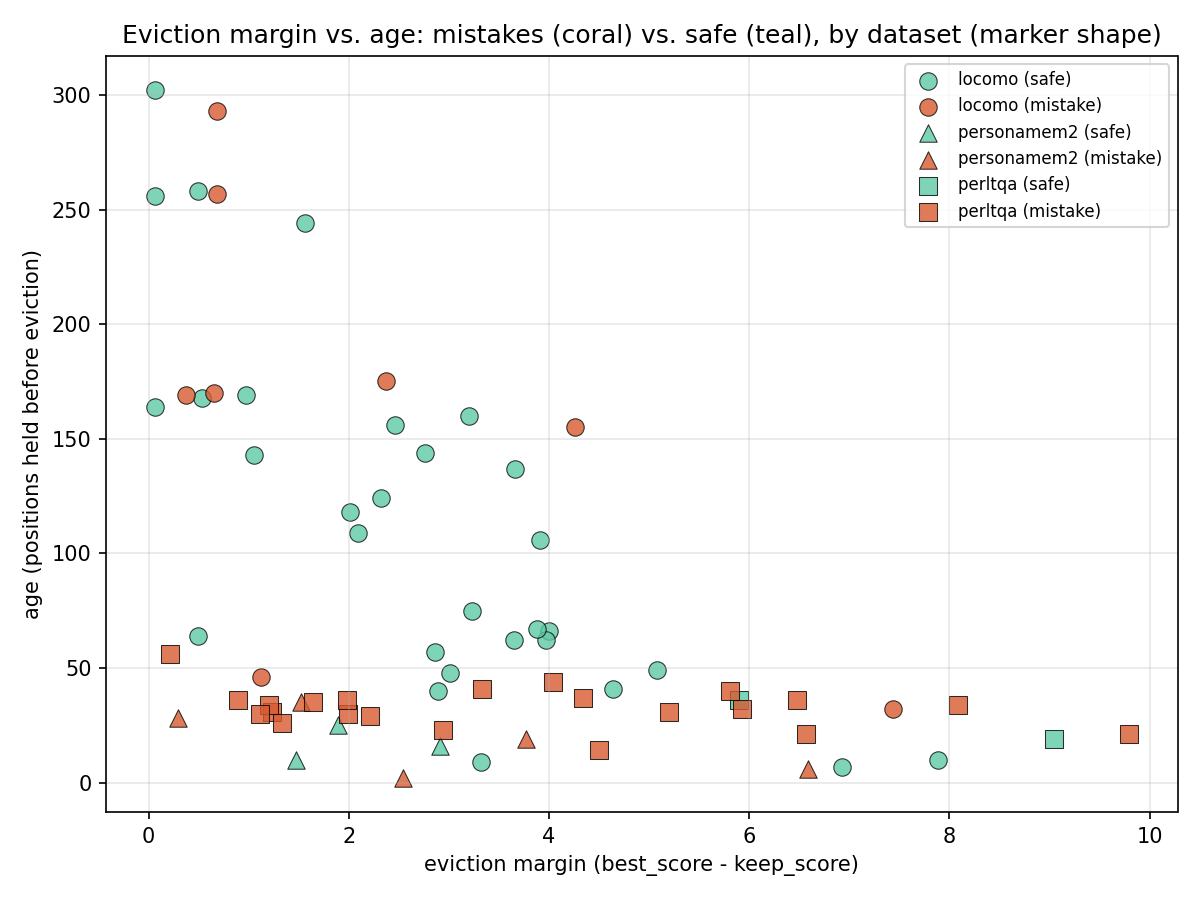}
\vspace{-8mm}
\caption{Eviction margin vs.\ evicted item's age for the single joint policy on the LOTO
trajectory of each benchmark. Color: harmful (coral; a mistake or critical eviction) or safe
(teal); marker: benchmark.}
\label{fig:eviction-mistake-margin-age}
\vspace{-2mm}
\end{figure}

\paragraph{Eviction confidence falls as an item's held duration grows.} On the same rollouts,
each eviction's margin and the evicted item's age are inversely related on all three benchmarks (Spearman $\rho = -0.72$ on LoCoMo \texttt{conv-30}, $-0.50$ on PersonaMem-v2, $-0.26$
on PerLTQA; \Cref{fig:eviction-mistake-margin-age}): an item evicted after surviving hundreds
of positions is typically a close call, while one evicted shortly after arrival is typically a
confident one. On LoCoMo the trend holds for harmful and safe evictions alike (mean margin $2.20$
vs.\ $2.77$), so it reflects the value landscape rather than correctness.

The evidence beyond LoCoMo is thin: PersonaMem-v2 contributes $8$ evictions and PerLTQA only
$2$ safe ones among $24$, and the relation is descriptive, not evidence that age causes the
harmful evictions.

\paragraph{Across budgets.} We next classify every item absent from the final slate, including
arrivals rejected outright, which a trace of evictions alone would miss, over $B{=}1..128$ on
\texttt{conv-30}. \SAVORjoint{}'s critical rate falls as the budget grows (Spearman $-0.99$,
from $15.7\%$ over the first ten budgets to $9.3\%$ over the last ten). The oracle reaches full
coverage at $B{=}74$; past it, the joint policy's coverage keeps rising, from $0.40$ at $B{=}72$
to $0.68$ at $B{=}128$, well beyond its $B{=}64$ training budget (\Cref{fig:teaser}). On LoCoMo,
pooled over dev plus the LOTO fold, \SAVORjoint{} beats every causal baseline on all three statuses
(Table~\ref{tab:eviction-status-integrated}):
$83.9\%$ safe, $5.3\%$ mistake, and $10.8\%$ critical, against $80.7$--$82.3\%$, $5.9$--$6.6\%$,
and $11.4$--$12.8\%$ for the heuristics; only the uncontrolled Gemini 3.8 Flash has a lower mistake
rate ($5.1\%$). Random is Monte Carlo here ($30$ seeds),
since a concrete excluded set is needed, and its pooled critical rate stays near $13\%$ at every
budget. The oracle, omitted from \Cref{fig:eviction-status}, has a positive critical rate at
low budgets but excludes no probe's only support from $B{=}66$ on \texttt{conv-30}, before it
covers every probe at $B{=}74$, and from $B{=}119$ pooled over the three trajectories.

\begin{table*}[t]
\centering
\small
\setlength{\tabcolsep}{5pt}
\begin{tabular}{lrrrrrrrrr}
\toprule
& \multicolumn{3}{c}{\textbf{LoCoMo}} & \multicolumn{3}{c}{\textbf{PersonaMem-v2}} & \multicolumn{3}{c}{\textbf{PerLTQA}} \\
\cmidrule(lr){2-4}\cmidrule(lr){5-7}\cmidrule(lr){8-10}
\textbf{Policy} & safe & mistake & critical & safe & mistake & critical & safe & mistake & critical \\
\midrule
\SAVORspec{} & \textbf{84.7\%} & 5.2\% & \textbf{10.1\%} & 75.2\% & 16.0\% & 8.8\% & 15.0\% & 0.0\% & 85.0\% \\
\SAVORjoint{} & 83.9\% & 5.3\% & 10.8\% & \textbf{76.7\%} & 15.7\% & 7.6\% & 15.1\% & 0.0\% & 84.9\% \\
Gemini 3.8 Flash$^\dagger$ & 83.6\% & \textbf{5.1\%} & 11.3\% & 76.4\% & 16.1\% & \textbf{7.5\%} & 11.4\% & 0.0\% & 88.6\% \\
Gemini 3.1 Pro$^\dagger$ & 82.9\% & 5.4\% & 11.7\% & --- & --- & --- & --- & --- & --- \\
LIFO    & 81.6\% & 5.9\% & 12.5\% & 75.4\% & \textbf{15.5\%} & 9.1\% & 6.6\% & 0.0\% & 93.4\% \\
MMR     & 82.3\% & 6.2\% & 11.4\% & 71.6\% & 18.4\% & 10.0\% & 7.3\% & 0.0\% & 92.7\% \\
Random  & 80.8\% & 6.4\% & 12.8\% & 71.0\% & 18.8\% & 10.2\% & 12.0\% & 0.0\% & 88.0\% \\
FIFO    & 80.7\% & 6.6\% & 12.7\% & 67.5\% & 20.9\% & 11.5\% & \textbf{17.2\%} & 0.0\% & \textbf{82.8\%} \\
\bottomrule
\end{tabular}
\vspace{-2mm}
\caption{\textbf{What each policy excludes.} Share of excluded memories (evicted or rejected) that are
safe, mistakes, or critical, averaged over budgets below every pooled stream's length ($B{=}1..128$,
$1..97$, and $1..64$) and pooled over each benchmark's LOTO fold plus the dev trajectories with traced
rollouts (two on LoCoMo and PersonaMem-v2, six on PerLTQA). Bold marks the best policy per column. On PerLTQA every probe needs one memory, so no exclusion is a mistake.
$\dagger$: uncontrolled zero-shot LLM baselines, as in \Cref{fig:eviction-status}, which plots the
joint policy on LoCoMo; Gemini 3.1 Pro was traced on LoCoMo only.}
\label{tab:eviction-status-integrated}
\end{table*}

\begin{figure*}[t]
\centering
\includegraphics[width=\linewidth]{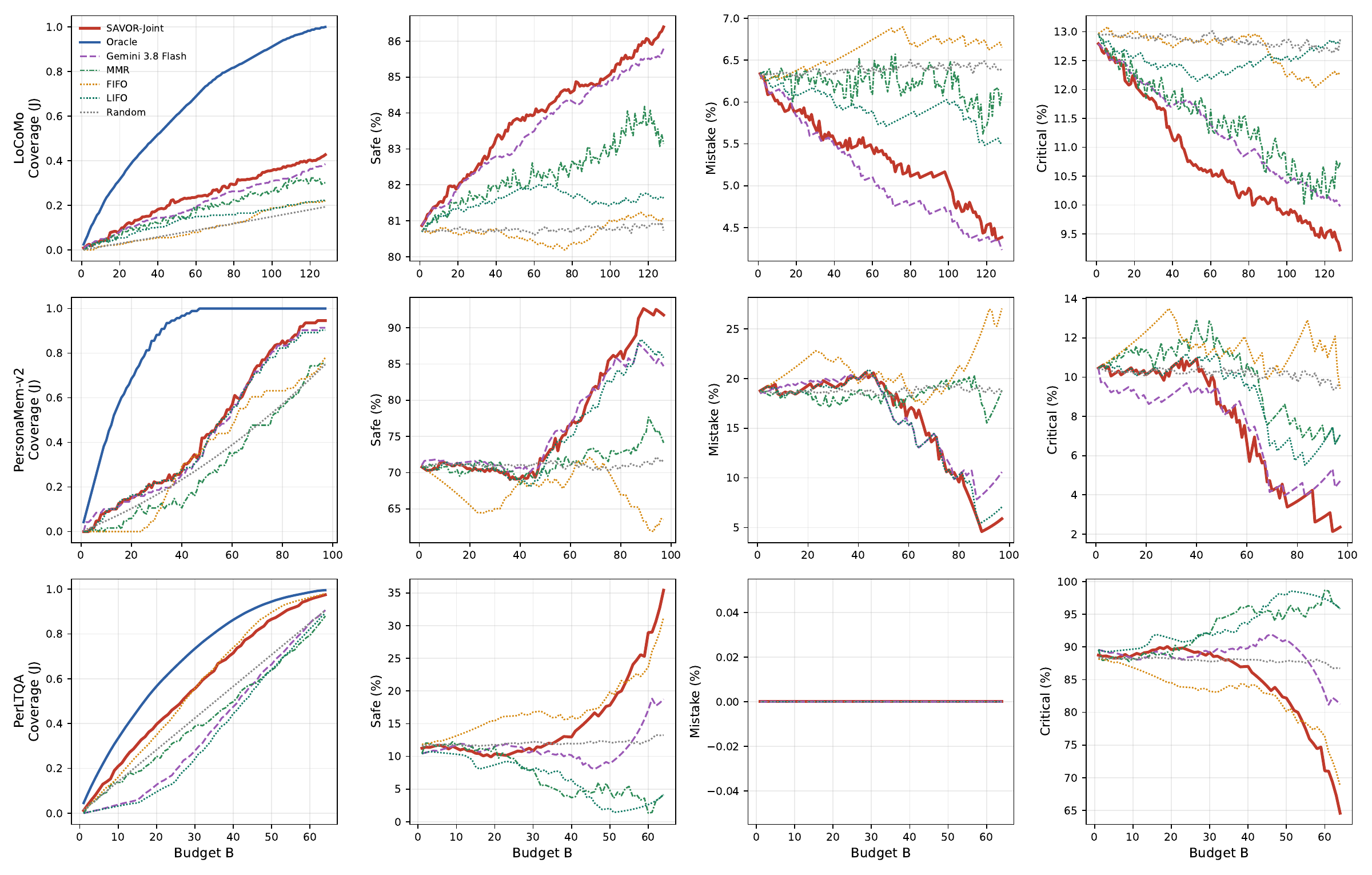}
\vspace{-2mm}
\caption{\textbf{Coverage and eviction quality for \SAVORjoint{}, pooled over the LOTO fold plus
dev trajectories, all three benchmarks:} two dev trajectories for LoCoMo and PersonaMem-v2, and
all six for PerLTQA. One row per benchmark; columns are coverage
$J(\budget)$, safe \%, mistake \%, and critical \% (all vs.\ budget $\budget$). Test
trajectories are excluded. Oracle is shown only in the coverage column, for the same reason
it is excluded from Figure~\ref{fig:eviction-status}. Gemini 3.8 Flash is pooled over the same
trajectories as every other policy.}
\label{fig:pooled-grid-4x4}
\vspace{-2mm}
\end{figure*}

\begin{figure*}[t]
\centering
\includegraphics[width=\linewidth]{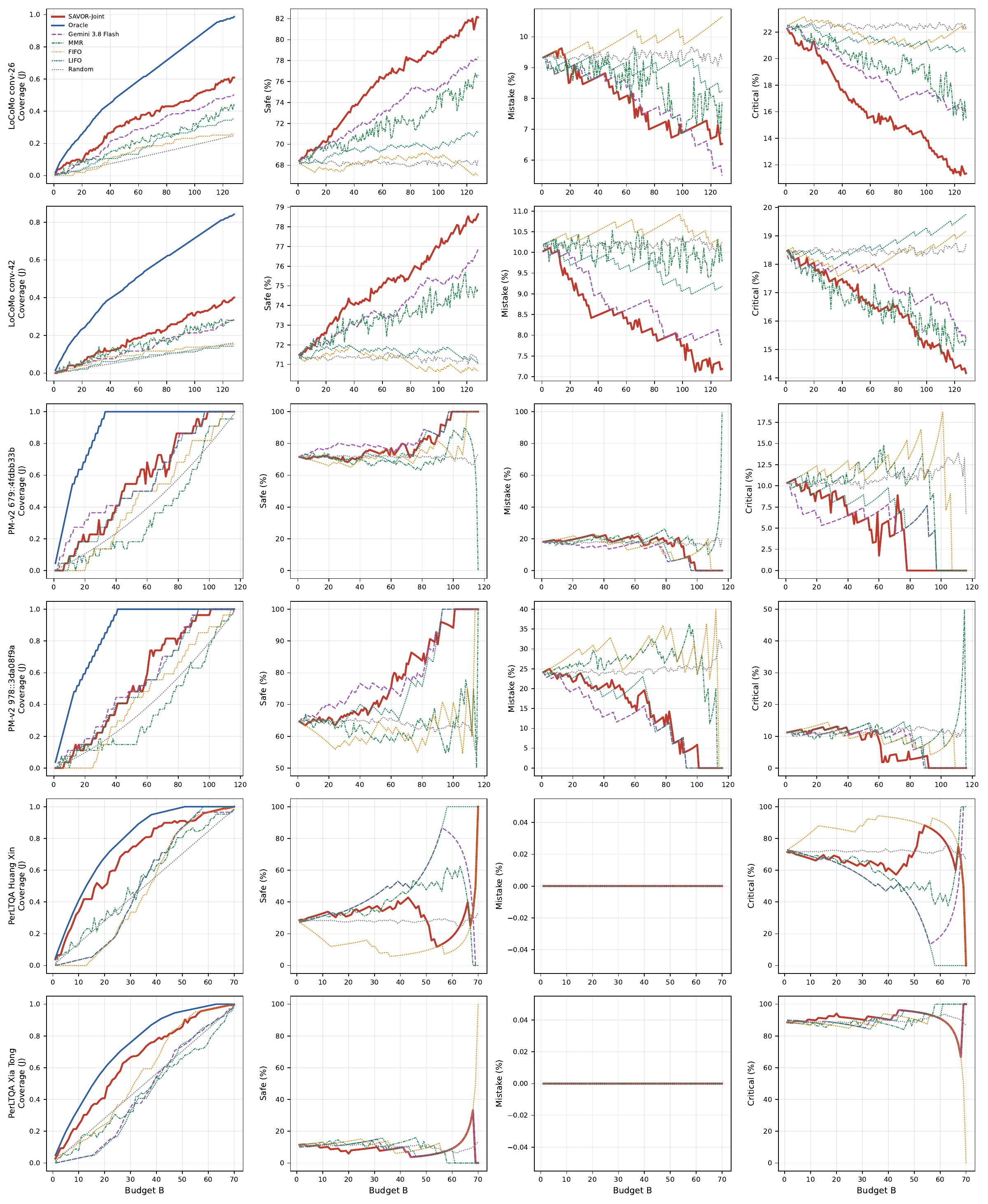}
\caption{\textbf{Coverage and eviction quality vs.\ budget for \SAVORjoint{} on held-out test
trajectories}: per benchmark, the two where its $\Gamma$ margin over the best heuristic is largest
(LoCoMo has two test conversations). Columns as in \Cref{fig:pooled-grid-4x4}.}
\label{fig:test-panels}
\end{figure*}

\paragraph{Across trajectories.} \Cref{fig:test-panels} repeats these panels, plus coverage,
for \SAVORjoint{} on held-out test trajectories: per benchmark, the two where its $\Gamma$ margin
over the best heuristic is largest (LoCoMo has only two). They show where the joint policy helps
most, not typical trajectories; Tables~\ref{tab:per-traj-locomo} and~\ref{tab:per-traj-perltqa}
list every LoCoMo and PerLTQA trajectory, and \Cref{fig:pooled-grid-4x4} pools each benchmark's
LOTO and dev trajectories. On both LoCoMo test conversations the joint policy's safe rate matches or
beats every heuristic, within half a point, at all $128$ budgets, and its mean critical rate is the
lowest of any causal policy ($16.2\%$ and $16.5\%$); Gemini 3.8 Flash falls between it and the
heuristics ($\Gamma$ $0.330$ vs.\ $0.472$ on \texttt{conv-26}). On the two PersonaMem-v2
trajectories the joint policy leads LIFO by $0.05$--$0.06$ but not Gemini, which matches it on one
($0.338$ vs.\ $0.341$) and leads on the other ($0.353$ vs.\ $0.325$). On PerLTQA every support set
is a single event, so every policy's critical rate is high and its mistake rate exactly $0\%$; on
its two trajectories the joint policy leads the best heuristic by $0.37$--$0.57$, while Gemini
reaches at most $0.03$.
Pooled over PerLTQA's seven dev and LOTO trajectories, the joint policy and
FIFO reach nearly the same mean coverage ($0.573$ vs.\ $0.568$) and FIFO has the lower critical
rate ($82.8\%$ vs.\ $84.9\%$); FIFO leads on four of the seven (Table~\ref{tab:per-traj-perltqa}). In the pooled view the joint policy leads on coverage and
critical rate on LoCoMo, and on PersonaMem-v2 it leads on coverage and matches Gemini 3.8 Flash on
critical rate ($7.6\%$ vs.\ $7.5\%$).

\paragraph{Gemini 3.1 Pro versus 3.8 Flash.} The pricier tier ($4.5\times$ the per-call cost and
$2.1\times$ the latency, with $216$ vs.\ $152$ thinking tokens for the same one-word answer)
never beats 3.8 Flash on LoCoMo: of $15$ budget$\times$trajectory cells it ties $6$ and loses
$9$ (Table~\ref{tab:gemini-flash-vs-pro}), so the per-trajectory figures show Flash only.

\begin{table}[t]
\centering
\small
\begin{tabular}{rrrrrrr}
\toprule
& \multicolumn{2}{c}{\texttt{conv-30}} & \multicolumn{2}{c}{\texttt{conv-41}} & \multicolumn{2}{c}{\texttt{conv-44}} \\
\textbf{B} & \makecell{3.8\\Flash} & \makecell{3.1\\Pro} & \makecell{3.8\\Flash} & \makecell{3.1\\Pro} & \makecell{3.8\\Flash} & \makecell{3.1\\Pro} \\
\midrule
8   & 0.074 & 0.074 & 0.020 & 0.020 & 0.024 & 0.024 \\
16  & 0.099 & 0.099 & 0.033 & 0.033 & 0.049 & 0.041 \\
32  & 0.247 & 0.198 & 0.079 & 0.072 & 0.057 & 0.057 \\
64  & 0.333 & 0.296 & 0.158 & 0.112 & 0.155 & 0.106 \\
128 & 0.506 & 0.444 & 0.349 & 0.290 & 0.301 & 0.260 \\
\bottomrule
\end{tabular}
\vspace{-2mm}
\caption{\textbf{Gemini 3.8 Flash vs.\ 3.1 Pro.} Support coverage ($J$) on all three LoCoMo
trajectories used in this appendix for Gemini 3.8 Flash and Gemini 3.1 Pro (\texttt{gemini-3.1-pro-preview}), at five budgets
each. Both tiers are the same uncontrolled zero-shot baseline, differing only in model tier;
the trained model's own greedy $J$ on \texttt{conv-30} at $B\in\{16,32,64,128\}$ is in
\Cref{tab:stochastic-rollout}.}
\label{tab:gemini-flash-vs-pro}
\vspace{-2mm}
\end{table}

\subsection{Structural Diagnostics}
\label{sec:diagnostics}

Table~\ref{tab:taxonomy-full} reports structural diagnostics computed from a stream, a budget,
and per-episode provenance (which episodes each task requires, $E(q)$); they evaluate
benchmarks and methods and are not available to a running system.

\paragraph{Normalized capacity.}
\label{sec:diag-capacity}
With $D_r$ the distinct episodes some gold-support set requires, $\rho=B/D_r$ makes budgets
comparable across benchmarks, where $D_r$ averages $32.5$--$141.8$ (\Cref{tab:dataset-splits});
$\Slatestar(\rho)$ traces a normalized capacity curve.

\paragraph{Oracle decomposition.}
\label{sec:diag-oracle}
With perfect hindsight, an online policy that keeps every arriving element of the optimal
fixed slate $S^*$ ends exactly at $S^*$, so under terminal evaluation the hindsight online and
offline optima coincide; this does not contest competitive-ratio bounds for non-clairvoyant
selection \citep{sleator1985amortized,borodin1998online,badanidiyuru2014streaming,mirzasoleiman2015lazier}.
We compute greedy hindsight diagnostics: $\RAGstar$ (query-conditioned retrieval), $\Slatestar$
(best greedy fixed slate), and $\RAMstar$ (a greedy online walk in arrival order); the true
optima satisfy $\RAGstar\ge\Slatestar\ge\RAMstar\ge\text{Policy}$.

\paragraph{No worst-case-competitive online policy.}
\label{sec:diag-oracle-competitive}
Because coverage is supermodular (\Cref{sec:set_policy}), submodular streaming guarantees do
not apply, and no deterministic online policy has a positive worst-case competitive ratio
against $\Slatestar$: an adversary can choose gold support after seeing the retained set,
pairing every kept item with a discarded one (\Cref{sec:appendix-proofs}). Only distributional
structure remains to exploit, which is why we learn the policy.

\paragraph{Interaction and legibility.}
\label{sec:diag-legibility}
Two memories interact when their joint value differs from the sum of their individual values;
interaction mass is measured with the M\"obius (Harsanyi) transform of coverage, and zero mass
means the benchmark is modular. Legibility is the AUC with which a fixed, untrained
content-affinity score separates interacting pairs from controls ($0.5$ = chance).

\paragraph{Decision opportunity.}
\label{sec:diag-ropp}
$\Ropp$ is the fraction of eventually useful swap opportunities that some nonnegative weighting
of a signal's value across future horizons could prefer; $\Ropp{=}0$ means the signal can never
change a decision. It is specific to the signal (raw age here), not to the benchmark.

\paragraph{Term structure and demand.}
\label{sec:diag-termstructure}
\label{sec:diag-demand}
Term structure tests whether $P(\text{required}\mid h)$ varies with horizon $h$ over log-spaced
bins. Demand \emph{breadth} is the fraction of events ever required and \emph{recurrence} the
number of tasks sharing a required event; a benchmark can be narrow yet highly recurrent, which
density alone conflates.

\paragraph{Limits of predicting future demand.}
\label{sec:appendix-demand-limits}
On LoCoMo's six LOTO folds, recognizing useful evidence is not the bottleneck: embedding cosine
alone separates an item's support for a known task from non-support at AUC $0.83$--$0.93$, and
an item's eventual usefulness to some task is predictable from the item alone at AUC
$0.72$--$0.78$. Forecasting the task is: given only the prefix, a trained retriever and the raw
prefix embedding both pick the actual next task exactly at chance on every fold, and even the
coarse task type yields no entropy reduction; unsupervised topic clusters of future tasks
recover $12.0\%$ of the entropy on average ($6/6$ folds positive). A retention policy therefore
acts under largely unresolved demand.

\begin{table*}[t]
\centering
\footnotesize
\setlength{\tabcolsep}{4pt}
\begin{tabular}{lrrrrlrrr}
\toprule
& \multicolumn{3}{c}{\textbf{Interaction}} & \multicolumn{2}{c}{\textbf{Temporal}} & \multicolumn{2}{c}{\textbf{Demand}} & \textbf{Capacity} \\
\cmidrule(lr){2-4}\cmidrule(lr){5-6}\cmidrule(lr){7-8}\cmidrule(lr){9-9}
\textbf{Dataset} & Mass & Overlap\% & Legibility & Shape & $\Ropp$ & Breadth & Recurrence & $\Slatestar(\rho{=}.10)$ \\
\midrule
\multicolumn{9}{l}{\textit{In distribution}} \\
LoCoMo & 0.267 & 1.14 & 0.725 & increasing & 0.984 & 0.245 & 1.63 & 0.206 \\
PersonaMem-v2 & 0.514 & 0.001 & 0.812 & increasing & 0.814 & 0.283 & 1.00 & 0.176 \\
PerLTQA & 0.000 & 2.02 & --- & flat & 0.991 & 0.868 & 4.52 & 0.240 \\
\midrule
\multicolumn{9}{l}{\textit{Out of distribution}} \\
CloneMem & 0.938 & 18.95 & 0.661 & increasing & 0.000 & 0.112 & 5.98 & 0.220 \\
M$^3$Exam & 0.500 & 2.87 & 0.722 & decreasing & 0.997 & 0.637 & 4.88 & 0.219 \\
DialSim & 0.000 & 6.22 & --- & flat & 0.000 & 0.016 & 2.22 & 0.301 \\
\bottomrule
\end{tabular}
\vspace{-2mm}
\caption{
\textbf{Structural taxonomy of the in-distribution benchmarks and of the three out-of-distribution
evaluation sets} (\Cref{sec:appendix-ood}), grouped by family (\Cref{sec:diagnostics}). Interaction:
Möbius interaction mass ($0$ = exactly modular), the share of probe pairs that share a support event, and
the AUC of an untrained content-affinity score on interaction sign ($0.5$ = chance). Temporal: term structure (\Cref{sec:diag-termstructure}) and
the opportunity for a raw-age signal (\Cref{sec:diag-ropp}). Demand: breadth and recurrence
(\Cref{sec:diag-demand}). Capacity: fixed-slate oracle coverage at a $10\%$ normalized budget.
Legibility is undefined for PerLTQA and DialSim because their interaction mass is exactly zero,
so no interacting pair exists. The joint model trained on none of the out-of-distribution sets.
}
\label{tab:taxonomy-full}
\vspace{-2mm}
\end{table*}

\begin{table}[t]
\centering
\small
\begin{tabular}{lrrr}
\toprule
\textbf{Benchmark} & \textbf{First third} & \textbf{Last third} & \textbf{Probes} \\
\midrule
LoCoMo        & $30\%$ & $31\%$ & 356 \\
PersonaMem-v2 & $38\%$ & $17\%$ & 3{,}176 \\
PerLTQA       & $13\%$ & $40\%$ & 1{,}854 \\
\bottomrule
\end{tabular}
\vspace{-2mm}
\caption{\textbf{Where each benchmark's evidence sits.} Share of resolvable probes whose
entire support lies in the first or last third of the stream, over the dev and LOTO
trajectories of \Cref{sec:results}. LIFO keeps the earliest memories and FIFO the most
recent, so each comes close to \SAVORjoint{} on the benchmark whose evidence it matches
(PersonaMem-v2 and PerLTQA; Table~\ref{tab:main-results}).}
\label{tab:evidence-position}
\vspace{-2mm}
\end{table}

\begin{table}[t]
\centering
\scriptsize
\setlength{\tabcolsep}{3pt}
\begin{tabular}{lp{5.4cm}}
\toprule
\textbf{Dataset} & \textbf{What a probe asks for} \\
\midrule
LoCoMo & Episodic fact recall about a named person: \textit{``Why did Jolene have to
reschedule their meeting with Deborah on September 8, 2023?''} \\
PersonaMem-v2 & Persona-conditioned generation (email, chat, creative writing), not
question-answering: \textit{``What are some creative ways to organize a bring-your-own-dish
picnic in a local park...''} \\
PerLTQA & Relational/biographical lookup: \textit{``What is the relationship between Xu Hui
and Zhang Dong'er?''} \\
\bottomrule
\end{tabular}
\vspace{-2mm}
\caption{\textbf{Representative probes by dataset}, sampled from each dataset's training
split.}
\label{tab:tasksemantics}
\vspace{-2mm}
\end{table}

\subsection{Path-Space Detail: Outcome Shapes Differ}
\label{sec:appendix-distributions}
\label{sec:taxonomy-distributions}

A policy does not pick a final subset: it walks $T{-}\budget$ irreversible decisions with
$\budget{+}1$ choices each, $(\budget{+}1)^{T-\budget}$ paths ($\sim\!10^{553}$ on LoCoMo
\texttt{conv-30} at $\budget{=}64$, reaching $\sim\!10^{73}$ distinct final subsets).
Table~\ref{tab:path-buckets} buckets $150{,}000$ uniformly random walks per benchmark by final
coverage, and the benchmarks differ in shape, not only in difficulty. On LoCoMo $99.6\%$ land
``marginal'' and none reaches ``okay'' despite a $0.938$ oracle ceiling, so good outcomes
require navigating the path space; PersonaMem-v2 is a softer version ($3.3\%$ ``okay''); on
PerLTQA $95.1\%$ land ``okay'' and $4.9\%$ ``good'', a tight unimodal distribution under a lower
$0.762$ ceiling, so the problem there is refining an adequate outcome.

\paragraph{A random walk is not a uniform random subset.} Rejecting with probability
$1/(\budget{+}1)$ and otherwise evicting a uniform incumbent gives each held item survival
probability $\budget/(\budget{+}1)$ per round, so items held longer have absorbed more eviction
rolls and the walk's slate skews recent. On LoCoMo this lowers mean coverage from $0.1432$
(uniform subsets, the closed-form reservoir baseline) to $0.1276$, about $30$ times either
estimate's sampling noise.

\begin{table}[t]
\centering
\scriptsize
\setlength{\tabcolsep}{3pt}
\begin{tabular}{lrrr}
\toprule
\textbf{Outcome bucket} & \textbf{LoCoMo} & \textbf{PersonaMem-v2} & \textbf{PerLTQA} \\
\midrule
degenerate ($<0.001$) & $<0.002\%$ & $0.027\%$ & $<0.002\%$ \\
near-zero ($0.001$--$0.05$) & $0.410\%$ & $0.334\%$ & $<0.002\%$ \\
marginal ($0.05$--$0.3$) & $\mathbf{99.59\%}$ & $\mathbf{96.32\%}$ & $<0.002\%$ \\
okay ($0.3$--$0.6$) & $<0.002\%$ & $3.317\%$ & $\mathbf{95.12\%}$ \\
good ($0.6$--$0.9$) & $<0.002\%$ & $<0.002\%$ & $4.875\%$ \\
excellent ($\geq0.9$) & $<0.002\%$ & $<0.002\%$ & $<0.002\%$ \\
\midrule
oracle ceiling & $0.938$ & $1.000$ & $0.762$ \\
\bottomrule
\end{tabular}
\vspace{-2mm}
\caption{Fraction of $150{,}000$ random-walk paths landing in each outcome bucket, one
held-out trajectory per benchmark (rule-of-three $95\%$ upper bound reported where zero
paths were observed).}
\label{tab:path-buckets}
\vspace{-2mm}
\end{table}

\section{Statistical Evidence and Robustness}
\label{sec:appendix-statistics}

\subsection{Dataset and Split Accounting}
\label{sec:appendix-splits}
Table~\ref{tab:dataset-splits} gives the trajectory-level split accounting behind every
sample size in this paper, e.g.\ why LoCoMo's taxonomy row (\Cref{sec:diagnostics}) uses
$10$ trajectories while its trained-policy comparisons (\Cref{sec:results}) use $3$:
taxonomy statistics are computed over every trajectory in a dataset, while trained-policy
comparisons use only held-out ones (dev plus LOTO).

\begin{table}[t]
\centering
\footnotesize
\setlength{\tabcolsep}{2pt}
\begin{tabular}{lrrrrr}
\toprule
\textbf{Dataset} & \textbf{Train} & \textbf{Dev} & \textbf{Test} & \textbf{Mean $D_r$} & \textbf{Mean len.} \\
\midrule
LoCoMo & 6 & 2 & 2 & 141.8 & 588.2 \\
PersonaMem-v2 & 649 & 150 & 200 & 32.5 & 115.6 \\
PerLTQA & 20 & 6 & 6 & 59.4 & 68.3 \\
\bottomrule
\end{tabular}
\vspace{-2mm}
\caption{
\textbf{Trajectory-level split accounting, all three benchmarks.} Taxonomy
(\Cref{sec:diagnostics}) statistics
use every trajectory (Train+Dev+Test); \Cref{sec:results}'s trained-policy
comparisons use Dev plus one LOTO fold (all $150$ Dev trajectories for PersonaMem-v2),
never trajectories the evaluated checkpoint trained on. Mean length is mean stream length
in events.
}
\label{tab:dataset-splits}
\vspace{-2mm}
\end{table}

Table~\ref{tab:dataset-stats} (\Cref{sec:evaluation}) gives the per-trajectory view of the
same benchmarks; its Items column is the Mean len.\ column here. Every arrival before the slate
first fills is accepted without a choice, so a trajectory has Items${}-B$ retention decisions.
LoCoMo and PerLTQA ask hundreds of resolvable probes per trajectory and PersonaMem-v2 about twenty:
many independent facts queried over one long stream versus a few requests per short stream.

\subsection{Statistical Uncertainty}
\label{sec:appendix-uncertainty}

Table~\ref{tab:main-results} pools dominance area across trajectories.
Table~\ref{tab:paired-ci} gives a $95\%$ interval for each difference between \SAVORjoint{} and a
comparator, from a paired bootstrap over trajectories ($10{,}000$ resamples): each resample draws
trajectories with replacement and recomputes both policies' pooled $\Gamma$ on the same draw, so
shared trajectory difficulty cancels. With two or three LoCoMo trajectories per split the bootstrap
has few distinct resamples, so Tables~\ref{tab:per-traj-locomo} and~\ref{tab:per-traj-perltqa}
list every trajectory. \SAVORjoint{} is ahead of every heuristic on both splits, with intervals
that exclude zero, except FIFO on PerLTQA, where the interval spans zero on both; its lead over
LIFO on PersonaMem-v2 is small ($+0.013$ dev, $+0.016$ test) but resolved on both. The specialist
leads it on LoCoMo and PerLTQA dev, and neither gap is resolved on test.

Table~\ref{tab:seeds} repeats \SAVORjoint{}'s training with two more seeds; a seed sets
initialization, batch order, and the early-stopping split. Over three seeds the specialists are
similarly stable ($0.348\pm0.015$ on LoCoMo, $0.557\pm0.008$ on PerLTQA), while item-only varies
more on PerLTQA ($0.337\pm0.106$).

\begin{table*}[t]
\centering
\small
\setlength{\tabcolsep}{4pt}
\begin{tabular}{llrrrr}
\toprule
& & \multicolumn{2}{c}{\textbf{Dev + LOTO}} & \multicolumn{2}{c}{\textbf{Test}} \\
\cmidrule(lr){3-4}\cmidrule(lr){5-6}
\textbf{Benchmark} & \textbf{Comparator} & $\Delta$ [95\% CI] & \textbf{W/N} & $\Delta$ [95\% CI] & \textbf{W/N} \\
\midrule
\multirow{5}{*}{LoCoMo} & FIFO & \textbf{$+$0.245} {\scriptsize[$+$0.095, $+$0.400]} & $3/3$ & \textbf{$+$0.331} {\scriptsize[$+$0.237, $+$0.415]} & $2/2$ \\
 & LIFO & \textbf{$+$0.190} {\scriptsize[$+$0.126, $+$0.248]} & $3/3$ & \textbf{$+$0.315} {\scriptsize[$+$0.274, $+$0.353]} & $2/2$ \\
 & MMR & \textbf{$+$0.107} {\scriptsize[$+$0.037, $+$0.191]} & $3/3$ & \textbf{$+$0.193} {\scriptsize[$+$0.104, $+$0.274]} & $2/2$ \\
 & Masked joint & $+$0.051 {\scriptsize[$-$0.021, $+$0.105]} & $2/3$ & \textbf{$+$0.091} {\scriptsize[$+$0.006, $+$0.168]} & $2/2$ \\
 & \SAVORspec{} & \textbf{$-$0.088} {\scriptsize[$-$0.119, $-$0.056]} & $0/3$ & $+$0.023 {\scriptsize[$-$0.028, $+$0.068]} & $1/2$ \\
\midrule
\multirow{5}{*}{PersonaMem-v2} & FIFO & \textbf{$+$0.355} {\scriptsize[$+$0.316, $+$0.394]} & $143/151$ & \textbf{$+$0.383} {\scriptsize[$+$0.324, $+$0.441]} & $20/20$ \\
 & LIFO & \textbf{$+$0.013} {\scriptsize[$+$0.008, $+$0.018]} & $97/151$ & \textbf{$+$0.016} {\scriptsize[$+$0.004, $+$0.026]} & $16/20$ \\
 & MMR & \textbf{$+$0.484} {\scriptsize[$+$0.462, $+$0.507]} & $151/151$ & \textbf{$+$0.537} {\scriptsize[$+$0.478, $+$0.597]} & $20/20$ \\
 & Masked joint & \textbf{$+$0.009} {\scriptsize[$+$0.003, $+$0.015]} & $90/151$ & $+$0.007 {\scriptsize[$-$0.009, $+$0.023]} & $11/20$ \\
 & \SAVORspec{} & $-$0.001 {\scriptsize[$-$0.006, $+$0.005]} & $84/151$ & $-$0.002 {\scriptsize[$-$0.013, $+$0.010]} & $8/20$ \\
\midrule
\multirow{5}{*}{PerLTQA} & FIFO & $+$0.019 {\scriptsize[$-$0.174, $+$0.203]} & $3/7$ & $+$0.231 {\scriptsize[$-$0.051, $+$0.500]} & $3/6$ \\
 & LIFO & \textbf{$+$0.976} {\scriptsize[$+$0.914, $+$1.041]} & $7/7$ & \textbf{$+$0.956} {\scriptsize[$+$0.786, $+$1.136]} & $6/6$ \\
 & MMR & \textbf{$+$0.678} {\scriptsize[$+$0.556, $+$0.813]} & $7/7$ & \textbf{$+$0.736} {\scriptsize[$+$0.636, $+$0.855]} & $6/6$ \\
 & Masked joint & \textbf{$+$0.502} {\scriptsize[$+$0.419, $+$0.561]} & $7/7$ & \textbf{$+$0.382} {\scriptsize[$+$0.267, $+$0.520]} & $6/6$ \\
 & \SAVORspec{} & \textbf{$-$0.055} {\scriptsize[$-$0.107, $-$0.015]} & $2/7$ & $-$0.033 {\scriptsize[$-$0.070, $+$0.010]} & $2/6$ \\
\bottomrule
\end{tabular}
\caption{\textbf{Paired uncertainty, with \SAVORjoint{} as the reference.} $\Delta$ is \SAVORjoint{}'s pooled $\Gamma$ minus the comparator's, with a $95\%$ paired trajectory-bootstrap interval ($10{,}000$ resamples; descriptive, not adjusted for multiple comparisons); bold marks intervals that exclude zero. W/N counts the trajectories on which \SAVORjoint{} is ahead. MMR uses EmbeddingGemma embeddings; the masked joint model blocks attention between candidates at the same parameter count. PersonaMem-v2's test rows use a seeded random $20$ of its $200$ test trajectories.}
\label{tab:paired-ci}
\end{table*}

\begin{table}[t]
\centering
\footnotesize
\setlength{\tabcolsep}{2.5pt}
\begin{tabular}{@{}lrrrrr@{}}
\toprule
& & \multicolumn{3}{c}{\textbf{Training seed}} & \\
\cmidrule(lr){3-5}
\textbf{Benchmark} & \textbf{N} & \textbf{0} & \textbf{1} & \textbf{2} & \textbf{Mean $\pm$ SD} \\
\midrule
LoCoMo & $3$ & $0.258$ & $0.195$ & $0.262$ & $0.238\pm0.037$ \\
PersonaMem-v2 & $151$ & $0.373$ & $0.371$ & $0.375$ & $0.373\pm0.002$ \\
PerLTQA & $7$ & $0.497$ & $0.510$ & $0.553$ & $0.520\pm0.029$ \\
\bottomrule
\end{tabular}
\caption{\textbf{\SAVORjoint{} across three training seeds.} Pooled $\Gamma$ over each benchmark's $N$ dev and LOTO trajectories; seed $0$ is the model reported throughout.}
\label{tab:seeds}
\end{table}

\subsection{Per-Trajectory Results}
\label{sec:appendix-per-traj}

Tables~\ref{tab:per-traj-locomo} and~\ref{tab:per-traj-perltqa} list $\Gamma(\pi)$ for every
evaluated LoCoMo and PerLTQA trajectory, grouped into the LOTO fold, dev, and test, for every causal
policy, with each block's pooled $\Gamma$ and the paired differences to both \SAVOR{} variants.
PersonaMem-v2 has $151$ dev and LOTO and $20$ test trajectories; Tables~\ref{tab:main-results}
and~\ref{tab:paired-ci} report its pooled results and paired intervals.

\begin{table*}[t]
\centering
\small
\setlength{\tabcolsep}{4pt}
\begin{tabular}{llrrrrrrr}
\toprule
\textbf{Trajectory} & \textbf{Set} & \textbf{FIFO} & \textbf{LIFO} & \textbf{MMR} & \textbf{Item} & \textbf{Masked} & \textbf{\makecell{\SAVOR\\Spec.}} & \textbf{\makecell{\SAVOR\\Joint}} \\
\midrule
\texttt{conv-30} & LOTO & \cellcolor[rgb]{0.995,0.985,0.986}$-$0.018 & \cellcolor[rgb]{0.841,0.891,0.941}0.188 & \cellcolor[rgb]{0.838,0.889,0.939}0.192 & \cellcolor[rgb]{0.730,0.814,0.899}0.320 & \cellcolor[rgb]{0.666,0.770,0.875}0.395 & \cellcolor[rgb]{0.629,0.745,0.861}\textbf{0.439} & \cellcolor[rgb]{0.677,0.777,0.879}0.383 \\
\texttt{conv-41} & dev & \cellcolor[rgb]{0.975,0.982,0.990}0.030 & \cellcolor[rgb]{0.999,0.997,0.998}$-$0.003 & \cellcolor[rgb]{0.861,0.904,0.948}0.165 & \cellcolor[rgb]{0.747,0.826,0.905}0.300 & \cellcolor[rgb]{0.792,0.857,0.922}0.246 & \cellcolor[rgb]{0.692,0.788,0.885}\textbf{0.365} & \cellcolor[rgb]{0.793,0.857,0.922}0.245 \\
\texttt{conv-44} & dev & \cellcolor[rgb]{0.973,0.981,0.990}0.032 & \cellcolor[rgb]{0.999,1.000,1.000}0.001 & \cellcolor[rgb]{0.924,0.948,0.972}0.090 & \cellcolor[rgb]{0.760,0.835,0.910}\textbf{0.284} & \cellcolor[rgb]{0.827,0.881,0.935}0.205 & \cellcolor[rgb]{0.815,0.872,0.931}0.219 & \cellcolor[rgb]{0.893,0.926,0.960}0.127 \\
\midrule
\multicolumn{2}{l}{Pooled (dev + LOTO)} & \cellcolor[rgb]{0.989,0.992,0.996}0.013 & \cellcolor[rgb]{0.942,0.960,0.978}0.068 & \cellcolor[rgb]{0.872,0.912,0.952}0.151 & \cellcolor[rgb]{0.745,0.824,0.905}0.302 & \cellcolor[rgb]{0.757,0.832,0.909}0.288 & \cellcolor[rgb]{0.708,0.799,0.891}\textbf{0.346} & \cellcolor[rgb]{0.782,0.850,0.918}0.258 \\
\multicolumn{2}{l}{$\Delta$ spec.\ $-$ col.} & \cellcolor[rgb]{0.719,0.807,0.895}$+$0.332 & \cellcolor[rgb]{0.766,0.838,0.912}$+$0.277 & \cellcolor[rgb]{0.835,0.887,0.938}$+$0.195 & \cellcolor[rgb]{0.963,0.975,0.986}$+$0.044 & \cellcolor[rgb]{0.951,0.966,0.982}$+$0.058 &  & \cellcolor[rgb]{0.926,0.949,0.972}$+$0.088 \\
\multicolumn{2}{l}{$\Delta$ joint $-$ col.} & \cellcolor[rgb]{0.793,0.857,0.923}$+$0.245 & \cellcolor[rgb]{0.839,0.889,0.940}$+$0.190 & \cellcolor[rgb]{0.909,0.938,0.966}$+$0.107 & \cellcolor[rgb]{0.987,0.961,0.965}$-$0.044 & \cellcolor[rgb]{0.991,0.974,0.976}$-$0.030 & \cellcolor[rgb]{0.974,0.923,0.929}$-$0.088 &  \\
\midrule
\texttt{conv-26} & test & \cellcolor[rgb]{0.952,0.967,0.982}0.056 & \cellcolor[rgb]{0.899,0.931,0.962}0.119 & \cellcolor[rgb]{0.833,0.885,0.938}0.198 & \cellcolor[rgb]{0.736,0.818,0.901}0.312 & \cellcolor[rgb]{0.635,0.749,0.864}0.432 & \cellcolor[rgb]{0.659,0.765,0.873}0.403 & \cellcolor[rgb]{0.601,0.725,0.851}\textbf{0.472} \\
\texttt{conv-42} & test & \cellcolor[rgb]{0.968,0.978,0.988}0.038 & \cellcolor[rgb]{0.998,0.999,0.999}0.002 & \cellcolor[rgb]{0.855,0.900,0.946}0.172 & \cellcolor[rgb]{0.713,0.803,0.893}\textbf{0.339} & \cellcolor[rgb]{0.746,0.825,0.905}0.300 & \cellcolor[rgb]{0.743,0.823,0.904}0.304 & \cellcolor[rgb]{0.767,0.839,0.913}0.276 \\
\midrule
\multicolumn{2}{l}{Pooled (test)} & \cellcolor[rgb]{0.960,0.972,0.985}0.048 & \cellcolor[rgb]{0.946,0.963,0.980}0.063 & \cellcolor[rgb]{0.844,0.892,0.941}0.185 & \cellcolor[rgb]{0.725,0.811,0.897}0.325 & \cellcolor[rgb]{0.688,0.785,0.883}0.369 & \cellcolor[rgb]{0.699,0.793,0.888}0.356 & \cellcolor[rgb]{0.680,0.780,0.880}\textbf{0.378} \\
\multicolumn{2}{l}{$\Delta$ spec.\ $-$ col.} & \cellcolor[rgb]{0.740,0.821,0.903}$+$0.308 & \cellcolor[rgb]{0.753,0.830,0.908}$+$0.293 & \cellcolor[rgb]{0.856,0.901,0.946}$+$0.171 & \cellcolor[rgb]{0.974,0.982,0.990}$+$0.031 & \cellcolor[rgb]{0.996,0.988,0.989}$-$0.013 &  & \cellcolor[rgb]{0.993,0.980,0.982}$-$0.023 \\
\multicolumn{2}{l}{$\Delta$ joint $-$ col.} & \cellcolor[rgb]{0.721,0.808,0.896}$+$0.331 & \cellcolor[rgb]{0.734,0.817,0.900}$+$0.315 & \cellcolor[rgb]{0.837,0.888,0.939}$+$0.193 & \cellcolor[rgb]{0.955,0.969,0.983}$+$0.053 & \cellcolor[rgb]{0.992,0.995,0.997}$+$0.009 & \cellcolor[rgb]{0.981,0.987,0.993}$+$0.023 &  \\
\bottomrule
\end{tabular}
\caption{\textbf{LoCoMo $\Gamma(\pi)$ per trajectory.} Random is the anchor ($\Gamma{=}0$) and is omitted. Each block ends with the pooled $\Gamma$ of every column over the trajectories it covers and with paired differences, \SAVOR{} specialist or joint minus the column, on the trajectories both cover (blue: \SAVOR{} ahead). Gemini is omitted (Table~\ref{tab:main-results} gives its pooled values). Masked is the parameter-matched control. Shading follows Table~\ref{tab:main-results}; bold: best causal policy in the row.}
\label{tab:per-traj-locomo}
\end{table*}

\begin{table*}[t]
\centering
\small
\setlength{\tabcolsep}{4pt}
\begin{tabular}{llrrrrrrr}
\toprule
\textbf{Trajectory} & \textbf{Set} & \textbf{FIFO} & \textbf{LIFO} & \textbf{MMR} & \textbf{Item} & \textbf{Masked} & \textbf{\makecell{\SAVOR\\Spec.}} & \textbf{\makecell{\SAVOR\\Joint}} \\
\midrule
Zhang Xiaohong & LOTO & \cellcolor[rgb]{0.467,0.633,0.801}\textbf{0.630} & \cellcolor[rgb]{0.816,0.447,0.492}$-$0.630 & \cellcolor[rgb]{0.912,0.736,0.757}$-$0.301 & \cellcolor[rgb]{0.694,0.789,0.886}0.362 & \cellcolor[rgb]{0.593,0.720,0.848}0.482 & \cellcolor[rgb]{0.591,0.718,0.847}0.484 & \cellcolor[rgb]{0.593,0.720,0.848}0.482 \\
He Feng & dev & \cellcolor[rgb]{0.623,0.741,0.859}0.446 & \cellcolor[rgb]{0.870,0.609,0.641}$-$0.446 & \cellcolor[rgb]{0.932,0.953,0.974}0.081 & \cellcolor[rgb]{0.757,0.833,0.909}0.287 & \cellcolor[rgb]{0.502,0.657,0.814}0.590 & \cellcolor[rgb]{0.477,0.640,0.804}0.619 & \cellcolor[rgb]{0.474,0.638,0.803}\textbf{0.622} \\
Lu Yun & dev & \cellcolor[rgb]{0.786,0.853,0.920}0.253 & \cellcolor[rgb]{0.926,0.778,0.796}$-$0.253 & \cellcolor[rgb]{0.994,0.981,0.982}$-$0.022 & \cellcolor[rgb]{0.747,0.826,0.905}0.299 & \cellcolor[rgb]{0.428,0.606,0.786}\textbf{0.677} & \cellcolor[rgb]{0.429,0.607,0.787}0.676 & \cellcolor[rgb]{0.486,0.646,0.808}0.609 \\
Zhao Li & dev & \cellcolor[rgb]{0.466,0.632,0.800}\textbf{0.632} & \cellcolor[rgb]{0.816,0.446,0.491}$-$0.632 & \cellcolor[rgb]{0.931,0.793,0.810}$-$0.236 & \cellcolor[rgb]{0.787,0.853,0.920}0.252 & \cellcolor[rgb]{0.703,0.795,0.889}0.352 & \cellcolor[rgb]{0.677,0.778,0.879}0.382 & \cellcolor[rgb]{0.759,0.834,0.910}0.285 \\
Zhou Ting & dev & \cellcolor[rgb]{0.526,0.674,0.823}0.561 & \cellcolor[rgb]{0.836,0.508,0.548}$-$0.561 & \cellcolor[rgb]{0.890,0.669,0.696}$-$0.377 & \cellcolor[rgb]{0.880,0.917,0.955}0.142 & \cellcolor[rgb]{0.483,0.644,0.807}0.612 & \cellcolor[rgb]{0.460,0.628,0.798}\textbf{0.639} & \cellcolor[rgb]{0.624,0.741,0.859}0.445 \\
Zhu Xiaolong & dev & \cellcolor[rgb]{0.528,0.675,0.824}\textbf{0.558} & \cellcolor[rgb]{0.837,0.510,0.550}$-$0.558 & \cellcolor[rgb]{0.961,0.882,0.892}$-$0.134 & \cellcolor[rgb]{0.856,0.901,0.946}0.171 & \cellcolor[rgb]{0.917,0.943,0.969}0.098 & \cellcolor[rgb]{0.663,0.768,0.874}0.399 & \cellcolor[rgb]{0.711,0.801,0.892}0.342 \\
dragon beautiful & dev & \cellcolor[rgb]{0.719,0.806,0.895}0.333 & \cellcolor[rgb]{0.903,0.708,0.732}$-$0.333 & \cellcolor[rgb]{0.902,0.704,0.729}$-$0.337 & \cellcolor[rgb]{0.667,0.771,0.876}0.394 & \cellcolor[rgb]{0.549,0.689,0.831}0.534 & \cellcolor[rgb]{0.463,0.630,0.799}0.636 & \cellcolor[rgb]{0.461,0.629,0.798}\textbf{0.638} \\
\midrule
\multicolumn{2}{l}{Pooled (dev + LOTO)} & \cellcolor[rgb]{0.596,0.722,0.849}0.478 & \cellcolor[rgb]{0.860,0.580,0.615}$-$0.478 & \cellcolor[rgb]{0.947,0.842,0.855}$-$0.180 & \cellcolor[rgb]{0.767,0.839,0.913}0.276 & \cellcolor[rgb]{0.592,0.719,0.847}0.483 & \cellcolor[rgb]{0.533,0.678,0.825}\textbf{0.553} & \cellcolor[rgb]{0.580,0.710,0.843}0.497 \\
\multicolumn{2}{l}{$\Delta$ spec.\ $-$ col.} & \cellcolor[rgb]{0.937,0.957,0.976}$+$0.075 & \cellcolor[rgb]{0.155,0.418,0.684}$+$1.031 & \cellcolor[rgb]{0.381,0.573,0.768}$+$0.733 & \cellcolor[rgb]{0.766,0.839,0.913}$+$0.277 & \cellcolor[rgb]{0.941,0.960,0.978}$+$0.069 &  & \cellcolor[rgb]{0.953,0.968,0.983}$+$0.055 \\
\multicolumn{2}{l}{$\Delta$ joint $-$ col.} & \cellcolor[rgb]{0.984,0.989,0.994}$+$0.019 & \cellcolor[rgb]{0.176,0.432,0.692}$+$0.976 & \cellcolor[rgb]{0.427,0.605,0.786}$+$0.678 & \cellcolor[rgb]{0.813,0.871,0.930}$+$0.221 & \cellcolor[rgb]{0.988,0.992,0.996}$+$0.014 & \cellcolor[rgb]{0.984,0.952,0.955}$-$0.055 &  \\
\midrule
Han Gang & test & \cellcolor[rgb]{0.628,0.744,0.861}0.441 & \cellcolor[rgb]{0.871,0.613,0.645}$-$0.441 & \cellcolor[rgb]{0.919,0.757,0.777}$-$0.277 & \cellcolor[rgb]{0.699,0.793,0.888}0.356 & \cellcolor[rgb]{0.523,0.672,0.822}\textbf{0.564} & \cellcolor[rgb]{0.613,0.734,0.855}0.457 & \cellcolor[rgb]{0.688,0.785,0.883}0.369 \\
Huang Xin & test & \cellcolor[rgb]{0.985,0.956,0.959}$-$0.050 & \cellcolor[rgb]{0.957,0.971,0.984}0.050 & \cellcolor[rgb]{0.879,0.917,0.955}0.143 & \cellcolor[rgb]{0.439,0.614,0.790}0.664 & \cellcolor[rgb]{0.396,0.584,0.774}0.715 & \cellcolor[rgb]{0.351,0.553,0.757}\textbf{0.768} & \cellcolor[rgb]{0.401,0.587,0.776}0.709 \\
Lin Wen & test & \cellcolor[rgb]{0.640,0.752,0.865}0.426 & \cellcolor[rgb]{0.875,0.626,0.656}$-$0.426 & \cellcolor[rgb]{0.969,0.907,0.915}$-$0.106 & \cellcolor[rgb]{0.484,0.644,0.807}0.611 & \cellcolor[rgb]{0.366,0.563,0.763}0.751 & \cellcolor[rgb]{0.342,0.547,0.754}\textbf{0.779} & \cellcolor[rgb]{0.415,0.597,0.781}0.692 \\
Xia Tong & test & \cellcolor[rgb]{0.783,0.851,0.919}0.256 & \cellcolor[rgb]{0.925,0.775,0.793}$-$0.256 & \cellcolor[rgb]{0.941,0.823,0.837}$-$0.202 & \cellcolor[rgb]{0.775,0.845,0.916}0.266 & \cellcolor[rgb]{0.507,0.660,0.816}0.584 & \cellcolor[rgb]{0.466,0.632,0.800}\textbf{0.633} & \cellcolor[rgb]{0.470,0.635,0.802}0.627 \\
Xu Jia & test & \cellcolor[rgb]{0.459,0.628,0.798}\textbf{0.640} & \cellcolor[rgb]{0.813,0.438,0.484}$-$0.640 & \cellcolor[rgb]{0.893,0.678,0.705}$-$0.366 & \cellcolor[rgb]{0.816,0.873,0.931}0.218 & \cellcolor[rgb]{0.722,0.809,0.896}0.329 & \cellcolor[rgb]{0.506,0.660,0.815}0.584 & \cellcolor[rgb]{0.465,0.632,0.800}0.633 \\
Yang Wei & test & \cellcolor[rgb]{0.412,0.595,0.780}\textbf{0.696} & \cellcolor[rgb]{0.797,0.389,0.439}$-$0.696 & \cellcolor[rgb]{0.944,0.830,0.844}$-$0.193 & \cellcolor[rgb]{0.533,0.678,0.825}0.553 & \cellcolor[rgb]{0.521,0.670,0.821}0.567 & \cellcolor[rgb]{0.620,0.738,0.858}0.450 & \cellcolor[rgb]{0.593,0.720,0.848}0.481 \\
\midrule
\multicolumn{2}{l}{Pooled (test)} & \cellcolor[rgb]{0.694,0.789,0.886}0.362 & \cellcolor[rgb]{0.894,0.682,0.708}$-$0.362 & \cellcolor[rgb]{0.958,0.875,0.885}$-$0.143 & \cellcolor[rgb]{0.609,0.731,0.854}0.463 & \cellcolor[rgb]{0.489,0.648,0.809}0.604 & \cellcolor[rgb]{0.470,0.635,0.802}\textbf{0.627} & \cellcolor[rgb]{0.498,0.654,0.812}0.594 \\
\multicolumn{2}{l}{$\Delta$ spec.\ $-$ col.} & \cellcolor[rgb]{0.777,0.846,0.916}$+$0.264 & \cellcolor[rgb]{0.164,0.424,0.687}$+$0.989 & \cellcolor[rgb]{0.350,0.552,0.757}$+$0.769 & \cellcolor[rgb]{0.861,0.904,0.948}$+$0.164 & \cellcolor[rgb]{0.981,0.987,0.993}$+$0.022 &  & \cellcolor[rgb]{0.972,0.981,0.990}$+$0.033 \\
\multicolumn{2}{l}{$\Delta$ joint $-$ col.} & \cellcolor[rgb]{0.804,0.865,0.927}$+$0.231 & \cellcolor[rgb]{0.192,0.444,0.698}$+$0.956 & \cellcolor[rgb]{0.378,0.571,0.767}$+$0.736 & \cellcolor[rgb]{0.889,0.924,0.959}$+$0.131 & \cellcolor[rgb]{0.997,0.991,0.991}$-$0.011 & \cellcolor[rgb]{0.990,0.971,0.973}$-$0.033 &  \\
\bottomrule
\end{tabular}
\caption{\textbf{PerLTQA $\Gamma(\pi)$ per trajectory.} Random is the anchor ($\Gamma{=}0$) and is omitted. Each block ends with the pooled $\Gamma$ of every column over the trajectories it covers and with paired differences, \SAVOR{} specialist or joint minus the column, on the trajectories both cover (blue: \SAVOR{} ahead). Gemini is omitted (Table~\ref{tab:main-results} gives its pooled values). Masked is the parameter-matched control. Shading follows Table~\ref{tab:main-results}; bold: best causal policy in the row.}
\label{tab:per-traj-perltqa}
\end{table*}

\section{Why \texorpdfstring{\SAVORjoint{}}{SAVOR-Joint} Works}
\label{sec:appendix-why}

\subsection{What the Policy Learns}
\label{sec:appendix-policy-anatomy}

To see why \SAVOR{} works, we replay \SAVORjoint{}, \SAVORspec{}, item-only, and Gemini at the paper's budgets ($B{=}64$ for
LoCoMo and PersonaMem-v2, $32$ for PerLTQA) on the dev and LOTO trajectories and classify
every decision: \emph{reject} the arrival (what LIFO always does), or \emph{evict} an
incumbent, either the oldest (what FIFO always does) or any other. We record whether each
arrival and each evicted memory is gold support for some probe, and the share of the final
slate that is support. Gemini is replayed
from its cached per-item keep/discard judgments, so its rows cover only trajectories on which every
item was judged: all three on LoCoMo, three on PerLTQA, and two on PersonaMem-v2. PersonaMem-v2 uses the paper's first $16$ dev+LOTO
trajectories.

\begin{table*}[t]
\centering
\small
\setlength{\tabcolsep}{3.5pt}
\begin{tabular}{llrrrrrrrr}
\toprule
& & \multicolumn{2}{c}{\textbf{Decisions}} & \multicolumn{3}{c}{\textbf{Arrival evidence}} & \multicolumn{2}{c}{\textbf{Retained memory}} & \\
\cmidrule(lr){3-4}\cmidrule(lr){5-7}\cmidrule(lr){8-9}
\textbf{Benchmark} & \textbf{Policy} & Reject & Evict & Admit & Reject & Lift & Evict-support & Slate-support & $J$ \\
\midrule
LoCoMo & Hindsight ref. & $89\%$ & $11\%$ & $1.00$ & $0.08$ & $12.3\times$ & $16\%$ & $1.00$ & $0.719$ \\
 & \SAVORjoint{} & $93\%$ & $7\%$ & $0.47$ & $0.16$ & $3.0\times$ & $17\%$ & $0.46$ & $0.244$ \\
 & \SAVORspec{} & $91\%$ & $9\%$ & $0.53$ & $0.14$ & $3.7\times$ & $17\%$ & $0.55$ & $0.331$ \\
 & Item-only & $80\%$ & $20\%$ & $0.37$ & $0.13$ & $2.8\times$ & $25\%$ & $0.48$ & $0.283$ \\
 & Gemini Flash & $94\%$ & $6\%$ & $0.38$ & $0.17$ & $2.3\times$ & $9\%$ & $0.44$ & $0.215$ \\
\midrule
PersonaMem-v2 & Hindsight ref. & $91\%$ & $9\%$ & $1.00$ & $0.12$ & $8.0\times$ & $0\%$ & $0.43$ & $0.880$ \\
 & \SAVORjoint{} & $92\%$ & $8\%$ & $0.60$ & $0.17$ & $3.4\times$ & $38\%$ & $0.37$ & $0.692$ \\
 & \SAVORspec{} & $94\%$ & $6\%$ & $0.57$ & $0.19$ & $3.0\times$ & $33\%$ & $0.37$ & $0.689$ \\
 & Item-only & $90\%$ & $10\%$ & $0.50$ & $0.17$ & $2.9\times$ & $32\%$ & $0.37$ & $0.695$ \\
 & Gemini Flash & $90\%$ & $10\%$ & $0.36$ & $0.19$ & $1.9\times$ & $36\%$ & $0.37$ & $0.631$ \\
\midrule
PerLTQA & Hindsight ref. & $23\%$ & $77\%$ & $1.00$ & $0.67$ & $1.5\times$ & $82\%$ & $1.00$ & $0.764$ \\
 & \SAVORjoint{} & $44\%$ & $56\%$ & $0.89$ & $0.97$ & $0.9\times$ & $82\%$ & $0.88$ & $0.595$ \\
 & \SAVORspec{} & $38\%$ & $62\%$ & $0.89$ & $0.97$ & $0.9\times$ & $85\%$ & $0.87$ & $0.622$ \\
 & Item-only & $34\%$ & $66\%$ & $0.91$ & $0.95$ & $1.0\times$ & $82\%$ & $0.91$ & $0.552$ \\
 & Gemini Flash & $99\%$ & $1\%$ & $1.00$ & $0.96$ & $1.0\times$ & $0\%$ & $0.89$ & $0.255$ \\
\bottomrule
\end{tabular}
\vspace{-2mm}
\caption{\textbf{How each policy spends its decisions.} Decisions: share that reject the
arrival or evict an incumbent. Arrival evidence: share of admitted and of rejected arrivals that
are gold support for some probe, and their ratio (Lift). Retained memory: share of evicted
memories that are support, and share of the final slate that is support. $J$: final coverage at
this one budget. Hindsight ref.: the reference walk that takes the highest-hindsight-value removal
at every decision, the source of the training labels.}
\label{tab:policy-anatomy}
\vspace{-2mm}
\end{table*}

\paragraph{A selective gatekeeper.} On LoCoMo and PersonaMem-v2 \SAVORjoint{} rejects $92$--$93\%$
of arrivals, as does the hindsight reference walk its labels come from ($89$--$91\%$, against $23\%$
on PerLTQA), so it looks like LIFO on the surface. What separates it is which few arrivals it
admits: they are gold support $47$--$60\%$ of the time, against $16$--$17\%$ for the ones it
rejects, a $3.0$--$3.4\times$ lift that exceeds item-only ($2.8$--$2.9\times$) and Gemini
($1.9$--$2.3\times$); \SAVORspec{} reaches $3.7\times$ on LoCoMo. On LoCoMo both \SAVOR{} variants
evict support less often than item-only ($17\%$ vs.\ $25\%$), but only the specialist turns this
into a richer slate: $55\%$ evidence, against $46\%$ for \SAVORjoint{}, $48\%$ for item-only, and
$44\%$ for Gemini, the cost of sharing one model across regimes. On PersonaMem-v2 at this budget
every learned policy reaches nearly the same coverage with equally evidence-rich slates; the
\SAVOR{} lead there comes from other budgets.

\paragraph{Admission versus eviction errors.}
We distinguish evidence lost through rejection
at arrival from evidence admitted but subsequently
evicted.
At $B=64$, rejection accounts for 94--98\% of
\SAVOR{}'s misses on LoCoMo, 85--95\% on
PersonaMem-v2, and 56--64\% on PerLTQA.
This pattern persists for multi-memory questions,
where rejection accounts for 86--93\% of misses
and mixed errors account for 0--8\%.
Conversely, approximately 91\% of MMR's misses
on PersonaMem-v2 result from eviction.
These findings identify admission decisions as
the primary source of evidence loss for \SAVOR{},
suggesting that improving admission under
uncertain future demand is a promising direction.

\begin{table}[t]
\centering
\small
\setlength{\tabcolsep}{4pt}
\begin{tabular}{lrrr}
\toprule
\textbf{Policy} & \textbf{LoCoMo} & \textbf{\makecell{Persona-\\Mem-v2}} & \textbf{PerLTQA} \\
\midrule
Whole stream & $0.30$ & $0.29$ & $3.76$ \\
\midrule
FIFO & $0.25$ & $0.26$ & $4.96$ \\
LIFO & $0.47$ & $0.36$ & $2.32$ \\
Item-only & $0.92$ & $0.37$ & $4.59$ \\
\SAVORjoint{} & $0.81$ & $0.37$ & $4.97$ \\
\SAVORspec{} & $\mathbf{1.01}$ & $0.37$ & $\mathbf{5.17}$ \\
Gemini 3.8 Flash & $0.73$ & $0.37$ & $1.97$ \\
\bottomrule
\end{tabular}
\vspace{-2mm}
\caption{\textbf{Mean fan-out of retained memories}: the number of probes whose support
includes a memory, averaged over each policy's final slate at the paper's budgets; the first row
averages over every memory in the stream.}
\label{tab:fanout}
\vspace{-2mm}
\end{table}

\paragraph{Keeping the evidence that answers most.} On PerLTQA almost every memory is
support, so admission selectivity cannot separate policies (lift $\approx1$ for every policy).
There the question is which support survives. \SAVORjoint{} keeps memories that support $5.0$
probes each on average and \SAVORspec{} $5.2$, against $3.8$ over the stream, $4.6$ for
item-only, and $2.0$ for Gemini (Table~\ref{tab:fanout}); on LoCoMo the joint slate supports
$0.8$ probes per memory and the specialist's $1.0$, against $0.3$ over the stream. FIFO also
keeps high-fan-out memories on PerLTQA ($5.0$), because they arrive late, which is why it comes
close to both \SAVOR{} variants there. On PersonaMem-v2 no memory
supports two probes, so fan-out cannot differ.

\paragraph{Why Gemini fails.} Gemini judges each memory in isolation and has no signal for
which details a benchmark will ask about. On LoCoMo and PersonaMem-v2 its keep/discard
calls are a weak proxy for future need ($1.9$--$2.3\times$ lift). On PerLTQA it judges
$97\%$ of memories worth keeping, since every biographical fact looks important; every
decision then ties, it rejects $99\%$ of arrivals, and it degenerates to LIFO, keeping the
first $32$ memories. PerLTQA's evidence is back-loaded (Table~\ref{tab:evidence-position}),
so this lands both Gemini tiers below the random floor, next to LIFO.

\paragraph{Where the set encoder attends.} Along \SAVORjoint{}'s own rollouts ($911$ LoCoMo and
$822$ PersonaMem-v2 decisions at $B{=}64$, $272$ PerLTQA decisions at $B{=}32$) we recompute every
layer's per-head attention and group candidate pairs as \emph{partners} (gold support for the same
probe), \emph{look-alikes} (not partners, but in the top decile of embedding cosine at that
decision), or other (Table~\ref{tab:attention}). On PersonaMem-v2, whose evidence often comes in multi-memory sets,
$11$ of the $56$ heads attend to a candidate's partners more than $1.5$ times as strongly as to
unrelated memories, one head $4.4$ times, while look-alikes get no extra attention; the model never
sees support labels, so it learned this pairing from hindsight supervision alone. On LoCoMo, where
multi-memory evidence is rarer, four heads prefer partners (the strongest $1.7\times$) while the mean
over heads stays below parity; the LoCoMo specialist has none. PerLTQA has no partners to find,
since every probe needs one memory, and look-alikes draw only $1.05\times$ the attention of other
candidates there, so the masked joint model's collapse on PerLTQA (\Cref{sec:results-set}) does not
come from losing partner-finding; what attention gives the curating regime is a comparison of each
candidate with the rest of the slate. Attention weights show where the encoder looks, not what
drives its decisions, so this evidence is correlational.

\paragraph{Complementarity versus relative comparison.}
To disentangle the benefits of modeling evidence
complementarity from comparing candidate memories,
we evaluate a parameter-matched variant of \SAVOR{}
that masks attention between candidates.
On multi-memory questions, the two models achieve
similar coverage on LoCoMo (0.05--0.10 vs.\
0.07--0.10) and PersonaMem-v2 (0.34--0.36 vs.\
0.34).
However, on PerLTQA, where every question requires
a single memory, \SAVOR{} substantially outperforms
the masked variant (0.51--0.58 vs.\ 0.02--0.21).
These results suggest that the primary benefit of
slate conditioning is relative comparison among
competing memories, particularly when many
candidates are individually useful.
Although \SAVOR{} exhibits sensitivity to evidence
complementarity, its contribution to aggregate
coverage appears limited in these experiments.

\begin{table}[t]
\centering
\footnotesize
\setlength{\tabcolsep}{2pt}
\begin{tabular}{@{}>{\raggedright\arraybackslash}p{3.45cm}rrr@{}}
\toprule
& \textbf{LoCoMo} & \makecell{\textbf{Persona-}\\\textbf{Mem-v2}} & \textbf{PerLTQA} \\
\midrule
Partners vs.\ other (mean over heads) & $0.94\times$ & $1.25\times$ & --- \\
Heads with partners $>1.5\times$ other & $4/56$ & $11/56$ & --- \\
Strongest head, partners vs.\ other & $1.75\times$ & $4.41\times$ & --- \\
Look-alikes vs.\ other & $0.98\times$ & $1.00\times$ & $1.05\times$ \\
{[HISTORY]} vs.\ uniform share & $1.9\times$ & $2.3\times$ & $1.3\times$ \\
Rank corr.\ of attention received with age & $+0.05$ & $-0.47$ & $+0.08$ \\
\bottomrule
\end{tabular}
\vspace{-2mm}
\caption{\textbf{Where \SAVORjoint{}'s set encoder attends}, along its own rollouts at the paper's
budgets. Ratios compare mean attention between candidate pairs of each kind with unrelated pairs;
PerLTQA has no partner pairs because every probe needs one memory.}
\label{tab:attention}
\vspace{-2mm}
\end{table}

\subsection{Measuring Reference-to-Learner State Shift}
\label{sec:appendix-state-shift}

To test the state-shift account directly, we replay each LoCoMo evaluation trajectory at
$B{=}64$ twice with \SAVORjoint{}. In the \emph{learner} walk the policy acts
greedily, as in every rollout. In the \emph{forced} walk the policy sees the reference walk's
state at every decision, the state distribution its labels were mined on, and its choice is
recorded, but the reference action is taken. Both walks score every potential removal with the
same one-step hindsight value used for training labels and record the policy's regret. The learner walk also records drift,
$1-\text{Jaccard}$ between its retained set and the reference walk's after the same arrival.
The forced walk's history window follows the reference states, with one approximation: an
arrival the reference rejects but the policy would have admitted is logged as evicted rather
than rejected.

\begin{table}[t]
\centering
\footnotesize
\setlength{\tabcolsep}{2.5pt}
\begin{tabular}{lrrrr}
\toprule
& \textbf{Final} & \multicolumn{2}{c}{\textbf{One-step regret}} & \textbf{Regret by drift} \\
\textbf{Traj.} & \textbf{drift} & \textbf{Learner} & \textbf{Ref.} & \textbf{low $\to$ high} \\
\midrule
\texttt{conv-30} & $0.73$ & $0.0018$ & $0.0010$ & $0.0007 \to 0.0030$ \\
\texttt{conv-41} & $0.83$ & $0.0011$ & $0.0011$ & $0.0007 \to 0.0014$ \\
\texttt{conv-44} & $0.88$ & $0.0010$ & $0.0015$ & $0.0008 \to 0.0012$ \\
\bottomrule
\end{tabular}
\vspace{-2mm}
\caption{\textbf{State shift of \SAVORjoint{} on LoCoMo at $B{=}64$.} Final drift is $1-\text{Jaccard}$
between the learner's and the reference walk's retained sets over the last tenth of the
stream. One-step regret is the mean over decisions of best hindsight value minus the value of
the policy's choice, on its own states (Learner) and on the reference walk's states
(Reference). The last column splits the learner's decisions into drift terciles.}
\label{tab:state-shift}
\vspace{-2mm}
\end{table}

Drift grows steadily through every trajectory, so the learner spends most of its decisions on
states well outside those it was trained on. It is not consistently worse per decision there:
its one-step regret on its own states matches or undercuts its regret on reference states on two
trajectories and is higher on \texttt{conv-30} ($0.0018$ vs.\ $0.0010$). Within the learner walk,
regret is $1.5$ to $4$ times higher in the most-drifted third of decisions, but drift and stream position rise together, so this split does not isolate drift.
The measurement supports the part of the state-shift account that matters for evaluation,
that learner-induced states differ substantially from training states, and does not show that the
policy's per-decision quality degrades on them.

\paragraph{Why the policy transfers.} \SAVORjoint{} scores a memory almost the same way whatever
surrounds it. At each stream position the learner and forced walks hold different slates but share
some incumbents; ranking those shared incumbents by the policy's removal scores gives a Spearman
correlation of $0.954$ between the two walks on LoCoMo ($0.955$, $0.970$, and $0.935$ on its three
trajectories), still $0.948$ in the most-drifted third of decisions, where the two slates share
about a third of their contents.
What does change is the call on the arrival: the two walks make the same admit-or-reject decision
$85$--$88\%$ of the time. The surrounding set therefore acts mostly as a threshold on admission
rather than reordering the incumbents, and landing on unfamiliar slates changes few decisions.
The same holds on PerLTQA (rank agreement $0.984$ over seven trajectories, same arrival call
$81\%$). PersonaMem-v2 differs: rank agreement is lowest there ($0.944$ over $16$ trajectories,
$0.84$ on one), although its slates drift least (mean drift $0.15$, against $0.62$ on LoCoMo).
This is correlational; it shows what the scorer does, not which training choice produces it.

\paragraph{Learner-state regret is also a misleading proxy.} Across six specialist checkpoints,
offline regret at the learner's own visited states correlates with closed-loop $J$ with
\emph{the wrong sign} ($\rho{=}{+}0.82$, $n{=}6$; restricted to LoCoMo's three
checkpoints, a perfect rank inversion, $\rho{=}{+}1.00$) --- lower estimated regret
predicting \emph{worse} downstream policies. Like pairwise accuracy
(\Cref{sec:results-offline}), learner-state regret should not be used for model selection
here.

\subsection{Why the Scorer Transfers: Training Ablations}
\label{sec:appendix-transfer-ablation}

Two design choices are meant to let a scorer trained on reference-walk states act well on
the states it creates itself (\Cref{sec:hindsight}): every state labels a ranking over all
$B{+}1$ removals, and pair weights $w_{ab}$ discount comparisons the sampled futures disagree
on. We retrain the LoCoMo and PerLTQA \SAVORspec{} models with one change each, keeping data,
architecture, seed, and training schedule fixed, and evaluate by the same closed-loop rollout. \emph{Reference pairs
only} keeps only Bradley--Terry pairs that involve each state's reference action (the highest
mean scenario value), close to behavior cloning of the reference walk; \emph{uniform weights}
sets every $w_{ab}=1$.

\begin{table}[t]
\centering
\footnotesize
\setlength{\tabcolsep}{2.5pt}
\resizebox{\columnwidth}{!}{\begin{tabular}{lrrrrr}
\toprule
& & & \textbf{Offline} & \textbf{Offline} & \textbf{Final} \\
\textbf{Labels} & $\Gamma$ & \textbf{Wins} & \textbf{frac.-opt.} & \textbf{regret} & \textbf{drift} \\
\midrule
\multicolumn{6}{l}{\textit{LoCoMo}} \\
\makecell[l]{All pairs,\\weighted (\SAVOR)} & $\mathbf{0.346}$ & --- & $0.684$ & $0.0045$ & $0.63$--$0.83$ \\
Reference pairs & $0.249$ & $0/3$ & $0.658$ & $0.0044$ & $0.72$--$0.85$ \\
Uniform weights & $0.316$ & $0/3$ & $0.671$ & $0.0045$ & --- \\
\midrule
\multicolumn{6}{l}{\textit{PerLTQA}} \\
\makecell[l]{All pairs,\\weighted (\SAVOR)} & $0.553$ & --- & --- & $0.0017$ & --- \\
Reference pairs & $0.191$ & $0/7$ & --- & $0.0065$ & --- \\
Uniform weights & $\mathbf{0.570}$ & $5/7$ & --- & $0.0022$ & --- \\
\bottomrule
\end{tabular}}
\vspace{-2mm}
\caption{\textbf{Training-label ablations on LoCoMo and PerLTQA} (dev plus the LOTO fold,
seed $0$; --- = not measured).
$\Gamma$ is closed-loop; Wins counts trajectories where the ablation beats \SAVORspec{}. Offline
metrics are measured on held-out reference-walk decisions. Final drift is $1-\text{Jaccard}$
between the learner's and the reference walk's slates over the last tenth of each
trajectory at $B{=}64$.}
\label{tab:transfer-ablation}
\vspace{-2mm}
\end{table}

Restricting the labels to reference-action pairs is the larger loss, and it replicates. On
LoCoMo it leaves every offline metric essentially unchanged but cuts closed-loop $\Gamma$ by
$28\%$, below the item-only ablation ($0.302$), and it is worse on every trajectory ($0.314$,
$0.222$, $0.201$ against \SAVORspec{}'s $0.439$, $0.365$, $0.219$). On PerLTQA it cuts $\Gamma$ from
$0.553$ to $0.191$, again below item-only ($0.276$) and worse on all seven trajectories (paired
difference $+0.362$, 95\% CI $[+0.272, +0.460]$); there offline regret does rise, from $0.0017$
to $0.0065$. The reference-pairs model also drifts further from the reference walk, and
on two of three trajectories its one-step regret is higher on its own states than on
reference states ($0.0018$ vs.\ $0.0014$, $0.0011$ vs.\ $0.0008$), a gap \SAVORspec{} does not
show (\Cref{sec:appendix-state-shift}); these per-step differences are small, so the $\Gamma$
loss accumulates over many decisions. The ablated model keeps the set encoder; what it loses
is the training signal that ranks the off-reference removals relative to one another within
each slate. Learning that ranking of every removal, not only against the one the
reference walk takes, is the likely reason the scorer acts well once it leaves the reference path.
Uniform weights cost less on LoCoMo ($0.316$, worse on all three trajectories) and nothing on
PerLTQA, where they score $0.570$ against $0.553$ (paired difference $-0.017$,
$[-0.035, +0.001]$, ahead on $5$ of $7$), so discounting comparisons the sampled futures
disagree on helps on LoCoMo, where some probes need several items jointly, but not on PerLTQA, where
every probe needs a single item. All ablations are single-seed.

\Cref{tab:ablations-joint} collects every variant for both model families against its own
reference, adding two loss ablations: \emph{Bradley--Terry only} drops the quantile loss
($\lambda_{\mathrm{QR}}{=}0$), and \emph{quantile only} drops the Bradley--Terry loss and decides by the median
predicted value of each removal (\Cref{sec:results-set} discusses the joint rows). For the
specialists, ranking carries the policy. Without the quantile loss the scorer is unchanged on
LoCoMo ($-0.002$) and better on PerLTQA ($+0.030$, ahead on $6$ of $7$ trajectories), so the
auxiliary is not what makes \SAVOR{} work there. Without the ranking loss, the median rule matches
the specialist on PerLTQA, where every probe needs a single item and a memory's value barely depends
on the rest of the slate, but falls to the random floor on LoCoMo ($-0.002$). Deciding the
specialist itself by its jointly trained median loses most of its $\Gamma$ on both benchmarks, so
that head is not a usable ranker.

On \SAVORjoint{}, the label ablations split by benchmark. Restricting the labels to reference-action
pairs costs $0.096$ on PersonaMem-v2 and $0.126$ on PerLTQA, ahead on only $37$ of $151$ and $0$ of
$7$ trajectories, but gains $0.050$ on LoCoMo (ahead on $3$ of $3$, about one seed-SD, so within what
three trajectories can resolve). Uniform weights change little: $+0.006$ on LoCoMo, $-0.001$ on
PersonaMem-v2, and $-0.051$ on PerLTQA, the one gap whose interval spans zero. LoCoMo is the benchmark
where a more decisive signal, whether hard labels or reference pairs, helps the joint model; PerLTQA
and PersonaMem-v2 need the all-pairs, gap-scaled labels.
Splitting ties evenly instead, so that a pair tied in every future carries no weight
(\Cref{eq:scenario_preference} counts ties toward the later removal), changes $\Gamma$ by
$+0.049$ on LoCoMo, $-0.152$ on PersonaMem-v2, and $+0.065$ on PerLTQA (ahead on $2$ of $3$,
$28$ of $151$, and $7$ of $7$ trajectories). On PersonaMem-v2, where a third of removal pairs tie
in every future, the tie rule supplies the preference for keeping incumbents that the
benchmark's best fixed rule, LIFO, also encodes; on PerLTQA, where ties are rare, the even split
helps.

\begin{table*}[t]
\centering
\small
\setlength{\tabcolsep}{5pt}
\begin{tabular}{lrrrrrr}
\toprule
& \multicolumn{2}{c}{\textbf{LoCoMo}} & \multicolumn{2}{c}{\textbf{PersonaMem-v2}} & \multicolumn{2}{c}{\textbf{PerLTQA}} \\
\cmidrule(lr){2-3}\cmidrule(lr){4-5}\cmidrule(lr){6-7}
\textbf{Variant} & $\Gamma$ & $\Delta$ & $\Gamma$ & $\Delta$ & $\Gamma$ & $\Delta$ \\
\midrule
\SAVORjoint{} & $\mathbf{0.258}$ & & $\mathbf{0.373}$ & & $\mathbf{0.497}$ & \\
\quad three seeds, mean $\pm$ SD & \multicolumn{2}{l}{$0.238\pm0.037$} & \multicolumn{2}{l}{$0.373\pm0.002$} & \multicolumn{2}{l}{$0.520\pm0.029$} \\
\midrule
\multicolumn{7}{l}{\textit{Set conditioning}} \\
Masked attention & $0.207$ & $-$0.051 & $0.364$ & $-$0.009$^{*}$ & $-0.005$ & $-$0.502$^{*}$ \\
\midrule
\multicolumn{7}{l}{\textit{Loss}} \\
Bradley--Terry only ($\lambda_{\mathrm{QR}}{=}0$) & $0.214$ & $-$0.044$^{*}$ & $0.369$ & $-$0.004$^{*}$ & $0.372$ & $-$0.126$^{*}$ \\
Quantile only (median) & $0.207$ & $-$0.052 & $0.224$ & $-$0.150$^{*}$ & $0.594$ & +0.096$^{*}$ \\
\midrule
\multicolumn{7}{l}{\textit{Labels}} \\
Hard labels (mean value) & $0.315$ & +0.057$^{*}$ & $0.410$ & +0.037$^{*}$ & $0.422$ & $-$0.075$^{*}$ \\
Reference pairs only & $0.309$ & +0.050$^{*}$ & $0.277$ & $-$0.096$^{*}$ & $0.372$ & $-$0.126$^{*}$ \\
Uniform pair weights & $0.264$ & +0.006 & $0.372$ & $-$0.001 & $0.447$ & $-$0.051 \\
Ties split evenly & $0.307$ & +0.049 & $0.221$ & $-$0.152$^{*}$ & $0.563$ & +0.065$^{*}$ \\
\midrule
\midrule
\multicolumn{7}{l}{\textbf{Per-benchmark specialists} (reference: \SAVORspec{})} \\
\SAVORspec{} & $\mathbf{0.346}$ & & $\mathbf{0.374}$ & & $\mathbf{0.553}$ & \\
\midrule
\multicolumn{7}{l}{\textit{Model}} \\
Item-only & $0.302$ & $-$0.044 & $0.338$ & $-$0.036$^{*}$ & $0.276$ & $-$0.277$^{*}$ \\
Masked attention & $0.288$ & $-$0.058$^{*}$ & $0.372$ & $-$0.002 & $0.483$ & $-$0.069$^{*}$ \\
\midrule
\multicolumn{7}{l}{\textit{Training labels}} \\
Reference pairs only & $0.249$ & $-$0.097$^{*}$ & --- & --- & $0.191$ & $-$0.362$^{*}$ \\
Uniform pair weights & $0.316$ & $-$0.030$^{*}$ & --- & --- & $0.570$ & +0.017 \\
\midrule
\multicolumn{7}{l}{\textit{Loss}} \\
Bradley--Terry only ($\lambda_{\mathrm{QR}}{=}0$) & $0.344$ & $-$0.002 & --- & --- & $0.582$ & +0.030$^{*}$ \\
Quantile only (median) & $-0.002$ & $-$0.347$^{*}$ & --- & --- & $0.566$ & +0.013 \\
\SAVORspec{} decided by its median & $0.084$ & $-$0.261$^{*}$ & --- & --- & $0.335$ & $-$0.217$^{*}$ \\
\bottomrule
\end{tabular}
\caption{\textbf{Ablations of \SAVORjoint{} and of the per-benchmark specialists.} Each variant retrains its reference model with one change (seed $0$) and is scored on the trajectories of Table~\ref{tab:main-results}; $\Delta$ is the paired difference from that block's reference (\SAVORjoint{} above, \SAVORspec{} below); $^{*}$ marks a 95\% trajectory-bootstrap interval that excludes $0$. Hard labels compare the mean value of the sampled futures instead of the futures themselves; --- = not run. Item-only and masked are controls on set conditioning.}
\label{tab:ablations-joint}
\end{table*}

\subsection{Learned Baselines}
\label{sec:appendix-learned-baselines}

\Cref{tab:learned-baselines} compares \SAVORjoint{} with learned policies trained on the same three
training sets, none of which uses an LLM, and with two variants of \SAVORjoint{} that add a
full-horizon ``not needed'' loss (analyzed with the other losses below). Item-only scoring keeps \SAVORjoint{}'s training but
scores each memory alone. The ``will it be needed?'' classifier is a logistic regression on a memory's
EmbeddingGemma vector that predicts whether the memory is evidence for any later question, balanced
across classes and benchmarks; because its score is fixed per memory, the online walk ends with the
$B$ highest-scoring memories. Behavior cloning trains \SAVORjoint{}'s model by cross-entropy on the
hindsight-best removal alone, without the quantile loss, with the target on the first removal tied for
best or spread evenly over all of them. PPO trains the same model, from the same initialization as
\SAVORjoint{}, by reinforcement learning on the final slate's coverage, with each episode's advantage
taken relative to eight rollouts of the same trajectory; it trains for $12$ hours, against $4.6$ for
\SAVORjoint{}, and keeps the checkpoint that scores best on the three held-out training trajectories
at the training budget.

Predicting usefulness works where few memories are evidence and fails where nearly all are. The
classifier beats \SAVORjoint{} on LoCoMo dev ($\Gamma=0.416$ vs.\ $0.258$, ahead on all three
trajectories) and comes within $0.020$ of it on LoCoMo test ($0.358$ vs.\ $0.378$), but trails it on
PersonaMem-v2 ($0.271$ vs.\ $0.373$; test $0.258$ vs.\ $0.393$) and stays near random on PerLTQA
($0.033$; test $0.062$), where $87\%$ of memories are evidence and a usefulness score cannot say which
to drop.

Imitating the reference action fails where most removals tie. The hindsight-best removal is tied in
every PersonaMem-v2 state we checked (a median of $39$ of $65$ removals), in $72\%$ of LoCoMo states,
and in $19\%$ of PerLTQA states. Behavior cloning on the first tied removal falls below random on
PersonaMem-v2 ($\Gamma=-0.027$) while staying level with \SAVORjoint{} elsewhere; spreading the target
over every tied removal recovers part of that ($0.239$) but still trails by $0.135$. Behavior cloning
picks the hindsight-best removal on held-out decisions as often as \SAVORjoint{} ($74.9\%$ vs.\
$75.4\%$), so the gap appears only in closed loop.

Reinforcement learning on final coverage is competitive on development data but does not hold on
test. PPO is level with \SAVORjoint{} on LoCoMo and PersonaMem-v2 dev and ahead on PerLTQA ($0.580$
vs.\ $0.497$). On the held-out test trajectories it trails on LoCoMo ($0.283$ vs.\ $0.378$, both
trajectories), matches on PersonaMem-v2 ($0.401$ vs.\ $0.393$), and its PerLTQA gain reverses
($0.546$ vs.\ $0.594$, not significant). With $2.6\times$ the training time and one seed, we read it as
comparable to hindsight ranking, not better.

Reinforcement-learning memory agents are not direct baselines here, because they place an LLM in
every decision and learn from answered questions. Memory-R1 \citep{memoryr1} fine-tunes an LLM with
reinforcement learning to choose memory operations, rewarded by downstream question answering, and
agentic memory managers \citep{yu2026agenticmemorylearningunified} likewise call an LLM for each
memory operation. Every policy here instead decides before any question exists, at no per-call cost,
and uses support labels only during training. PPO is the reinforcement-learning counterpart in this
setting: it optimizes final support coverage directly, with the same model and training data as
\SAVORjoint{}.

\begin{table*}[t]
\centering
\small
\setlength{\tabcolsep}{5pt}
\begin{tabular}{lrrrrrr}
\toprule
& \multicolumn{2}{c}{\textbf{LoCoMo}} & \multicolumn{2}{c}{\textbf{PersonaMem-v2}} & \multicolumn{2}{c}{\textbf{PerLTQA}} \\
\cmidrule(lr){2-3}\cmidrule(lr){4-5}\cmidrule(lr){6-7}
\textbf{Variant} & $\Gamma$ & $\Delta$ & $\Gamma$ & $\Delta$ & $\Gamma$ & $\Delta$ \\
\midrule
\SAVORjoint{} & $0.258$ & & $0.373$ & & $0.497$ & \\
\midrule
Item-only scoring & $0.240$ & $-$0.018 & $0.345$ & $-$0.028$^{*}$ & $0.307$ & $-$0.190$^{*}$ \\
``Will it be needed?'' classifier & $0.416$ & +0.158$^{*}$ & $0.271$ & $-$0.103$^{*}$ & $0.033$ & $-$0.464$^{*}$ \\
Behavior cloning & $0.264$ & +0.005 & $-0.027$ & $-$0.400$^{*}$ & $0.561$ & +0.063 \\
Behavior cloning, tie-aware target & $0.297$ & +0.039 & $0.239$ & $-$0.135$^{*}$ & $0.457$ & $-$0.041 \\
\SAVORjoint{} + ``not needed'' loss on the removal score & $0.280$ & +0.022 & $0.400$ & +0.027$^{*}$ & $0.530$ & +0.033 \\
\SAVORjoint{} + ``not needed'' loss on a separate head & $0.152$ & $-$0.106$^{*}$ & $0.369$ & $-$0.004$^{*}$ & $0.466$ & $-$0.032 \\
PPO ($12$\,h limit) & $0.214$ & $-$0.044 & $0.386$ & +0.013 & $0.580$ & +0.082$^{*}$ \\
\bottomrule
\end{tabular}
\caption{\textbf{Learned baselines on \SAVORjoint{}'s data.} Every row is trained on the same three training sets as \SAVORjoint{} and uses no LLM. Item-only scores each memory alone; the classifier predicts from a memory's embedding whether it will be evidence and keeps the top $B$; behavior cloning imitates the hindsight-best removal, targeting the first tied removal or all of them; the ``not needed'' rows add a full-horizon cross-entropy to \SAVORjoint{}'s losses, on its removal score or on a separate head; PPO learns from final coverage under a $12$-hour limit. Each cell is $\Gamma$ pooled over dev plus the LOTO fold (the trajectories of Table~\ref{tab:main-results}); $\Delta$ is the paired difference from \SAVORjoint{}; $^{*}$ marks a 95\% trajectory-bootstrap interval that excludes $0$.}
\label{tab:learned-baselines}
\end{table*}

\paragraph{Every loss, alone and combined.} Ranking carries the policy, the quantile auxiliary helps
whenever ranking is present, and a full-horizon ``not needed'' label helps only on top of ranking.
\Cref{tab:loss-factorial} trains \SAVORjoint{}'s configuration with each subset of three losses:
Bradley--Terry over all removal pairs, the quantile auxiliary, and a cross-entropy on the removal
score itself that marks memories which are evidence for no question in their trajectory (a training
label only). Without Bradley--Terry, PerLTQA falls to or below random whenever the ``not needed''
loss is present. Adding the quantile auxiliary to ranking raises $\Gamma$ on all three benchmarks,
with or without the ``not needed'' loss, and adding the ``not needed'' loss to both raises it again
($0.280$, $0.400$, $0.530$). Across three seeds that gain holds on PersonaMem-v2 ($0.393\pm0.007$
vs.\ $0.373\pm0.002$), is about one standard deviation on PerLTQA ($0.552\pm0.020$ vs.\
$0.520\pm0.029$), and is absent on LoCoMo ($0.231\pm0.042$ vs.\ $0.238\pm0.037$). Placed on a separate
head instead of the removal score, the same loss lowers $\Gamma$ on all three benchmarks
(\Cref{tab:learned-baselines}), so it works by shaping the decision score, not the shared
representation.

\begin{table}[t]
\centering
\footnotesize
\setlength{\tabcolsep}{3pt}
\begin{tabular}{@{}>{\raggedright\arraybackslash}p{3.3cm}rrr@{}}
\toprule
\textbf{Ablation} & \textbf{LoCoMo} & \textbf{\makecell{Persona-\\Mem-v2}} & \textbf{PerLTQA} \\
\midrule
BT only & $0.214$ & $0.369$ & $0.372$ \\
Quantile only (median) & $0.207$ & $0.224$ & $0.594$ \\
``Not needed'' only & $0.216$ & $0.122$ & $-0.077$ \\
BT + quantile (\SAVORjoint{}) & $0.258$ & $0.373$ & $0.497$ \\
BT + ``not needed'' & $0.260$ & $0.371$ & $0.456$ \\
Quantile + ``not needed'' & $0.127$ & $0.269$ & $-0.123$ \\
BT + quantile + ``not needed'' & $0.280$ & $0.400$ & $0.530$ \\
\bottomrule
\end{tabular}
\caption{\textbf{Every loss, alone and combined.} $\Gamma$ of \SAVORjoint{}'s configuration trained with each subset of its losses: Bradley--Terry (BT) over all removal pairs, the quantile auxiliary, and the full-horizon ``not needed'' cross-entropy on the removal score; pooled over dev plus the LOTO fold (the trajectories of Table~\ref{tab:main-results}), seed $0$. Quantile only decides by its median; every other row by the removal score.}
\label{tab:loss-factorial}
\end{table}

\subsection{Joint Training and Cross-Benchmark Transfer}
\label{sec:appendix-joint}

\begin{table*}[t]
\centering
\small
\setlength{\tabcolsep}{5pt}
\begin{tabular}{llrrrrr}
\toprule
& \textbf{Policy} & \textbf{Reject} & \textbf{Oldest} & \textbf{Content} & \textbf{Better} & $J$ \\
\midrule
\multirow{5}{*}{\makecell[l]{LoCoMo\\($B{=}64$)}} & Own specialist & $91\%$ & $0\%$ & $9\%$ & $7\%$ & $0.331$ \\
 & \SAVORjoint{} & $93\%$ & $0\%$ & $7\%$ & $0\%$ & $0.244$ \\
 & \SAVORjoint{}, masked & $95\%$ & $0\%$ & $5\%$ & $0\%$ & $0.221$ \\
 & PersonaMem-v2 specialist & $100\%$ & $0\%$ & $0\%$ & $0\%$ & $0.150$ \\
 & PerLTQA specialist & $87\%$ & $1\%$ & $12\%$ & $4\%$ & $0.176$ \\
\midrule
\multirow{5}{*}{\makecell[l]{PersonaMem-v2\\($B{=}64$)}} & Own specialist & $94\%$ & $0\%$ & $6\%$ & $13\%$ & $0.689$ \\
 & \SAVORjoint{} & $92\%$ & $0\%$ & $8\%$ & $9\%$ & $0.692$ \\
 & \SAVORjoint{}, masked & $85\%$ & $0\%$ & $15\%$ & $8\%$ & $0.683$ \\
 & LoCoMo specialist & $67\%$ & $1\%$ & $32\%$ & $4\%$ & $0.570$ \\
 & PerLTQA specialist & $41\%$ & $1\%$ & $57\%$ & $3\%$ & $0.450$ \\
\midrule
\multirow{5}{*}{\makecell[l]{PerLTQA\\($B{=}32$)}} & Own specialist & $38\%$ & $11\%$ & $52\%$ & $13\%$ & $0.622$ \\
 & \SAVORjoint{} & $44\%$ & $7\%$ & $49\%$ & $7\%$ & $0.595$ \\
 & \SAVORjoint{}, masked & $60\%$ & $0\%$ & $39\%$ & $1\%$ & $0.483$ \\
 & LoCoMo specialist & $60\%$ & $2\%$ & $38\%$ & $2\%$ & $0.494$ \\
 & PersonaMem-v2 specialist & $95\%$ & $0\%$ & $5\%$ & $0\%$ & $0.291$ \\
\bottomrule
\end{tabular}
\caption{\textbf{Specialists keep their home strategy; the joint model adapts.} Each policy replayed at the paper's budget on the benchmark's evaluation trajectories: shares of decisions that reject the arrival, evict the oldest incumbent, or evict another (content); Better is the share of content evictions whose one-step hindsight value beats both positional alternatives; $J$ is final coverage. Specialists off their home benchmark are zero-shot; masked blocks attention between candidates.}
\label{tab:cross-anatomy}
\end{table*}

\SAVORjoint{} is one policy trained on the union of the three training splits with no benchmark
identifier; the per-benchmark specialists diagnose what training on a single regime teaches
(Tables~\ref{tab:transfer} and~\ref{tab:cross-anatomy}). The benchmarks
differ in size by two orders of magnitude (PersonaMem-v2 has about $50$ times LoCoMo's
training decisions), so pooling rows would let PersonaMem-v2 dominate every gradient step.
We instead draw equally many rows per benchmark in each epoch and select the checkpoint on
the unweighted mean of the three benchmarks' held-out losses. One model holds out all three
LOTO trajectories at once and is evaluated on each benchmark's dev plus LOTO trajectories.

\begin{table*}[t]
\centering
\small
\setlength{\tabcolsep}{4pt}
\begin{tabular}{llrrrcr}
\toprule
& \textbf{Benchmark} & \textbf{Specialist} & \textbf{Joint} & \textbf{Diff.} & \textbf{95\% CI} & \textbf{Best heur.} \\
\midrule
\multirow{3}{*}{Dev} & LoCoMo (3) & $0.346$ & $0.258$ & $+0.088$ & $[0.056, 0.119]$ & $0.151$ \\
& PersonaMem-v2 (151) & $0.374$ & $0.373$ & $+0.001$ & $[-0.005, 0.006]$ & $0.360$ \\
& PerLTQA (7) & $0.553$ & $0.497$ & $+0.055$ & $[0.015, 0.107]$ & $0.478$ \\
\midrule
\multirow{3}{*}{Test} & LoCoMo (2) & $0.356$ & $0.378$ & $-0.023$ & $[-0.068, 0.028]$ & $0.185$ \\
& PersonaMem-v2 (20) & $0.395$ & $0.393$ & $+0.002$ & $[-0.010, 0.013]$ & $0.377$ \\
& PerLTQA (6) & $0.627$ & $0.594$ & $+0.033$ & $[-0.010, 0.070]$ & $0.362$ \\
\bottomrule
\end{tabular}
\vspace{-2mm}
\caption{\textbf{A single jointly trained policy versus per-benchmark specialists}, $\Gamma$
pooled over dev plus the LOTO fold (Dev) or over the held-out test trajectories (Test); Diff.\
is specialist minus joint, with its paired bootstrap interval; PersonaMem-v2's test row is a seeded
random $20$ of its $200$ test trajectories.
Best heur.\ is the highest-scoring causal heuristic on that benchmark.}
\label{tab:joint}
\vspace{-2mm}
\end{table*}

On development data the joint policy matches the specialist on PersonaMem-v2 ($0.373$ vs.\ $0.374$), the benchmark
with by far the most training data, and loses on the two small benchmarks, most on LoCoMo.
On the held-out test split, evaluated once, it is not significantly different from the specialist
on any of the three, slightly ahead on LoCoMo, and it stays far above every heuristic on both splits. A single policy is
therefore competitive with per-benchmark specialists; the development-split gaps on the
small benchmarks do not replicate on test. Its held-out losses fall together for all three benchmarks during training, so
no single benchmark dominates model selection under equal weighting.

\paragraph{The joint policy adapts its strategy to each regime.}
Table~\ref{tab:policy-anatomy} sets the joint policy's decisions beside each specialist's. With
no benchmark label among its inputs, it
gatekeeps on LoCoMo and PersonaMem-v2, rejecting over $90\%$ of arrivals and admitting gold
support three times as often as it rejects it, and curates on PerLTQA, where it rejects under
half the arrivals and evicts by content in about half its decisions
(Table~\ref{tab:cross-anatomy}). Each benchmark's profile
is within a few points of its own specialist's, so the policy identifies the regime from the
stream itself. The one clear cost of sharing is on LoCoMo, where the joint policy admits
evidence less selectively (lift $3.0\times$ vs.\ $3.7\times$) and keeps a slate with less evidence
($0.46$ vs.\ $0.55$), matching its lower development-split $\Gamma$.

\subsection{Out-of-Distribution Evaluation}
\label{sec:appendix-ood}

We evaluate \SAVORjoint{}, trained on LoCoMo, PersonaMem-v2, and PerLTQA only, zero-shot on three
benchmarks it never saw, with the protocol of Table~\ref{tab:main-results}: budgets $1$ to $128$, $\Gamma$
against Random and the Oracle, and no Gemini call beyond the one-per-memory baseline. CloneMem
\citep{hu-etal-2026-clonemem} builds ten personas from non-conversational traces (diaries, posts, emails); we use all
ten trajectories, about $850$ events and $119$ questions each, with its alternative-evidence scoring.
M$^3$Exam \citep{huang2026m3exambenchmarkingmultimodalmemory} has fifteen personas ($239$ sessions,
$3{,}025$ rounds); we have two of them, as text ($32$ sessions, $373$ rounds as events, $718$ questions). DialSim \citep{kim2025dialsimdialoguesimulatorevaluating}, in the packaging of MemoryBench \citep{ai2026memorybenchbenchmarkmemorycontinual}, is
three TV-show transcripts, one stream each, with each session an event ($788$, $805$, and $2{,}347$ of
them). Its questions carry no evidence pointers, and the field that looks like one records where the
question is asked. We instead recover the evidence from the date each question names: the sessions dated
that day before the question, narrowed to those containing the answer string. We keep the questions that
leave exactly one session ($37$, $39$, and $11$ of $83$, $83$, and $84$), a selection that depends on label
resolvability alone. \Cref{tab:ood-stats} gives their statistics in the format of
Table~\ref{tab:dataset-stats}, and Table~\ref{tab:taxonomy-full} their structural metrics.

\begin{table}[t]
\centering
\footnotesize
\setlength{\tabcolsep}{3pt}
\begin{tabular}{l|rrrrr}
\toprule
\textbf{Benchmark} & \textbf{Traj.} & \textbf{Items} & \textbf{Probes} & \textbf{Evid.} & \textbf{Multi} \\
\midrule
CloneMem   & 10 & 848.9    & 118.7 & $11\%$ & $100\%$ \\
DialSim    & 3  & 1{,}313.3 & 29.0  & $2\%$  & $0\%$ \\
M$^3$Exam  & 2  & 186.5    & 359.0 & $64\%$ & $39\%$ \\
\bottomrule
\end{tabular}
\vspace{-2.5mm}
\caption{
\textbf{Out-of-distribution benchmark statistics}, as in Table~\ref{tab:dataset-stats}. Every
trajectory is used for evaluation only. Per-trajectory averages: Items (stream length), Probes
(resolvable), Evid.\ (share of memories that support some probe, counting every alternative
CloneMem trace). Multi: share of all resolvable probes that need several memories; every
CloneMem probe needs one trace from each of several evidence units.
}
\label{tab:ood-stats}
\vspace{-2mm}
\end{table}

\begin{table}[t]
\centering
\footnotesize
\setlength{\tabcolsep}{3pt}
\resizebox{\columnwidth}{!}{\begin{tabular}{lrrrrrr}
\toprule
\textbf{Benchmark} & \textbf{Traj.} & \textbf{FIFO} & \textbf{LIFO} & \textbf{MMR} & \textbf{\makecell{Gemini\\3.8 Flash}} & \textbf{\makecell{\SAVOR\\Joint}} \\
\midrule
CloneMem & $10$ & \cellcolor[rgb]{0.996,0.989,0.990}$-$0.012 & \cellcolor[rgb]{0.896,0.928,0.961}0.124 & \cellcolor[rgb]{0.984,0.989,0.994}0.019 & \cellcolor[rgb]{0.884,0.920,0.957}0.137 & \cellcolor[rgb]{0.891,0.925,0.959}\textbf{0.129} \\
DialSim & $3$ & \cellcolor[rgb]{0.980,0.939,0.944}$-$0.070 & \cellcolor[rgb]{0.743,0.823,0.904}\textbf{0.304} & \cellcolor[rgb]{0.920,0.945,0.970}0.094 & \cellcolor[rgb]{0.904,0.934,0.964}0.113 & \cellcolor[rgb]{0.805,0.866,0.927}0.231 \\
M$^3$Exam & $2$ & \cellcolor[rgb]{0.863,0.906,0.949}\textbf{0.162} & \cellcolor[rgb]{0.995,0.983,0.985}$-$0.019 & \cellcolor[rgb]{0.986,0.959,0.963}$-$0.046 & \cellcolor[rgb]{0.969,0.907,0.915}$-$0.106 & \cellcolor[rgb]{0.995,0.984,0.986}$-$0.018 \\
\bottomrule
\end{tabular}}
\caption{\textbf{Zero-shot transfer to three benchmarks \SAVORjoint{} never saw.} Pooled $\Gamma$ ($0=$ Random, $1=$ Oracle) over each benchmark's trajectories; shading and bold follow Table~\ref{tab:main-results} (bold: best causal policy). MMR uses EmbeddingGemma embeddings. Gemini 3.8 Flash judges each memory once and is run at its lowest thinking level, an uncontrolled zero-shot reference. At the model's default thinking level Flash scores $-0.136$ pooled on M$^3$Exam (the same two trajectories). DialSim's evidence sessions are recovered from the date each question names ($37$, $39$, and $11$ resolvable questions on the three shows, one stream each); CloneMem's $\Gamma$ is normalized by an oracle that counts every alternative evidence trace as required, so every policy's $\Gamma$ reads somewhat high.}
\label{tab:ood}
\end{table}

\begin{figure*}[t]
\centering
\includegraphics[width=\textwidth]{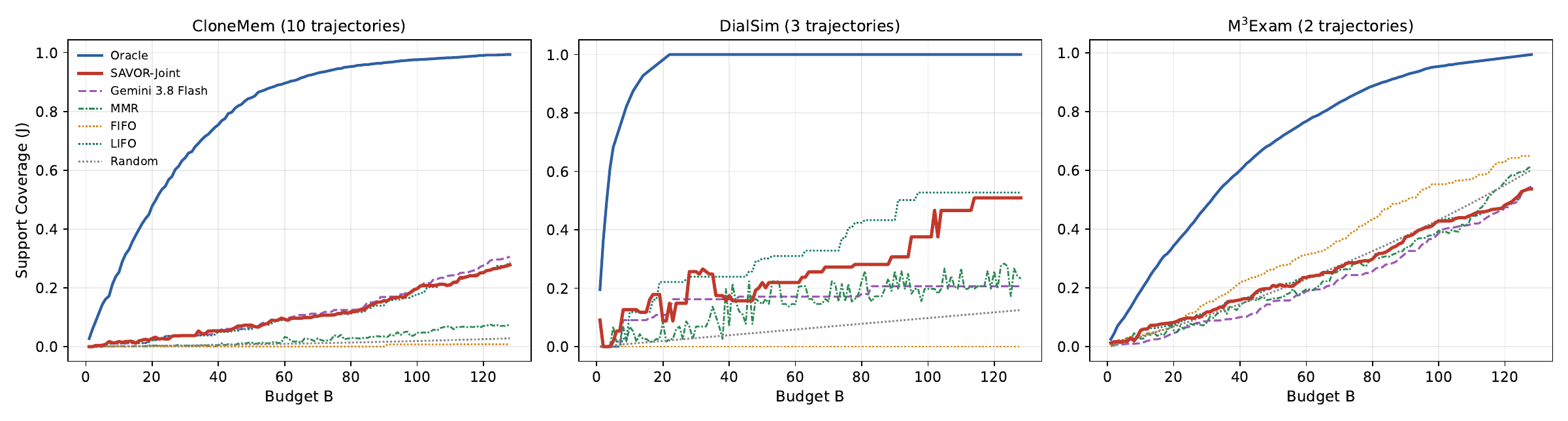}
\vspace{-6mm}
\caption{\textbf{Coverage vs.\ budget on the three out-of-distribution benchmarks}, averaged over each
benchmark's trajectories. \SAVORjoint{}'s curve nearly coincides with LIFO's on CloneMem and M$^3$Exam, and
FIFO leads on M$^3$Exam. Gemini 3.8 Flash runs at its lowest thinking level; MMR uses EmbeddingGemma
embeddings.}
\label{fig:ood-curves}
\end{figure*}

No heuristic wins everywhere (\Cref{fig:ood-curves}): LIFO is best on CloneMem and DialSim, FIFO on
M$^3$Exam, and MMR on one DialSim show (Big Bang, $0.302$ against $0.210$ for \SAVORjoint{}). \SAVORjoint{}'s coverage at $B{=}64$
equals LIFO's on all ten CloneMem trajectories and both M$^3$Exam trajectories, so out of distribution it
behaves largely as a keep-the-earliest rule. That suffices on CloneMem, where it is above FIFO ($+0.141$,
$95\%$ interval $[+0.050,+0.250]$, ahead on $10$ of $10$ trajectories) and MMR ($+0.110$,
$[+0.032,+0.203]$, $7$ of $10$) and level with LIFO ($+0.006$, $[+0.002,+0.010]$, $9$ of $10$, a gap under
a twentieth of its $\Gamma$); four of the ten trajectories sit near the random floor for every policy
($|\Gamma|<0.03$), and two carry most of the pooled value. On DialSim it is above FIFO and MMR pooled but
below LIFO on every show ($0.231$ against $0.304$). On M$^3$Exam, where recency wins ($\Gamma=0.162$), it
does not adapt: it scores $-0.018$ and trails FIFO by $0.18$.

Gemini 3.8 Flash judges each memory once, and thinking cannot be turned off for this model; we use its
lowest setting, which costs $57\%$ less per call than the default. On M$^3$Exam, where both settings ran,
the two agree on $87$--$88\%$ of keep or discard calls and score alike ($\Gamma=-0.136$ at the default
against $-0.106$ at the lowest level, pooled). Flash trails \SAVORjoint{} on DialSim ($0.113$ against
$0.231$; it is ahead on The Office, $0.240$ against $0.231$) and on M$^3$Exam ($-0.106$ against $-0.018$),
and matches it on CloneMem ($0.137$ against $0.129$; $-0.008$, $[-0.017,-0.001]$, with \SAVORjoint{}
ahead on $3$ of $10$ trajectories). CloneMem's $\Gamma$ is normalized by an oracle that counts every
alternative evidence trace as required, which raises every policy's value alike and leaves these
comparisons unchanged. Each benchmark has few trajectories (three and two for the last two), so we report
pooled values and read the table as a sanity check on transfer, not a ranking.

\subsection{Label Horizon}
\label{sec:appendix-label-horizon}

The training label scores the slate left by a removal as if it stayed fixed for the rest of the
stream (\Cref{sec:hindsight}). Under all-support coverage, a probe whose support has only partly
arrived therefore scores $0$ under every action, so the label cannot credit keeping its early
pieces although the current decision can still lose them. We count this blind spot at every
training decision (slate full, $t\ge B$) from the data alone: among unresolved probes with at
least one support item already in the stream, the share still missing some support
(\Cref{tab:label-blind-spot}). It is concentrated on LoCoMo, where it falls from $29\%$ in the first
quarter of the stream to $3\%$ in the last. It is nearly absent on PersonaMem-v2, whose short
streams ($76$--$167$ items at $B{=}64$) leave few decisions before its evidence has arrived,
and absent on PerLTQA, where every probe needs a single item.
We also compare the label with exact full-horizon values on LoCoMo \texttt{conv-30} ($B{=}64$),
continuing each of the $65$ removals to the end of the stream with \SAVORjoint{}, at the four
learner states that stratified sampling across label margins yields. Rank agreement between the two
value vectors is Spearman $0.49$ at position $216$ and $0.78$--$0.97$ at positions $274$--$291$ of
$369$, as expected for an estimate that is exact only at the end. The label's top action loses
nothing at two states and at most $0.049$ of full-horizon coverage at the others (four of the
trajectory's $81$ probes, at position $216$); with the specialist as the continuation policy, the
same audit on seven states finds a loss of at most $0.012$. Exact values take $76$--$147$\,s per
state, against $0.12$\,s for the label. At these states the label values of all $65$ removals
average $0.37$--$0.41$ but span only $0.04$--$0.05$, three to four of the trajectory's $81$ probes:
removals differ by little relative to their shared level.

\paragraph{Soft versus hard labels.} Hard labels compare the mean value of a decision's sampled
futures, which approximates the one-step value against every unresolved probe; soft labels keep
the futures and weight each pair by their agreement. Over a sample of about $1{,}500$ training
decisions per benchmark, the soft weight of a pair rises with the gap between its two mean values
(Spearman $0.89$ on LoCoMo, $0.93$ on PerLTQA, $0.75$ on PersonaMem-v2), so it acts as a
gap-scaled margin. Those gaps differ by benchmark: the median spread of mean values across a
decision's removals is $11.4$ probes on PerLTQA but $4.4$ on LoCoMo and $1.3$ on PersonaMem-v2,
and among pairs that hard labels order strictly, the soft weight keeps on average $0.58$, $0.46$,
and $0.52$ of the hard-label signal.

\begin{table}[t]
\centering
\footnotesize
\setlength{\tabcolsep}{2pt}
\begin{tabular}{lrrrrrrr}
\toprule
& & & & \multicolumn{4}{c}{\textbf{By stream quartile}} \\
\cmidrule(lr){5-8}
\textbf{Benchmark} & \textbf{Dec.} & \textbf{All} & \textbf{Multi} & \textbf{1st} & \textbf{2nd} & \textbf{3rd} & \textbf{4th} \\
\midrule
LoCoMo & $3{,}112$ & $10.6$ & $38.5$ & $28.8$ & $19.8$ & $11.0$ & $3.0$ \\
PersonaMem-v2 & $33{,}277$ & $0.4$ & $0.7$ & --- & $0.7$ & $0.7$ & $0.1$ \\
PerLTQA & $710$ & $0.0$ & $0.0$ & --- & $0.0$ & $0.0$ & $0.0$ \\
\bottomrule
\end{tabular}
\vspace{-2mm}
\caption{\textbf{Where the one-step label is blind.} Share (\%) of unresolved probes with some
support already arrived that still miss part of it, pooled over every training decision
(Dec.) at the training budgets ($B{=}64$ for LoCoMo and PersonaMem-v2, $32$ for PerLTQA); Multi
restricts to probes needing several items. Quartiles split each stream by position; --- marks
quartiles that end before the slate first fills.}
\label{tab:label-blind-spot}
\vspace{-2mm}
\end{table}

\paragraph{Cross-benchmark validation.}
We extend the full-horizon analysis to 22
additional decision states across six trajectories
spanning all three benchmarks.
For each candidate removal, we continue the
trajectory to completion and evaluate final
support coverage.
The action preferred by one-step hindsight
incurs a maximum coverage loss of 0.032 relative
to the full-horizon optimum across these states,
with mean loss below 0.016.
Spearman rank correlations between one-step
and full-horizon values range from 0.68 to 0.96.
The discrepancy arises when only part of a
question's required evidence has arrived,
preventing one-step hindsight from assigning
credit to an incomplete support set.
Such states account for 10.6\%, 0.4\%, and
0\% of decisions on LoCoMo, PersonaMem-v2,
and PerLTQA, respectively
(Table~\ref{tab:label-blind-spot}).

\subsection{Sampling Instead of Greedy Execution}
\label{sec:appendix-stochastic-rollout}

\SAVORjoint{} commits to a one-step greedy argmax, which is myopic for a supermodular objective:
a partially assembled support set scores no better than unrelated memories until its last piece
arrives. Replacing the argmax with a softmax sample over the same scores ($T\to0$ recovers greedy;
ten repetitions per cell on \texttt{conv-30}) hurts more as temperature rises, and even $T{=}0.5$
hurts at $B{=}16$ and $32$, but the best of ten $T{=}0.5$ draws beats greedy at every budget tested
(Table~\ref{tab:stochastic-rollout}). On all three LoCoMo trajectories at
$B\in\{16,32,64,96,128\}$, the mean $T{=}0.5$ sample gains $+0.023$ over greedy (better in $13$ of
$15$ cells), the hindsight-chosen best $+0.055$ (all $15$), and the sample the policy itself rates
highest by summed margins $+0.018$ (better in $9$, tied in $1$, worse in $5$). Normalized as in
$\Gamma$ over the same five budgets, greedy execution scores $0.262$ ($0.258$ over all budgets), the
mean sample $0.304$, the policy-selected sample $0.292$, and the hindsight-chosen best $0.362$.
Search has headroom, and the policy's own scores recover about a third of it; the rest needs a
better selector.

\subsection{Sensitivity to Partial-Credit Coverage}
\label{app:partial_credit}
Our primary coverage objective requires all
supporting memories for a question to survive.
To assess sensitivity to this assumption, we
consider a partial-credit alternative:
\begin{equation}
J_{\mathrm{partial}}(S)
=
\frac{1}{|\mathcal{Q}|}
\sum_{q\in\mathcal{Q}}
\frac{|E(q)\cap S|}{|E(q)|}.
\end{equation}
The two objectives coincide for single-memory
questions. Multi-memory questions constitute
26\% of LoCoMo, 52\% of PersonaMem-v2, and
0\% of PerLTQA.
We recompute $\Gamma$ under partial credit
and find that \SAVOR{} retains its advantage
over every fixed heuristic across all three
benchmarks on both development and test splits.
On LoCoMo, \SAVOR{} variants achieve
$\Gamma=0.28$--$0.36$, compared with 0.19
for MMR. On PersonaMem-v2, they achieve
0.26--0.27, compared with 0.22 for LIFO.
PerLTQA is unchanged by construction.
Thus, the advantage of learned retention
persists when incomplete evidence receives
proportional credit.

\subsection{Comparison with Learned Eviction}
\label{app:lre}

We reimplement LRE
\citep{lia2026learningforgetlonghorizonagent}
and evaluate it under the same memory budgets
and test splits as \SAVOR{}.
We consider both training exclusively on
LoCoMo and joint training across all three
benchmarks.
\begin{table}[h]
\centering
\small
\setlength{\tabcolsep}{3pt}
\begin{tabular}{lccc}
\toprule
Policy & LoCoMo & PersonaMem-v2 & PerLTQA \\
\midrule
LRE-LoCoMo & \textbf{0.447} & $-0.043$ & 0.081 \\
LRE-Joint  & 0.327 & 0.281 & 0.163 \\
\SAVOR{}-Joint & 0.378 & \textbf{0.393}
& \textbf{0.594} \\
\bottomrule
\end{tabular}
\caption{Test $\Gamma$ for learned eviction
policies under matched evaluation budgets.
Bold indicates the highest score per benchmark.}
\label{tab:lre_comparison}
\end{table}
LoCoMo-specific LRE outperforms \SAVOR{}-Joint
on LoCoMo, consistent with the effectiveness
of individual relevance prediction in sparse
evidence streams.
However, its performance declines substantially
on PersonaMem-v2 and PerLTQA.
Under joint training, \SAVOR{} exceeds LRE by
0.051, 0.112, and 0.431 in $\Gamma$,
respectively.
These results suggest that slate-conditioned
selection is particularly beneficial when
retention regimes vary across streams.

\begin{table}[t]
\centering
\small
\begin{tabular}{lrrrrr}
\toprule
\textbf{$B$} & \textbf{Greedy} & \textbf{$T{=}0.5$} & \textbf{$T{=}1.0$} & \textbf{$T{=}2.0$} & \makecell{\textbf{Best}\\\textbf{of 10}} \\
\midrule
16  & 0.123 & $-$0.009 & $-$0.044 & $-$0.060 & 0.136 \\
32  & 0.247 & $-$0.033 & $-$0.060 & $-$0.093 & 0.259 \\
64  & 0.370 & $+$0.028 & $+$0.007 & $-$0.040 & 0.494 \\
96  & 0.580 & $+$0.017 & $-$0.011 & $-$0.099 & 0.642 \\
128 & 0.679 & $+$0.001 & $-$0.032 & $-$0.132 & 0.704 \\
\bottomrule
\end{tabular}
\caption{\textbf{\SAVORjoint{}'s coverage $J$ under sampled vs.\ greedy rollout}, LoCoMo
\texttt{conv-30}. Columns 3--5 are the sampled mean's difference from the greedy column at that
budget; Best of 10 is the best single draw among the ten repetitions at $T{=}0.5$.}
\label{tab:stochastic-rollout}
\end{table}

\subsection{Training Stability and Trajectory Sensitivity}
\label{app:seed_stability}

We repeat joint training with two additional
random seeds while holding the training data,
architecture, and evaluation protocol fixed.
Every seed outperforms every fixed heuristic
on all three benchmarks
(Table~\ref{tab:seed_stability}).
Performance varies most on LoCoMo, whereas
PersonaMem-v2 and PerLTQA exhibit substantially
lower variation across seeds.

\begin{table}[t]
\centering
\small
\setlength{\tabcolsep}{3pt}
\begin{tabular}{lccc}
\toprule
Seed & LoCoMo & PersonaMem-v2 & PerLTQA \\
\midrule
0 & 0.378 & 0.393 & 0.594 \\
1 & 0.269 & 0.394 & 0.598 \\
2 & 0.339 & 0.391 & 0.595 \\
\midrule
Mean & 0.329 & 0.393 & 0.596 \\
Std. dev. & 0.055 & 0.002 & 0.002 \\
\midrule
Best heuristic & 0.185 & 0.377 & 0.362 \\
\bottomrule
\end{tabular}
\caption{Test $\Gamma$ across three independent
training seeds. Standard deviations are computed
across seeds using the sample estimator.}
\label{tab:seed_stability}
\end{table}

\paragraph{Full-trajectory evaluation.}
We additionally evaluate all 200 PersonaMem-v2
test trajectories.
For seeds 1 and 2, \SAVOR{}-Joint exceeds LIFO
by 0.015 $[0.012,0.019]$ and
0.016 $[0.011,0.021]$, respectively,
outperforming LIFO on 140 of 200 trajectories
for each seed.
On LoCoMo, \SAVOR{} outperforms every fixed
heuristic on all five test conversations.

\subsection{Retention under Variable-Length Budgets}
\label{app:token_budget}

Our primary formulation assigns equal cost to
each memory. In practice, memories differ in
length, and retaining the same number of items
can induce different context costs.
Under item-count budgets, \SAVOR{}-Joint retains
approximately 20\% more words than MMR on
LoCoMo and fewer words than FIFO on the other
two benchmarks.
We therefore evaluate a length-aware extension
that introduces a removal bias proportional to
$\lambda\log |x|$, where $|x|$ denotes the
number of words in the candidate memory.
We compare a fixed coefficient $\lambda=10$
with an adaptive coefficient determined by
the running dispersion of observed memory
lengths, using no future information.

\begin{table}[t]
\centering
\small
\setlength{\tabcolsep}{3pt}
\begin{tabular}{lccc}
\toprule
Policy & LoCoMo & PersonaMem-v2 & PerLTQA \\
\midrule
MMR & 0.17 & $-0.02$ & 0.24 \\
LIFO & 0.06 & 0.51 & 0.67 \\
FIFO & 0.03 & $-0.01$ & $-0.32$ \\
\midrule
\SAVOR{}-Joint & \textbf{0.27} & 0.52 & 0.22 \\
$+$ fixed $\lambda$ & 0.14 & \textbf{0.55}
& \textbf{0.71} \\
$+$ adaptive $\lambda$ & \textbf{0.27} & 0.52
& \textbf{0.71} \\
\bottomrule
\end{tabular}
\caption{Performance under variable-length
memory budgets. Adaptive length conditioning
preserves performance on LoCoMo and
PersonaMem-v2 while improving PerLTQA.}
\label{tab:length_budget}
\end{table}
The preferred strength of length conditioning
varies across benchmarks.
A fixed coefficient improves PerLTQA but
degrades LoCoMo performance.
Adaptive conditioning recovers the PerLTQA
gain without reducing performance on the
other two benchmarks.

\section{Technical Details}
\label{sec:appendix-technical-details}

\subsection{Proofs of the Supermodularity and Competitiveness Claims}
\label{sec:appendix-proofs}

\noindent\textbf{Coverage is monotone supermodular.} This is a classical fact: each
$\mathrm{Cov}(q;\cdot)$ is a unanimity game, and nonnegative combinations of unanimity games are
convex games \citep{Shapley1971}. We include a short proof for completeness. By
\Cref{eq:coverage}, coverage
$U(S;\mathcal P)$ averages the indicators $\mathrm{Cov}(q;S)=\mathbf{1}[E(q)\subseteq S]$ over a
trajectory's probes. For any $S$ and distinct $u,v\notin S$, consider one probe's second
difference
\[\begin{aligned}&\mathrm{Cov}(q;S{+}u{+}v)-\mathrm{Cov}(q;S{+}u)\\&\quad-\mathrm{Cov}(q;S{+}v)+\mathrm{Cov}(q;S).\end{aligned}\]
With $R=E(q)\setminus S$ the evidence $S$ still lacks: if $R=\emptyset$ all four terms are $1$;
if $R=\{u\}$ or $R=\{v\}$ the terms are $1,1,0,0$ or $1,0,1,0$; if $R=\{u,v\}$ they are
$1,0,0,0$; and otherwise all four are $0$. The second difference is therefore $1$ exactly when
$R=\{u,v\}$ and $0$ otherwise, never negative. This pairwise condition gives supermodularity:
adding the elements of $T\setminus S$ one at a time shows that $u$'s marginal gain at any
$T\supseteq S$ is at least its gain at $S$. Averaging over probes preserves it, so $U(\cdot;\mathcal P)$ is supermodular; it is monotone because
$S\subseteq S'$ and $E(q)\subseteq S$ imply $E(q)\subseteq S'$. The argument uses only the
all-or-nothing definition, so it holds on every trajectory by construction. It requires every
probe to need all of its evidence: a probe that accepts either of two memories contributes a
negative second difference. No probe in our three benchmarks has such alternatives. A probe
with a single evidence item never has $R=\{u,v\}$, so it contributes zero, which is why PerLTQA,
whose probes each need one item, has zero interaction mass (Table~\ref{tab:taxonomy-full}).

\smallskip
\noindent\textbf{No online policy is worst-case competitive.} This result does not depend on
supermodularity; it follows from future demand being unobserved. Let $S^*$ denote the optimal
fixed slate chosen with the probes in hand. A deterministic policy's final slate $S_\pi$
(at most $B$ items) is a fixed function of the stream, since the policy never observes probes.
On any stream longer than $B$, an adversary who chooses the probes after the stream can pose
one probe whose single evidence item lies outside $S_\pi$: the policy covers nothing, while
$S^*$ keeps that item and covers everything, so the ratio is $0$.

Randomization does not help in the worst case. On a stream of $2B$ items, pose one probe that
needs a particular set $T$ of $B$ items, with $T$ drawn uniformly from the $\binom{2B}{B}$
possibilities. Any policy retains at most $B$ items, so each realization of its final slate
contains at most one such $T$, and the probabilities $\Pr[T\subseteq S_\pi]$ over all $T$ sum
to at most $1$. Some $T$ is therefore covered with probability at most $1/\binom{2B}{B}$, which
falls exponentially in $B$, while $S^*$ covers it with certainty. No online policy,
deterministic or randomized, has a competitive ratio bounded away from $0$; only
distributional structure in real demand is left to exploit.

\subsection{Scenario Construction for the Hindsight Labels}
\label{sec:appendix-scenario-labels}

\begin{figure*}[t]
\centering
\begin{minipage}[b]{0.47\textwidth}
\centering
\includegraphics[width=\linewidth, trim={0.12in 0.35in 8.70in 0.08in}, clip]{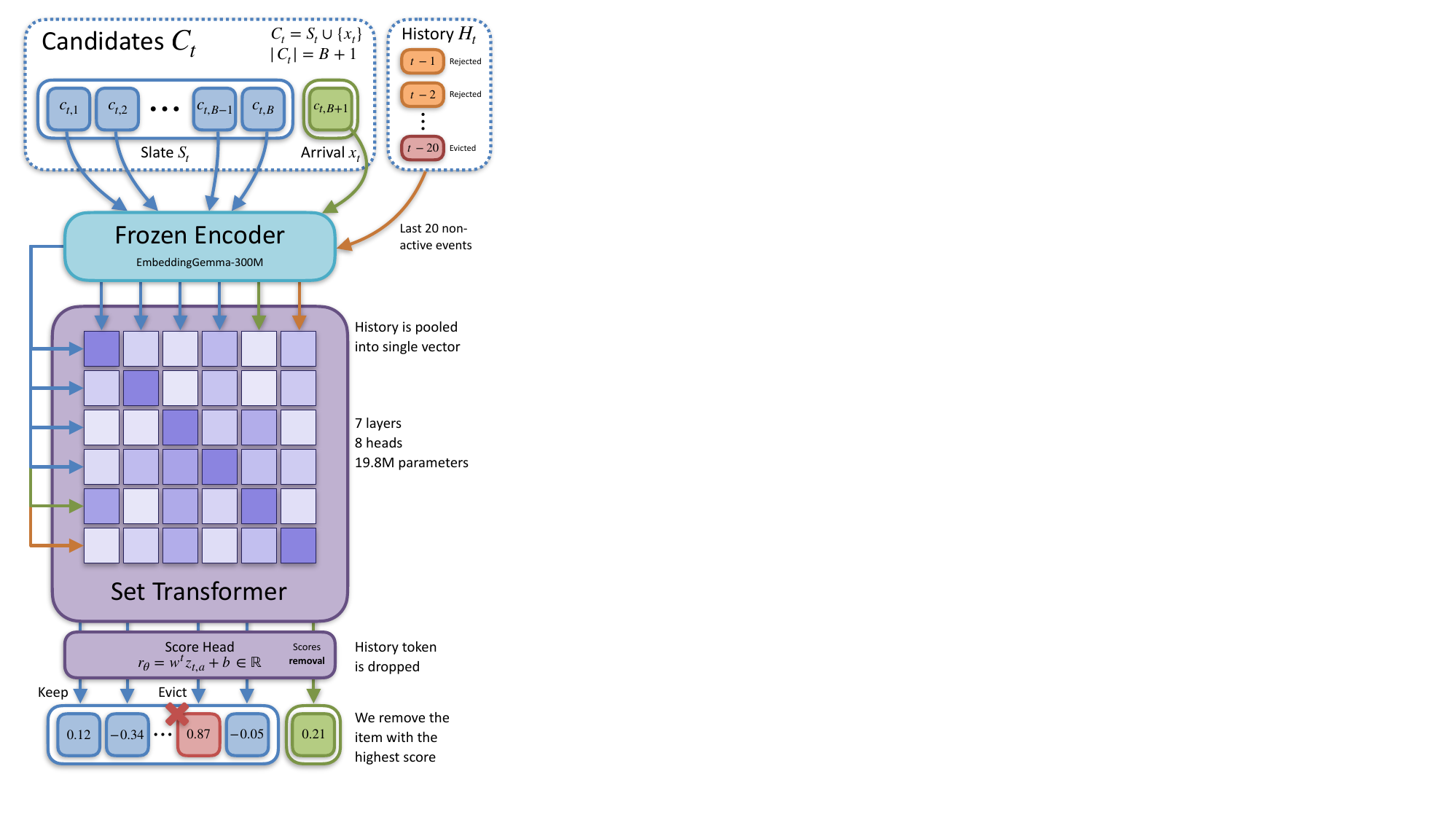}
\end{minipage}\hfill
\begin{minipage}[b]{0.47\textwidth}
\centering
\includegraphics[width=\linewidth, trim={0.02in 2.50in 10.15in 0.10in}, clip]{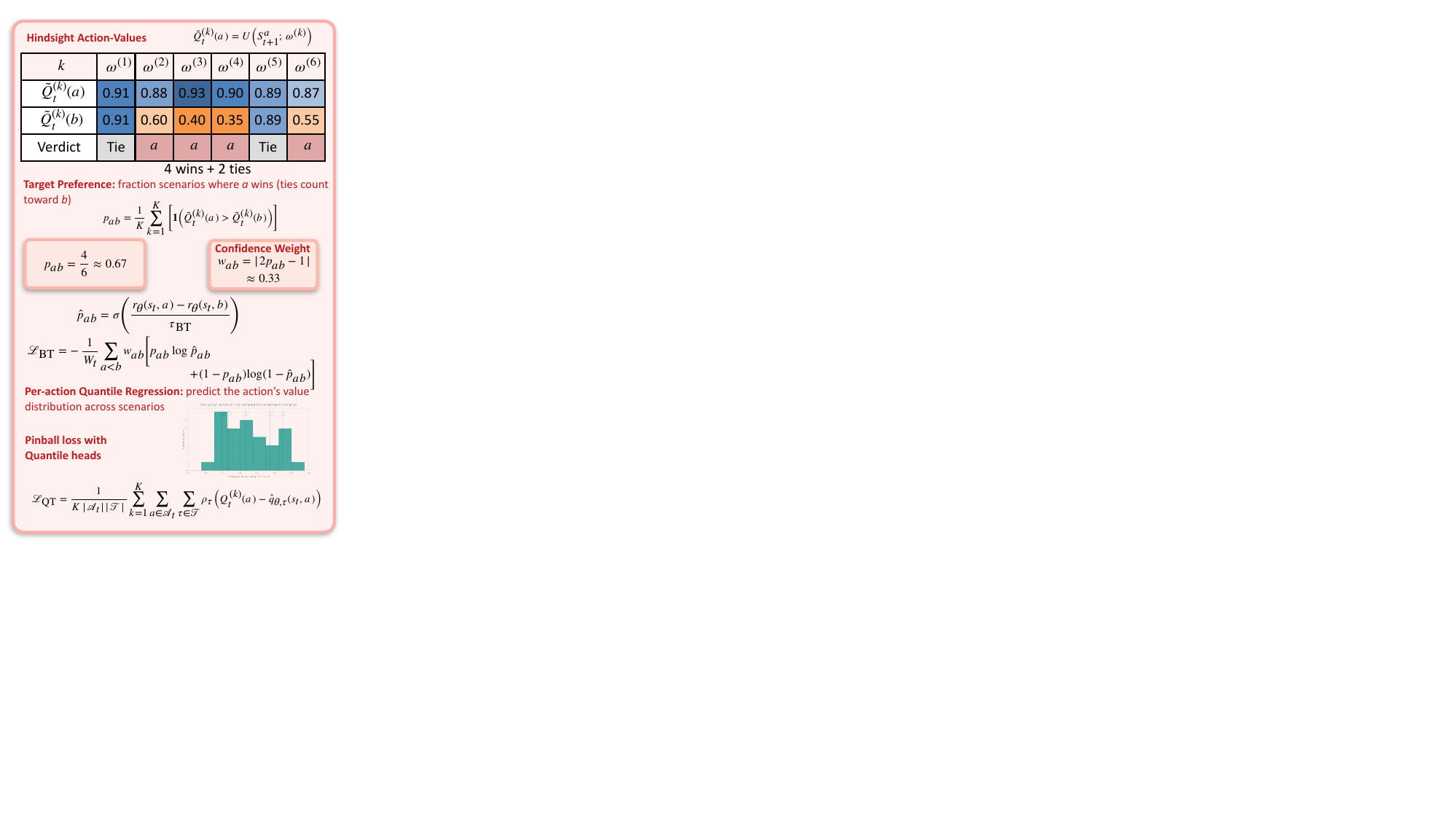}
\end{minipage}
\par\vspace{1mm}
\begin{minipage}[t]{0.47\textwidth}
\caption{
        \textbf{\SAVOR{} inference-time architecture.}
        The current slate $S_t$ and arrival $x_t$ form $B+1$ candidate
        removals. Candidate memories and recent causal retention history are
        encoded with a frozen EmbeddingGemma encoder and jointly processed by
        a set-conditioned transformer. A shared score head assigns one removal
        score $r_\theta(s_t,a)$ to each candidate; \SAVOR{} greedily removes the
        highest-scoring candidate. Future tasks and hindsight labels are not
        available at inference time.
    }
\label{fig:savor-architecture}
\end{minipage}\hfill
\begin{minipage}[t]{0.47\textwidth}
\caption{
        \textbf{Hindsight supervision for \SAVOR{}.}
        At a fixed training state, every potential removal is evaluated under the
        same sampled future-demand scenarios, producing hindsight proxies
        $\widetilde Q_t^{(k)}(a)$. Comparing actions within each scenario yields the
        Bradley--Terry preference target $p_{ab}$ and confidence weight
        $w_{ab}$; reading one action across scenarios gives the empirical
        downstream-value distribution used by the quantile auxiliary.
        The figure shows $K=6$ scenarios for illustration; training uses
        $K=32$. All future-demand information is used only to construct
        training targets.
    }
\label{fig:savor-training}
\end{minipage}
\vspace{-5mm}
\end{figure*}

\Cref{sec:hindsight} uses two different ``reference'' mechanisms that are easy to
conflate; we separate them here. First, a \emph{reference walk} $\pi_{\mathrm{ref}}$
decides which states $s_t$ are visited for mining at all: replaying a trajectory
forward, at every arrival it enumerates the real $B+1$ candidates and advances to
whichever one has the highest hindsight coverage value. $\pi_{\mathrm{ref}}$
therefore determines the \emph{sequence of decision points} that become training
examples; it plays no role in valuing any single action once a decision point is chosen.

Second, at one such visited state $s_t$, every candidate action $a\in\mathcal A_t$
receives $K=32$ scenario-conditioned labels $\widetilde Q_t^{(1)}(a),\ldots,\widetilde Q_t^{(K)}(a)$,
the hindsight proxies of \Cref{sec:hindsight}. A
scenario is \emph{not} a rollout of any policy. Let
$\mathcal Q_t=\{q : \mathrm{reveal}(q)>t\}$, where $\mathrm{reveal}(q)$ is the stream position
at which probe $q$ becomes available, be the probes not yet revealed as of position $t$ --- the trajectory's still-unresolved future demand. Scenario $k$ draws a
size-$|\mathcal Q_t|$ bootstrap resample \emph{with replacement} from $\mathcal Q_t$,
\[
\omega_t^{(k)}=\{q_1^{(k)},\ldots,q^{(k)}_{|\mathcal Q_t|}\},\quad
q_i^{(k)}\sim\mathrm{Unif}(\mathcal Q_t),
\]
drawn once per $(t,k)$ and reused for \emph{every} candidate $a\in\mathcal A_t$: this
common-random-numbers coupling is what makes $\widetilde Q_t^{(k)}(a)-\widetilde Q_t^{(k)}(b)$ a meaningful
within-scenario comparison rather than noise from two independent resamples. $\widetilde Q_t^{(k)}(a)$
is then the all-support coverage (\Cref{sec:problem}) of $a$'s
successor slate against $\omega_t^{(k)}$, \emph{holding that slate fixed for the
remainder of the trajectory} --- no further removals are simulated. This last assumption
is what makes the label one-step: the horizon is one decision,
not a truncated multi-step rollout, and it is what makes $K{=}32$ labels per decision
point affordable at the scale \Cref{sec:appendix-splits} reports;
\Cref{sec:appendix-label-horizon} compares it with exact full-horizon values.

For fixed $(s_t,a)$, the $K$ values form the distribution that both losses use
(\Cref{sec:hindsight}):
\[
\widehat\nu_{t,a}=\frac{1}{K}\sum_{k=1}^{K}\delta_{\widetilde Q_t^{(k)}(a)},
\]
where $\delta_x$ is a point mass at $x$. It is the empirical distribution of downstream
utility induced by resampling which future probes get asked --- not a Bayesian posterior
and not model uncertainty. The pairwise target $p_{ab}$ (\Cref{eq:scenario_preference})
keeps only how often $\widehat\nu_{t,a}$ beats $\widehat\nu_{t,b}$ pointwise across the
$K$ shared scenarios and discards their spread; the quantile auxiliary instead asks the
model to predict quantiles of $\widehat\nu_{t,a}$ itself, keeping what the pairwise
target discards.

\paragraph{Intuition and a worked example.} The construction above answers one
question repeatedly: \emph{if only some subset of the still-open probes ends
up being asked, which removal leaves better evidence behind?} Because the
true future is unknown at decision time, we do not commit to a single guess
about which probes will fire --- we draw many plausible guesses and let their
agreement or disagreement shape the training signal. Two design choices
follow directly from this framing. First, resampling is done \emph{with
replacement}: a probe that recurs many times within a scenario stands in for
a task that is more likely, or more consequential, to actually occur, so its
coverage is checked repeatedly rather than once. Second, every candidate
action is scored against the \emph{same} draw $\omega_t^{(k)}$ within a given
scenario, not an independently resampled one --- otherwise a difference in
$\widetilde Q_t^{(k)}(a)-\widetilde Q_t^{(k)}(b)$ could reflect two unrelated coin flips landing
differently rather than a genuine consequence of removing $a$ instead of $b$.

\Cref{fig:savor-training} works through the construction on a stylized example with
$K{=}6$ scenarios (training uses $K{=}32$) and $|\mathcal Q_t|=81$ unresolved probes. Action
$a$ evicts a filler item; action $b$ evicts the item that is the sole support for one
probe $q^\star$. A size-$81$ bootstrap draw from $\mathcal Q_t$ contains zero, one, or
several copies of $q^\star$ by chance; suppose the six draws contain it $0,1,1,2,0,1$
times. Action $a$'s successor slate still covers $q^\star$, so its coverage stays high in
every scenario; action $b$'s cannot answer $q^\star$, so its coverage drops wherever
$q^\star$ was drawn:
\[
\setlength{\arraycolsep}{4pt}
\begin{array}{c|cccccc}
 & \omega^{(1)} & \omega^{(2)} & \omega^{(3)} & \omega^{(4)} & \omega^{(5)} & \omega^{(6)} \\
\hline
\widetilde Q_t^{(k)}(a) & 0.91 & 0.88 & 0.93 & 0.90 & 0.89 & 0.87 \\
\widetilde Q_t^{(k)}(b) & 0.91 & 0.60 & 0.40 & 0.35 & 0.89 & 0.55 \\
\hline
a \text{ vs } b & \text{tie} & a & a & a & \text{tie} & a
\end{array}
\]
Scenarios $1$ and $5$ (no copy of $q^\star$ drawn) leave the actions tied. Pooling via
\Cref{eq:scenario_preference} with $a$ listed before $b$, the four wins give
\[
\begin{gathered}
p_{ab}=\tfrac{4}{6}\approx0.67,\\
w_{ab}=|2p_{ab}-1|\approx0.33,
\end{gathered}
\]
and the two ties count toward $b$; listed the other way, the same pair gives $p_{ba}=0$ at
full weight. Under either order the target ranks $a$ above $b$. A decision where the actions trade wins evenly
pools toward $p_{ab}\approx0.5$ and adds little to \Cref{eq:bt_loss}; the loss
focuses on pairs with consistent scenario outcomes.

The quantile auxiliary (\Cref{eq:quantile_loss}) is fit to the same six values per action:
$\widetilde Q_t^{(k)}(a)$ is tightly clustered ($0.87$--$0.93$), while $\widetilde Q_t^{(k)}(b)$ ranges from $0.35$ to
$0.91$. A model trained only on the pairwise loss would learn that $a\succ b$ without
representing \emph{how much} outcomes vary under $b$; the quantile head reproduces that
spread, which \Cref{eq:scenario_preference} discards once it pools $K$ values into $p_{ab}$.

\begin{figure*}[t]
\centering
\includegraphics[width=\textwidth]{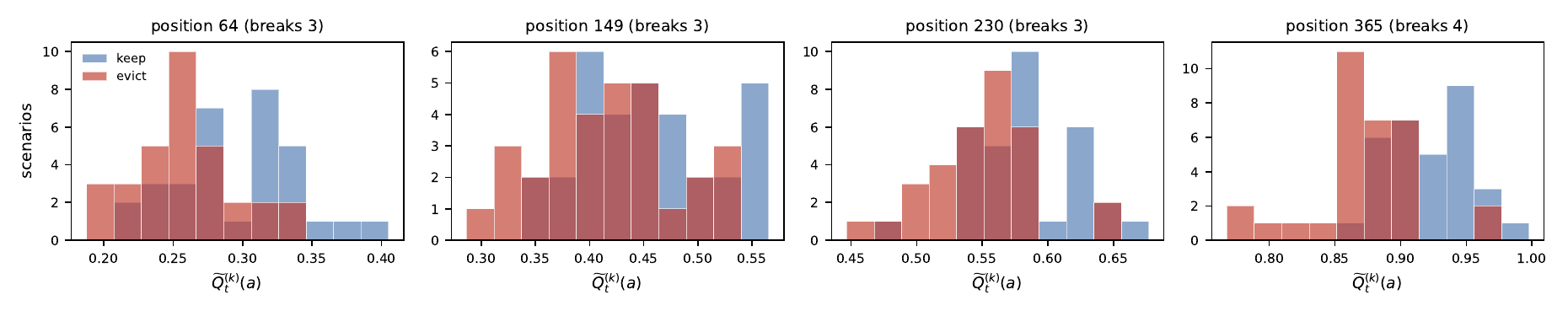}
\vspace{-8mm}
\caption{The same critical item's $\widetilde Q_t^{(k)}$ distribution (evict vs.\ keep) at four decision
points spread across LoCoMo \texttt{conv-30}. Evicting it lowers mean coverage by
$0.03$--$0.05$ at every point sampled, while overall achievable coverage rises from about $0.3$
to $0.9$.}
\label{fig:qk-histogram-grid}
\vspace{-3mm}
\end{figure*}

\paragraph{A qualitative example: one fact, many probes.} \Cref{fig:qk-histogram-main}'s
critical item is \texttt{D1:2} in LoCoMo \texttt{conv-30}, the second stream event overall:
\textit{``Jon: Hey Gina! Good to see you too. Lost my job as a banker yesterday, so I'm gonna
take a shot at starting my own business.''} By position $365$ this single sentence is
required by four of the trajectory's $81$ still-unresolved probes, and is the only support
for the first of them --- \textit{when Jon
lost his job}, \textit{why he started his dance studio}, \textit{how long it took to open},
and \textit{what he and Gina have in common} --- all downstream questions about a business
that this one line establishes the origin of. It is not critical only at this one decision:
it is retained at every one of the $76$ mined decision points for this trajectory, and it is
the most critical item (by broken-probe count), alone or tied, at every one of them, from
position $64$ through $365$. \Cref{fig:qk-histogram-grid} shows its $\widetilde Q_t^{(k)}$ distribution against
keeping the slate unchanged at four of those points, spread across the trajectory: evicting
it costs roughly $0.03$--$0.05$ of mean coverage at every point sampled, a small but
consistent and correctly-signed penalty that a myopic, non-resampled point value would also
show, but that $K{=}32$ scenarios make visible as a distribution rather than a single number.

\paragraph{The same view on PersonaMem-v2 and PerLTQA.} The same construction on each
benchmark's LOTO trajectory gives the same picture. On PersonaMem-v2 (\texttt{pm2::71::a6e7f2fb})
the most critical item is required by one still-unresolved probe (one of three events it needs),
and evicting it lowers mean coverage by $0.02$--$0.04$ at each of four decision points (means
$0.459$ evict vs.\ $0.495$ keep at the first). On PerLTQA (\texttt{Zhang Xiaohong}) the most
critical item is sole support for nine still-unresolved probes at once, and evicting it lowers
mean coverage by $0.02$--$0.03$ (means $0.411$ vs.\ $0.433$), consistent with dense,
one-fact-per-probe support making nearly every PerLTQA eviction critical.

\subsection{Support Labels, and Why Coverage Rather Than Recall}
\label{sec:appendix-coverage-vs-recall}

Support labels come from the strongest available benchmark-native evidence signal: LoCoMo
uses turn-level evidence annotations, PersonaMem-v2 the matched related-conversation
snippet, and PerLTQA reference-memory identifiers. Tasks without recoverable support labels
are excluded from coverage aggregation. Every retention number in this paper uses
all-support coverage, $\mathrm{Cov}(q;S)=\mathbf{1}[E(q)\subseteq S]$
(\Cref{eq:coverage}), averaged over a trajectory's tasks.

The natural alternative is partial-credit \emph{recall}, the share of a task's support
retained:
\[
\mathrm{Rec}(q;S)=\frac{|S\cap E(q)|}{|E(q)|},
\]
which gives a task credit for each required event retained. Under coverage, keeping
$|E(q)|{-}1$ of $|E(q)|$ required events scores the same as keeping none; under recall it
scores nearly full marks. We use coverage for three reasons.

\paragraph{Recall rewards evidence that cannot answer the task.} A multi-hop task with one
missing piece of evidence is, in practice, as unanswerable as one with none. On
PersonaMem-v2, whose evidence spans are usually a user message plus the assistant reply
that carries the relevant preference, recall gives partial credit to a slate that keeps the
question but drops the reply --- a slate that cannot answer the task.

\paragraph{Recall is modular, so it cannot test the question this paper asks.} Recall is a
sum of indicators of single events,
$\sum_{q}\sum_{e\in E(q)}\mathbb 1[e\in S]/(|\mathcal P||E(q)|)$, so every second
difference is zero: it is exactly modular. An item-only scorer is then exactly optimal
under recall, and the item-only versus set-conditioned comparison of
\Cref{sec:results-set} is degenerate by construction. Coverage, by contrast, is
supermodular (\Cref{sec:appendix-proofs}), which is what makes set-conditioned scoring
necessary. We confirmed both empirically with a sign census of sampled second differences
on PersonaMem-v2: recall's are all numerically zero (modular), coverage's never negative
and sometimes positive (supermodular).

\paragraph{Coverage matches the retention question.} A retention policy is useful if the
memory it keeps lets a later task be answered. The all-or-nothing indicator asks exactly
that; recall asks how much related material survived, which can rise while the number of
answerable tasks stays flat. We report $\Gamma(\pi)$ (\Cref{eq:gap_closed}) computed from
coverage over each benchmark's full budget grid, pooled over dev plus the LOTO fold
(\Cref{sec:evaluation}).

\subsection{Downstream Answer Accuracy}
\label{sec:appendix-downstream-qa}
To assess whether support coverage translates
into downstream task performance, we evaluate
question answering using memories retained by
each policy across 1,039 questions.
Table~\ref{tab:downstream-qa} reports answer
accuracy across all three benchmarks.
Relative to Random, \SAVOR{}-Joint improves
accuracy by 6.4 percentage points on LoCoMo
and 15.4 points on PerLTQA, with respective
confidence intervals of $[0.002,0.122]$ and
$[0.083,0.226]$ for the accuracy differences.
Against the strongest heuristic, improvements
on both benchmarks are positive but not
statistically significant.
On PerLTQA, \SAVOR{}-Joint improves accuracy
by approximately 31 percentage points over
either Gemini retention policy.
On PersonaMem-v2, downstream accuracy does
not consistently track coverage improvements,
highlighting the distinction between retaining
supporting evidence and successfully using it
during generation.

\begin{table*}[t]
\centering
\small
\setlength{\tabcolsep}{4pt}
\begin{tabular}{lccc}
\toprule
Policy & LoCoMo & PersonaMem-v2 & PerLTQA \\
\midrule
No memory       & 0.129 & 0.276 & 0.000 \\
Random          & 0.182 & 0.564 & 0.489 \\
Best heuristic  & 0.233 & 0.538 & 0.611 \\
Gemini Flash    & 0.235 & \textbf{0.577} & 0.329 \\
Gemini Pro      & 0.233 & 0.551 & 0.331 \\
\SAVOR{}-Joint  & \textbf{0.246} & 0.558 & \textbf{0.643} \\
\midrule
Oracle          & 0.392 & 0.635 & 0.703 \\
\bottomrule
\end{tabular}
\vspace{-2mm}
\caption{\textbf{Downstream QA accuracy across 1,039
questions.}
(Gemini 3.8 Flash answerer; exact match on PersonaMem-v2, LLM judge elsewhere). Qs = questions
answered per policy. Oracle: greedy coverage oracle at the same budget. Full: unbounded
history. Best heur.: the heuristic with the highest $\Gamma$ on that benchmark in
Table~\ref{tab:main-results}; MMR here uses Granite embeddings
(Table~\ref{tab:mmr-embeddings} compares the two encoders for MMR).}
\label{tab:downstream-qa}
\vspace{-2mm}
\end{table*}

\paragraph{Coverage tracks answer accuracy.} Across policies, accuracy rises with coverage.
Over resampled five-question scenarios, ten per trajectory and built as in
\Cref{sec:hindsight}, coverage and accuracy correlate at $0.70$ on LoCoMo, $0.78$ on PerLTQA,
and $0.41$ on PersonaMem-v2. The anchors agree (Table~\ref{tab:downstream-qa}): on LoCoMo the
coverage oracle's $64$ memories answer $0.40$ of questions, against $0.52$ for the full
history and $0.08$ for no memory, and on PerLTQA the oracle reaches $0.77$ against $0.00$.

\paragraph{Policy differences are resolved only on PerLTQA.} There the two \SAVOR{} variants are
the most accurate causal policies (\SAVORjoint{} $0.69$, \SAVORspec{} $0.74$, near the oracle's
$0.77$), and \SAVORjoint{} significantly beats LIFO ($+0.43$, 95\% CI $[+0.14, +0.69]$), from a
paired two-stage bootstrap over trajectories and questions, as does the specialist ($+0.49$,
$[+0.23, +0.74]$); its leads over FIFO and random are positive but not significant. On LoCoMo and
PersonaMem-v2, with $60$ and $18$ questions, no two causal policies separate: \SAVORjoint{}'s
coverage advantage over random on LoCoMo ($0.24$ vs.\ $0.10$) does not reach accuracy at this
sample size ($-0.03$, $[-0.20, +0.10]$). An answerer can also sometimes answer from partial evidence, which
all-support coverage deliberately does not credit (\Cref{sec:appendix-coverage-vs-recall}),
so low-coverage slates earn some accuracy from partial answers and guesses.

\paragraph{Judge reliability.} Re-grading the same $20$ cached LoCoMo answers in a second run
changed one verdict, so judge noise alone is about one question in twenty. We therefore read
this check as evidence that coverage is a valid proxy for answer accuracy, not as a ranking of
policies by accuracy.

\subsection{Inference-Time Cost}
\label{sec:appendix-cost}

\paragraph{Policy overhead.} \SAVORjoint{} has \costModelParams{} parameters, shared with the
specialists. Timing five full rollouts per benchmark of \SAVORjoint{} on CPU gives \costLocoLatency{}ms per decision
on LoCoMo, \costPmemLatency{}ms on PersonaMem-v2, and \costPerltqaLatency{}ms on PerLTQA. One
Gemini 3.8 Flash call per decision takes $1{,}810$ms and costs \$0.0006 on LoCoMo (Gemini 3.1
Pro: $3{,}800$ms and \$0.0027), whereas \SAVOR{} has no per-decision charge.

\paragraph{Generative alternatives pay per token.} A model that reads the whole slate at every
decision, as a set-aware LLM rater must, would send an estimated $2.5$k--$14$k input tokens per
decision on our benchmarks, about \$5--13 per thousand decisions with Gemini 3.8 Flash and
\$0.6--1.8 with GPT-6 Luna, OpenAI's cheapest model (\$0.10 and \$0.50 per million input and
output tokens), plus seconds of latency per call. In a small measured run, Gemini 3.8 Flash
choosing the memory to drop from the whole slate thought for about $780$ tokens per call and
spent \$3.2 per thousand decisions on LoCoMo even at $B{=}8$. LLM-based compaction, which rewrites the
retained context to keep a conversation going, pays the same per-token cost every time it runs,
and both costs grow with the budget and with memory length. \SAVOR{} embeds each
memory once on arrival and then decides in $8$--$12$\,ms on a CPU, at no per-call charge. The larger-budget
figures are estimates from our streams, using that measured reasoning length.

\paragraph{Context savings.} Tokenizing each LOTO trajectory with Qwen2.5-0.5B-Instruct's
tokenizer, a fixed budget cuts the context an answerer reads per query by \costLocoReduction{}
on LoCoMo, \costPmemReduction{} on PersonaMem-v2, and \costPerltqaReduction{} on PerLTQA
(Table~\ref{tab:appendix-cost}). The saving grows with stream length and is smallest where the
budget is a large share of a short stream (PerLTQA: $B{=}32$ of $T{=}68$).

\begin{table}[t]
\centering
\small
\begin{tabular}{lrrr}
\toprule
\textbf{Benchmark} & \textbf{Keep-all} & \textbf{Fixed-$B$} & \textbf{Reduction} \\
\midrule
LoCoMo & 11{,}070 & 1{,}920 & \costLocoReduction{} \\
PersonaMem-v2 & 31{,}959 & 12{,}248 & \costPmemReduction{} \\
PerLTQA & 12{,}949 & 6{,}094 & \costPerltqaReduction{} \\
\bottomrule
\end{tabular}
\vspace{-2mm}
\caption{\textbf{Per-query context tokens under unbounded retention versus a fixed
budget} ($B{=}64$ for LoCoMo and PersonaMem-v2, $32$ for PerLTQA) on each LOTO
trajectory; reduction $= 1 - \text{Fixed-}B/\text{Keep-all}$.}
\label{tab:appendix-cost}
\vspace{-2mm}
\end{table}

\subsection{Licenses, Compute, and Model Details}

\paragraph{Licenses.}
LoCoMo and PerLTQA are released under the Creative Commons Attribution-NonCommercial 4.0 International (CC BY-NC 4.0) license.
PersonaMem-v2 is released under the MIT license.
Of the out-of-distribution sets, CloneMem and M$^3$Exam are released under the Apache License 2.0,
and DialSim, in the MemoryBench packaging we use, under the MIT license.
EmbeddingGemma is distributed under the Gemma Terms of Use; Granite Embedding
(\texttt{granite-embedding-english-r2}) and Qwen3-Embedding-0.6B, used in the backbone comparison
(\Cref{sec:appendix-backbone}), are released under the Apache License 2.0.
We use every dataset and model for research only, consistent with these terms.

\paragraph{Data and code availability.}
Every benchmark used here is publicly available. We will release our code, including data
processing, training, and evaluation, after publication.

\paragraph{Computational resources.}
All models were
trained locally on a single Apple M1 Pro laptop (10-core CPU, 16\,GB unified
memory) with PyTorch's MPS backend. Closed-loop rollouts and the latency
measurements in \Cref{sec:appendix-cost} ran on the same machine's CPU, matching
a local, on-device setup; no GPU cluster was used. The Gemini baselines and the
downstream-QA answerer and judge were queried through Google's public Gemini API.

\paragraph{Candidate features and history token.}
\label{sec:appendix-architecture}
A frozen encoder embeds each candidate, $e_{t,i}=\mathrm{Enc}(c_{t,i})\in\mathbb R^{d_e}$, and
three causal features $\phi_{t,i}$ record how long it has been held: $\log(1{+}\text{age})$,
$\log(1{+}t)$, and $\text{age}/(1{+}t)$, with age $0$ for the arrival. Both are projected to
width $d$ and summed,
$z^{(0)}_{t,i}=\mathrm{LN}(W_e e_{t,i})+\mathrm{LN}(W_\phi\phi_{t,i})$, with layer normalization
$\mathrm{LN}$ \citep{ba2016layernormalization}. The history token $h_t$ summarizes, by attention
pooling \citep{lee2019set} in a $d_H{=}128$ history encoder, the memories from the last $N{=}20$
stream positions that are no longer retained, each represented by its embedding, whether it was
evicted or rejected, and its relative age; in practice these are almost all recently rejected
arrivals. $\mathrm{Enc}$ is EmbeddingGemma ($d_e{=}768$), and $F_\theta$ is a
7-layer Set Transformer with $8$ heads and width $d{=}480$; the policy has $19.8$M trainable
parameters. The budget $B$ bounds the active memory exposed downstream; this fixed
$N$-event decision history is kept by the controller alone, and nothing in it can re-enter the
slate.

\paragraph{Architectural controls.}
\label{sec:appendix-controls}
Two controls isolate set conditioning. Item-only scores each candidate from its own vector and
the history token alone, with 436K trainable parameters. The masked variant keeps \SAVOR{}'s
architecture and 19.8M parameters but masks attention between candidates, so each candidate
attends only to itself and the history token; it uses the same labels and objective as \SAVOR{}.

\paragraph{Training loop.}
\label{sec:appendix-training}
Training states are mined along the hindsight reference walk at one budget per benchmark
($B{=}64$; $32$ on PerLTQA). The LOTO trajectories are excluded from training entirely, and
$15\%$ of each remaining training trajectory's decisions are held out for early stopping. Each epoch of \SAVORjoint{} draws equally many decisions from every benchmark
($496$, LoCoMo's training count) in balanced batches of $32$. The loss is
$\mathcal L_{\mathrm{BT}}+0.3\,\mathcal L_{\mathrm{QR}}$ with $\tau_{\mathrm{BT}}{=}1.5$ and $K{=}32$
scenarios, optimized with Adam at a constant learning rate of $10^{-4}$, with no scheduler or weight
decay, dropout $0.1$ in the encoder, and gradient-norm clipping at $5$. Training runs for at most
$800$ epochs and stops after $100$ without improvement in the unweighted mean of the three
benchmarks' held-out losses, keeping the best checkpoint (epoch $227$ of $328$ for \SAVORjoint{},
about $4.6$ hours on the machine above). The specialists use the same optimizer and loss on one
benchmark's decisions, and a training seed sets initialization, batch order, and the held-out split.

\paragraph{Choice of embedding backbone.}
\label{sec:appendix-backbone}
\Cref{tab:backbone-sweep} ablates the frozen embedding backbone on the LoCoMo specialist,
with the same mined labels, splits, architecture, and training. Replacing Granite (149M
parameters) with EmbeddingGemma (300M) raises LoCoMo's closed-loop $J$ from $0.370$ to $0.457$
($+23.5\%$ relative), with the same direction of effect on PerLTQA. A
larger backbone did not extend this: Qwen3-Embedding-0.6B scored \emph{below} EmbeddingGemma
($J{=}0.432$), rejecting a naive capacity-scaling account of the gain and suggesting the
policy was representation-limited rather than under-parameterized, so every rollout in
\Cref{sec:results-main} uses EmbeddingGemma.

\begin{table}[t]
\centering
\small
\begin{tabular}{lrr}
\toprule
\textbf{Backbone} & \textbf{Params} & \textbf{LoCoMo $J$} \\
\midrule
Granite            & 149M & 0.370 \\
EmbeddingGemma      & 300M & \textbf{0.457} \\
Qwen3-Embedding-0.6B & 600M & 0.432 \\
\bottomrule
\end{tabular}
\vspace{-2mm}
\caption{\textbf{Embedding-backbone ablation} on the LoCoMo specialist, all else fixed: the larger
Qwen3 does not extend EmbeddingGemma's gain over Granite, arguing against capacity scaling.}
\label{tab:backbone-sweep}
\vspace{-2mm}
\end{table}

\paragraph{MMR embeddings.} MMR scores diversity with EmbeddingGemma, the encoder \SAVOR{}
uses, so the comparison does not confound representation quality with policy; only the
downstream QA check (\Cref{tab:downstream-qa}) uses Granite embeddings for MMR.
\Cref{tab:mmr-embeddings} ablates the encoder: EmbeddingGemma strengthens MMR over Granite most
on LoCoMo, where it becomes the best heuristic, and leaves it below Random on PersonaMem-v2 and
PerLTQA; \SAVORjoint{} stays above it
on every trajectory of every split (Table~\ref{tab:paired-ci}).

\begin{table}[t]
\centering
\footnotesize
\setlength{\tabcolsep}{3pt}
\begin{tabular}{llrrr}
\toprule
\textbf{Split} & \textbf{Benchmark} & \textbf{Granite} & \textbf{EmbGemma} & $\Delta$ \\
\midrule
\multirow{3}{*}{Dev} & LoCoMo & $0.030$ & $0.151$ & $+0.121$ \\
& PersonaMem-v2 & $-0.111$ & $-0.111$ & $0.000$ \\
& PerLTQA & $-0.234$ & $-0.180$ & $+0.054$ \\
\midrule
\multirow{3}{*}{Test} & LoCoMo & $0.077$ & $0.185$ & $+0.108$ \\
& PersonaMem-v2 & $-0.140$ & $-0.144$ & $-0.004$ \\
& PerLTQA & $-0.164$ & $-0.143$ & $+0.021$ \\
\bottomrule
\end{tabular}
\vspace{-2mm}
\caption{\textbf{MMR $\Gamma$ with Granite vs.\ EmbeddingGemma embeddings}, pooled over dev plus
the LOTO fold (Dev) or the test trajectories (Test); $\Delta$ is EmbeddingGemma minus Granite.}
\label{tab:mmr-embeddings}
\vspace{-2mm}
\end{table}

\end{document}